\documentclass[10pt,twocolumn,letterpaper]{article}
\usepackage{arxiv}
\usepackage{tabularx}
\usepackage{colortbl}
\definecolor{cifTableRule}{gray}{0.78}
\usepackage{multirow}
\usepackage{pifont}
\usepackage{cuted} 
\usepackage{marvosym}
\usepackage{algorithm}
\usepackage{algpseudocode}

\definecolor{arxivblue}{rgb}{0.21,0.49,0.74}
\usepackage[pagebackref,breaklinks,colorlinks,allcolors=arxivblue]{hyperref}

\def\confName{Arxiv}
\def\confYear{2027}

\title{Towards Compression-Aware Image Fusion\vspace{-0.5em}}

\author{%
  Zhuoyuan Li\textsuperscript{1}\quad
  Lingyu Kong\textsuperscript{2}\quad
  Zhaoxiong Luo\textsuperscript{2}\quad
  Xinmin Feng\textsuperscript{3}\quad
  Hanwei Zhu\textsuperscript{4}\\
  Wenrui Li\textsuperscript{2}\quad
  Rui Zhao\textsuperscript{5,}\thanks{Corresponding author: {\tt zhao.rui@ntu.edu.sg}.}\quad
  Kin-Man Lam\textsuperscript{1}\\[2pt]
  \textsuperscript{1}{\small The Hong Kong Polytechnic University}\quad
  \textsuperscript{2}{\small Harbin Institute of Technology}\quad
  \textsuperscript{3}{\small University of Science and Technology of China}\\
  \textsuperscript{4}{\small Jiangxi University of Finance and Economics}\quad
  \textsuperscript{5}{\small Nanyang Technological University}\\[2pt]
}

\begin{document}
	\raggedbottom
	\maketitle
	\begin{strip}
		\centering
		\vspace{-4em}
		\includegraphics[width=\textwidth]{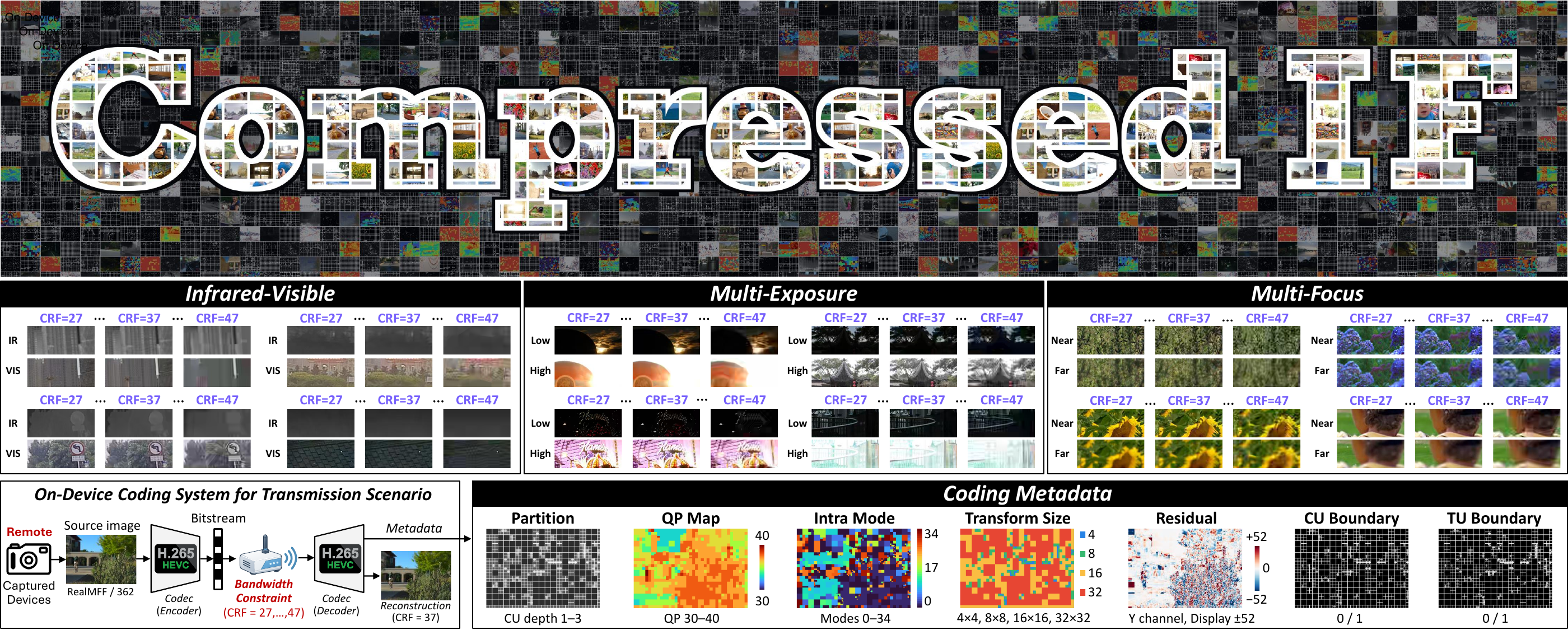}\vspace{-0.4em}
		\captionof{figure}{\textbf{Overview of the Compression-aware Image Fusion (CIF) benchmark.} The top panel shows source, compressed images and coding metadata. The middle panel shows selected compressed image pairs for infrared-visible, multi-exposure, and multi-focus fusion tasks. The benchmark covers five compression levels at CRF~27, 32, 37, 42, and 47. The bottom-left panel illustrates how captured images are compressed via the capturing devices' built-in low-power codec processors before transmission and decoded at a remote computing platform for fusion. The bottom-right panel visualizes  coding metadata accompanying the reconstructed images during bitstream parsing.}
		\label{fig:cif_teaser}
		\vspace{-0.5em}
\end{strip}

\begin{figure*}[t]
    \centering\includegraphics[width=173mm]{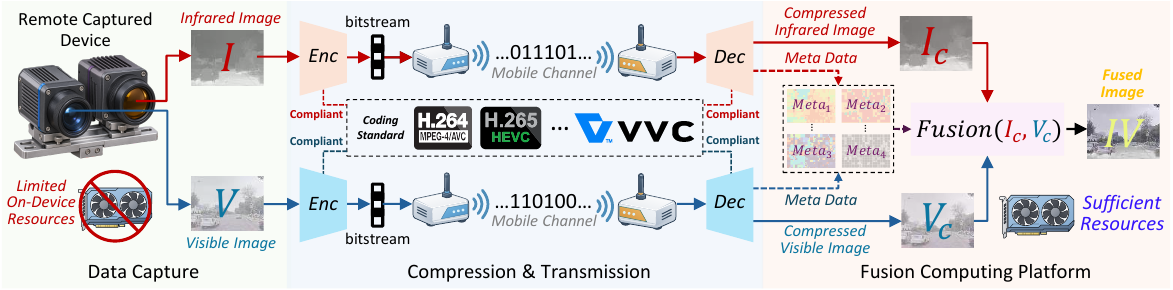}
	\vspace{-0.5em}
	\caption{\textbf{Illustration of the CIF Concept.} Resource-constrained acquisition devices independently code different observations via the on-device codec processors (IVIF as the example) before transmission to a fusion platform. The encoder and decoder comply with the same coding standard. At the receiver, reconstructed images and coding metadata parsed from the bitstreams are jointly
		used for fusion.}
	\vspace{-1.5em}
	\label{fig:cif_scenario}
\end{figure*}

\begin{abstract}
Image fusion supports reliable imaging and perception under challenging acquisition conditions by integrating complementary observations. In applications such as remote monitoring and mobile vision, resource-constrained acquisition devices often transmit captured images to a remote computing platform for high-quality fusion. Limited communication capacity and latency requirements motivate compression before transmission. However, the resulting compression distortion may suppress useful details and introduce artifacts, compromising the complementary information available for fusion. In this paper, we formulate and address the compression-aware image fusion (CIF) problem for resource-constrained acquisition and transmission scenarios. First, we construct CIF benchmark across three tasks: infrared-visible (IVIF), multi-focus (MFF), and multi-exposure fusion (MEF). Built upon ten public datasets, CIF benchmark provides 94,960 coded image variants at five compression levels using the practical H.265/HEVC codec (x265), each accompanied by seven types of coding metadata. Second, we propose a coding-prior-driven CIF framework that enables coding metadata to serve as four complementary conditional priors: structure, compression, direction, and boundary. The first three priors condition on the prior-modulated transformer to learn compression-aware image representations, while all four priors guide spatial fusion weighting through prior-guided aggregation, enabling fusion with awareness of local content and coding-induced distortion. Extensive evaluations on IVIF, MFF, and MEF tasks demonstrate that the proposed CIF framework achieves remarkable performance across multiple compression levels. Our work serves as a landmark in advancing image fusion toward practical deployment. The benchmark and code will be released. 
\end{abstract}

\vspace{-1.5em}
\section{Introduction}
\vspace{-0.3em}
\label{sec:intro}

Image fusion integrates complementary observations from different modalities or imaging settings to support imaging and perception. Representative tasks include infrared-visible image fusion (IVIF)~\cite{xu2020u2fusion,datasetM3FD,zhao2023cddfuse,datasetFMB,zhao2023ddfm,liu2024task,bai2025refusion,zhao2024image,wu2025every,liu2025dcevo,wang2026general,wang2026multi,yang2026customized,li2026unifusion,shi2026p,zhao2021efficient}, which combines thermal responses and visible textures; multi-exposure fusion (MEF)~\cite{xu2020u2fusion,tan2023deep,liu2023holoco,jiang2023meflut,bai2025refusion,zhu2024task,shi2024vdmufusion,bai2025retinex,he2026image,xu2026diff,zou2024enhancing}, which preserves details across exposures; and multi-focus fusion (MFF)~\cite{xu2020u2fusion,wang2022self,wang2023multi,bai2025refusion,shi2024vdmufusion,he2026image,wang2026general}, which integrates focused regions across focal settings. To better exploit the complementary information in these observations,
existing studies have explored feature
learning~\cite{zhao2023cddfuse,liu2023holoco,wang2022self},
general fusion
frameworks~\cite{xu2020u2fusion,zhu2024task,shi2024vdmufusion},
and task-guided
approaches~\cite{datasetM3FD,datasetFMB,fusionTDFusion}.
These efforts have improved how source information is represented,
integrated, and used for different imaging and perception needs. However, practical sensing systems may rely on separate platforms
for image acquisition and fusion. For observation and monitoring
in challenging environments, sensing devices often operate with
limited computing resources, making it necessary to transmit captured
images to a remote computing platform to support real-time fusion
and subsequent analysis. The need to deliver multiple observations
within bandwidth and latency constraints motivates compression
before transmission. The resulting information loss and coding artifacts
reduce the fidelity of the sensor observations reconstructed at the
receiver, raising the question of how fusion models can better identify and
exploit the complementary information in compressed observations.

As shown in Fig.~\ref{fig:cif_scenario}, observations captured by paired sensors or under different exposure and focal settings are independently compressed before transmission. At the sender, standards-compliant bitstreams can be generated using low-power hardware encoders built into mobile and embedded imaging devices, with lower
computational overhead.
The bitstreams are then transmitted to the receiving platform, where a decoder compliant with the same coding standard reconstructs each image for subsequent fusion. Within this pipeline, the codec controls the trade-off between transmitted data volume and reconstruction fidelity.
The associated quality loss varies with the content and imaging
characteristics of each source, affecting the complementary  information available for fusion to different extents.
Effective fusion therefore requires interpreting the content retained
in each observation in light of its coding distortion to determine
how the sources should contribute to the fused result.

This relationship between content and coding distortion can be
understood from how images are compressed. For independently coded
images, block-based codecs such as
H.265/HEVC~\cite{sullivan2012overview} partition each image into
blocks and predict their content from reconstructed neighboring
samples. The prediction residuals are transformed and quantized,
and the resulting coefficients are entropy-coded together with
the information needed for reconstruction. Quantization enables
more compact coding by reducing the precision of the residual
representation, but can weaken textures and fine structures or
introduce reconstruction artifacts. The transmitted bitstreams
contain block partitioning, prediction modes, quantized residual coefficients, etc.
From this representation, the receiver can recover coding
metadata, including residuals, alongside the reconstructed
images without a separate metadata payload. These metadata describe
how local content was coded, while the reconstructed images reveal
what remains available for fusion. Their joint interpretation can
help distinguish useful source information from coding distortion-related
interference. This suggests incorporating coding context into
source representations and using it together with content
complementarity to determine the contribution of each compressed observation for fusion.

Building on this view, we formulate and try to address compression-aware image fusion (CIF) problem.
In this paper, first, we construct the CIF
benchmark (Fig.~\ref{fig:cif_teaser}), covering IVIF, MEF, and MFF tasks based on ten public datasets~\cite{datasetFMB,datasetLLVIP,datasetM3FD,datasetMSRS,datasetSICE,datasetMEFB,zhang2020real,datasetMFIWHU,datasetLytro,datasetMFFW}. CIF benchmark provides 94,960 coded image
variants generated by H.265/HEVC codec at five compression levels, each accompanied by seven types of coding metadata for fusion use. These levels cover various trade-offs between transmission cost and reconstruction fidelity. Second, we propose a coding-prior-driven CIF framework that derives
conditional priors from coding metadata to guide the representation
and fusion of compressed images. For compressed image
representation, we use structure, compression, and direction priors to modulate compressed images according to local coding states and distortion, facilitating the interpretation of image content affected by compression. For fusion, the learned representations are used to predict content-preference scores guided by structure and direction priors, and coding-induced suppression scores guided by compression and boundary priors. These scores jointly determine weights for fusing
different compressed observations. Experiments across the three tasks and five compression levels demonstrate the effectiveness of the proposed framework. 

Our contributions can be summarized as follows:
\begin{itemize}
\item We formulate the CIF problem for the practical deployment of image fusion models, targeting resource-constrained acquisition and transmission scenarios.
	
\item We construct the CIF benchmark across IVIF, MFF, and MEF, providing compressed image pairs and corresponding coding metadata
at five compression levels reflecting varying transmission requirements.
	
	\item We propose a coding-prior-driven framework that jointly considers image content and coding-induced distortion in
	compression-aware image representation and fusion.
\end{itemize}

\vspace{-0.5em}
\section{Related Work}
\vspace{-0.5em}
\label{sec:related_work}

\noindent\textbf{Image fusion.}
Learning to represent complementary information is a central concern
in image fusion. Feature decomposition and representation learning
have been explored for IVIF~\cite{zhao2023cddfuse,liu2025dcevo,wang2026multi,wang2025multi,zhao2024equivariant},
together with task-specific designs for
MEF~\cite{liu2023holoco,tan2023deep,jiang2023meflut,bai2025retinex}
and MFF~\cite{wang2022self,wang2023multi,wang2022vsp,wang2025sd,datasetMFIWHU}.
Unified frameworks accommodate multiple fusion tasks within a common
model~\cite{xu2020u2fusion,bai2025refusion,zhu2024task,wang2026general,he2026image,li2026unifusion},
while generative and semantic priors from diffusion and
vision-language models further enrich the fused
content~\cite{zhao2023ddfm,shi2024vdmufusion,xu2026diff,zhao2024image,wu2025every,shi2026p}.
Another line incorporates detection and segmentation guidance to
benefit downstream
perception~\cite{datasetM3FD,datasetMSRS,datasetFMB,fusionTDFusion,liu2024task,yang2026customized,bai2024deep}.
However, these studies generally assume uncompressed inputs. When
acquisition and fusion rely on separate platforms, bandwidth and
latency constraints may require compression before transmission,
altering the fidelity of the observations on which fusion operates.

\noindent\textbf{Compression-aware image processing.}
To mitigate compression distortion, post-processing methods have explored
learned restoration~\cite{dong2015compression,li2024loop} and temporal
information aggregation~\cite{yang2018multi} to improve the quality
of decoded images and videos.
Compressed video super-resolution studies further account for
coding artifacts when reconstructing 
details~\cite{li2021comisr,CAVSR2023}.
Coding information has also been incorporated to guide feature
aggregation and adapt enhancement to different compression
conditions~\cite{zhu2024cpga,zeng2025plug}.
Related efforts in image fusion jointly optimize compression
and fusion~\cite{CFNet2024}, or jointly address restoration and
fusion under multiple degradations~\cite{cao2025mmaif}. In this paper, we systematically investigate image fusion under
compression in resource-constrained acquisition and transmission scenarios.

\begin{figure}[t]
	\centering
	\includegraphics[width=83mm]{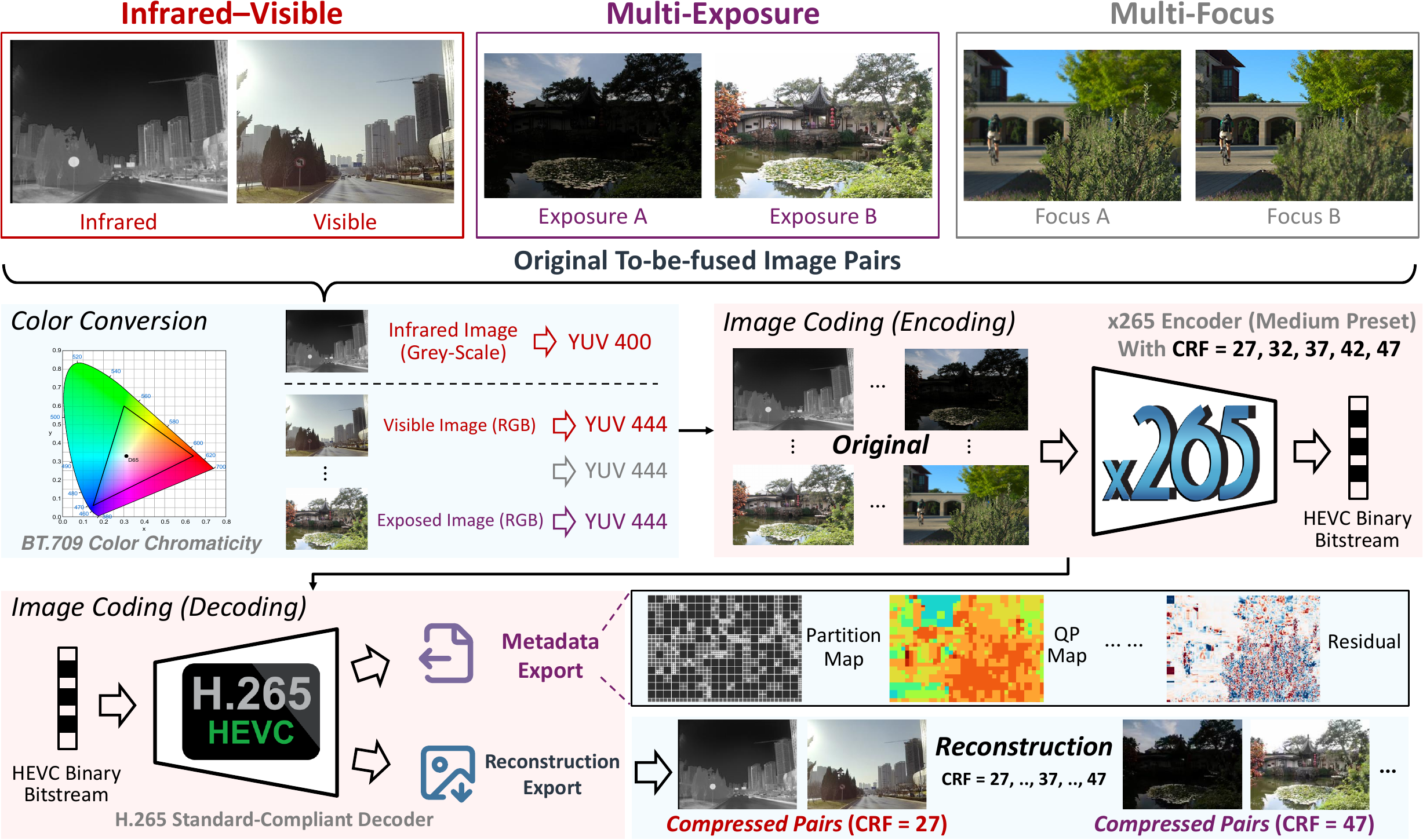}\vspace{-0.7em}
	\caption{\textbf{CIF benchmark construction pipeline.}
		Source images from three fusion tasks (IVIF, MEF, MFF) are independently encoded with x265
		at five CRF levels. Decoding produces reconstructed images and their
		corresponding coding metadata.}
	\vspace{-1.5em}
	\label{fig:cif_pipeline}
\end{figure}

\vspace{-0.8em}
\section{Benchmark Construction}
\vspace{-0.5em}
\label{sec:DC}
As illustrated in Fig.~\ref{fig:cif_scenario}, images captured by
sensors/cameras on resource-constrained devices are independently encoded and transmitted as bitstreams to the remote computing platform.
The encoder and decoder comply with the same coding standard to ensure consistent bitstream parsing. At the receiving platform, each bitstream is decoded into a reconstructed image and its corresponding coding metadata for fusion. The overall
process can be formulated as:
\begin{equation}
	(X_i,M_i)=\mathcal{C}(I_i;c_i), \quad Y=\mathcal{F}(X_1,M_1,X_2,M_2).
	\label{eq:cif_receiver_fusion}
\end{equation}
Here, $I_i$, $X_i$, and $M_i$ denote the source image, its decoded
reconstruction, and corresponding coding metadata, respectively. The coding configuration $c_i$ controls the trade-off
between reconstruction quality and bitstream size to accommodate communication constraints. $\mathcal{C}$ denotes the compression pipeline, and $\mathcal{F}$ produces the fused image $Y$.
Here, we detail the dataset collection and construction pipeline.

\subsection{Dataset Collection}
\label{sec:cif_preparation}
\label{sec:cif_sources}
\label{sec:cif_encoding}

\textbf{Source datasets and splits.} The CIF benchmark is constructed using 7,965 training pairs and 1,531 test pairs from ten public datasets covering IVIF, MEF, and MFF. For IVIF, both training and test data are drawn from FMB~\cite{datasetFMB}, LLVIP~\cite{datasetLLVIP}, M3FD~\cite{datasetM3FD}, and MSRS~\cite{datasetMSRS}. For MEF, SICE~\cite{datasetSICE} and
MEFB~\cite{datasetMEFB} provide both training and test data.
For MFF, RealMFF~\cite{zhang2020real} and
MFI-WHU~\cite{datasetMFIWHU} contribute to both splits, while
Lytro~\cite{datasetLytro} and MFFW$_2$~\cite{datasetMFFW}
are used for testing. Detailed training and test splits of each dataset are provided in the supplementary material.

\noindent\textbf{Compression pipeline.}
As illustrated in Fig.~\ref{fig:cif_pipeline}, all three image fusion tasks follow the same color conversion, encoding, and decoding pipeline.
Before encoding, grayscale inputs are converted into 8-bit YUV400, while color inputs are converted from RGB to 8-bit YUV444 using the BT.709 standard matrix~\cite{ITU_BT709}. Each source image is independently encoded using x265\footnote{\url{https://www.x265.org/}}, a widely
adopted H.265/HEVC~\cite{sullivan2012overview} practical codec, with \texttt{medium} preset and the
intra-coding configuration for image coding. 
We use constant rate factor (CRF) settings of
$\{27,32,37,42,47\}$ to achieve five compression levels, with
larger values producing smaller bitstreams and lower
reconstruction fidelity. CRF specifies the encoder-side quality target, while the quantization parameter (QP) controls local quantization. Adaptive quantization is enabled with \texttt{mode~2} and \texttt{strength~1.0}, adjusting local QPs according to image content. The maximum and minimum coding unit (CU) sizes are $64\times64$ and $8\times8$, with a quantization-group size of $16\times16$.

The resulting bitstreams are decoded using the official H.265/HEVC reference software (HM-16.8)\footnote{\url{https://vcgit.hhi.fraunhofer.de/jvet/HM}} to obtain reconstructed images and their corresponding coding metadata. The decoded reconstructions are converted back to RGB and saved as PNG files. Encoding the two paired inputs of each of the 9,496 source pairs at five CRF levels yields $9{,}496 \times 2 \times 5 = 94{,}960$ compressed image variants.

\begin{figure}[t]
	\centering
	\includegraphics[width=83mm]{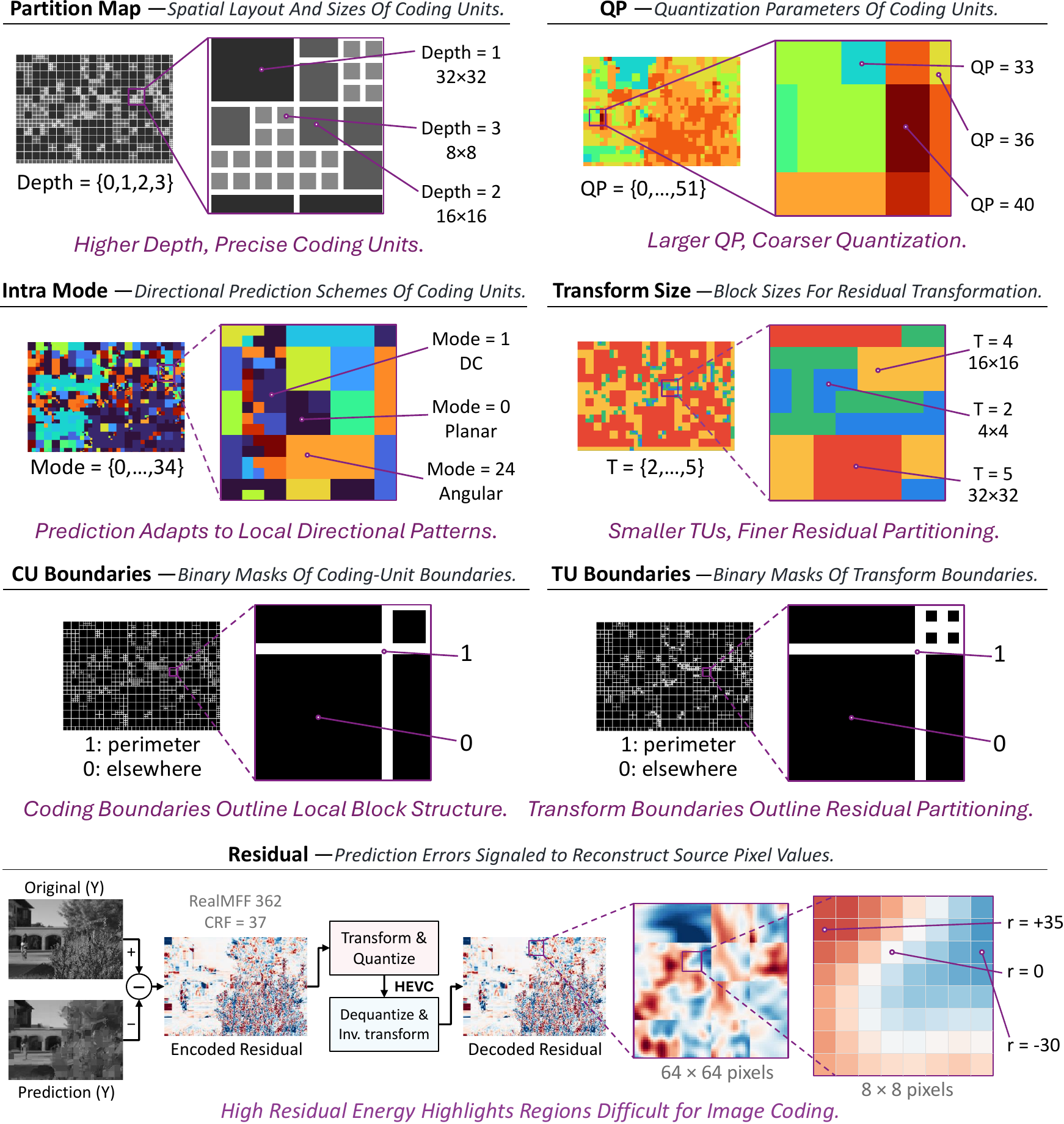}\vspace{-0.5em}
	\caption{\textbf{Illustration of coding metadata in CIF.} Seven metadata types are visualized using a MFF example at CRF~37.
		The bottom panel illustrates residual formation and reconstruction.}\vspace{-1.5em}
	\label{fig:cif_metadata}
\end{figure}

\subsection{Coding Metadata Collection}
\label{sec:cif_metadata}

Image coding adapts its coding decisions to local image content,
balancing rate and distortion to meet a specified compression
target suited to transmission constraints. An image is usually
adaptively partitioned into blocks, each block is predicted from
reconstructed neighboring samples, and the residual is transformed
and quantized. Therefore, the resulting coding decisions provide
content-dependent cues about spatial structure, prediction patterns,
and local quantization states. These cues provide local coding context for interpreting
image content affected by compression. This information can further support subsequent compression-aware image representation
and fusion. 
Accordingly, seven types of coding
metadata are parsed and collected from the bitstream for each
compressed image during the decoding process
(Fig.~\ref{fig:cif_metadata}). Their definitions and construction
are detailed below.

\textbf{Partition map.}
The partition map describes the spatial layout and sizes of CUs. Each leaf CU is assigned its quadtree depth relative to the coding tree unit (CTU). Depths $d\in\{0,1,2,3\}$ correspond to CU sizes of $64\times64$, $32\times32$, $16\times16$, and
$8\times8$, respectively. Larger depths enable local image content to be coded at a finer
spatial scale.

\textbf{QP map.}
The QP map records the quantization
parameter $QP\in\{0,\ldots,51\}$ recovered for each CU during
decoding. It describes the spatial quantization states resulting from the encoder's rate control and adaptive quantization. Larger QPs indicate coarser quantization, generally reducing the bit cost at the expense of reconstruction fidelity, whereas smaller QPs favor higher reconstruction fidelity through finer quantization at a higher bit cost.

\textbf{Intra prediction mode.}
The intra mode map indicates the pixel intra-prediction strategy used for each CU. Mode~0 denotes planar prediction, mode~1 denotes DC prediction, and modes~2--34 denote angular prediction along different directions.
These modes predict the current CU from neighboring samples, adapting to local spatial structures and directional patterns to reduce spatial redundancy.

\textbf{Transform size.}
Within each CU, the residual is partitioned into transform
units (TUs) for transformation. The transform size map
represents each leaf TU region by $t=\log_2 s$,
where $s$ denotes its side length. Values
$t\in\{2,...,5\}$ correspond to transform blocks of
$4\times4$, $8\times8$, $16\times16$, and $32\times32$,
respectively. Smaller TUs allow residual transformation to adapt more closely
to fine image details.

\textbf{CU/TU boundaries.}
Block-based coding may introduce blocking artifacts at partition boundaries. To explicitly locate these interfaces, the CU and TU boundary maps record the perimeters of leaf CUs and TUs, respectively, using~1 for perimeter pixels
and~0 elsewhere. The CU boundary map outlines the local CU structure, while the TU boundary map captures residual partition within each CU.

\begin{figure*}[t]
	\centering
	\includegraphics[width=168mm]{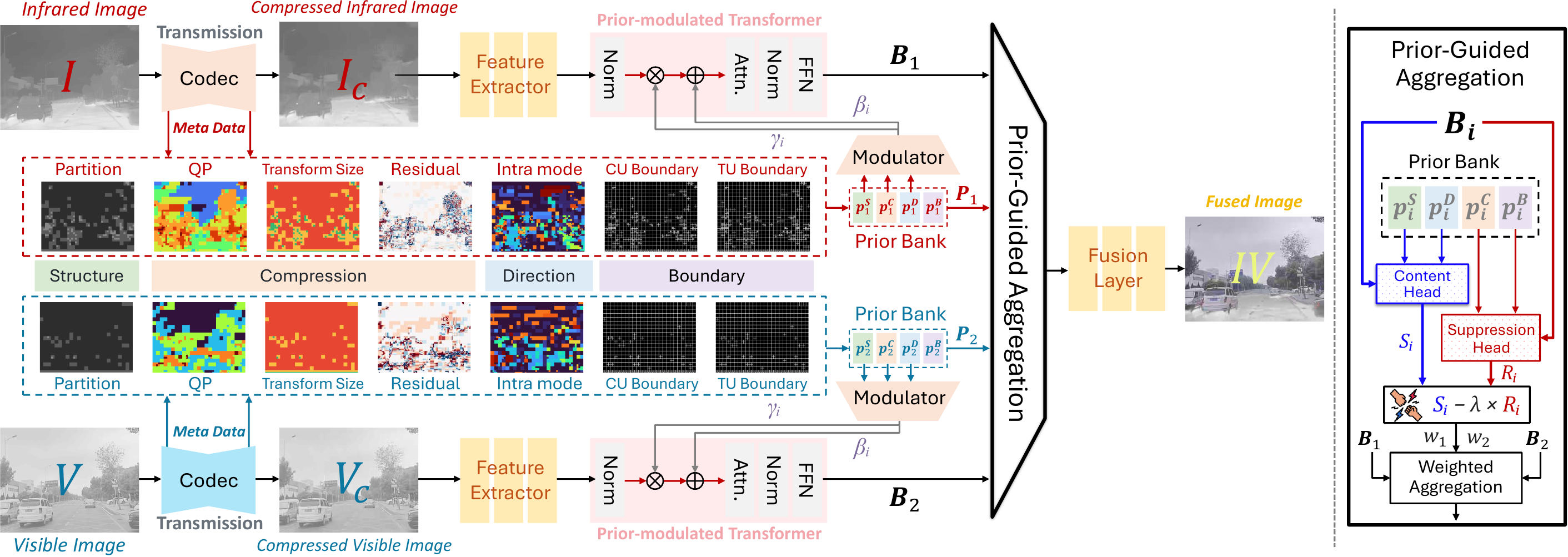}\vspace{-0.5em}
	\caption{\textbf{Overview of the proposed CIF framework.}
		Left: coding priors guide compression-aware representation and fusion.
		Right: prior-guided aggregation balances content preference and
		coding-related suppression to predict spatial fusion weights.}\vspace{-0.9em}
	\label{fig:cif_method}
\end{figure*}

\textbf{Residual.}
The encoder forms the residual by subtracting prediction from the source block, then transforms and quantizes it. Inverse quantization/transformation recovers an approximation, which is added to the prediction to reconstruct the coding block. Red/blue indicate positive/negative pixel residuals, respectively, with white centered at zero. The residual captures local intensity variations, edges, and texture details retained beyond prediction. Higher residual energy indicates less predictable content, while its spatial distribution highlights regions that may
be difficult to code.

\section{Method}
\label{sec:method}

In this section, we introduce a coding-prior-driven framework for CIF. The framework exploits coding metadata as priors to interpret image content affected by compression. These priors guide compression-aware image representation and fusion, enabling complementary information across compressed inputs to be identified and integrated with awareness of local coding states and coding-induced distortion.

\subsection{Overview}
\label{sec:method_overview}

As illustrated in Fig.~\ref{fig:cif_method}, compressed images $X_i$ from different modalities are
mapped to $F_i$. Their corresponding metadata $M_i$ are grouped and mapped to four complementary conditional priors: structure (partition map), compression (QP map, transform size, and residual), direction (intra prediction mode), boundary
(CU/TU boundaries). These groups are ensembled into a prior bank $P_i=\{P_i^S,P_i^C,P_i^D,P_i^B\}$.
For compressed image representation, $P_i^S$, $P_i^C$, and $P_i^D$ condition the prior-modulated transformer to transform $F_i$ into compression-aware representations $B_i$. For CIF, the prior-guided aggregation module combines
$B_1,B_2$ with both prior banks $P_1,P_2$ to predict
spatial weights $w_1,w_2$. The weighted representations
pass through a fusion layer to produce the final fused image $Y$.

\subsection{Compression-Aware Image Representation}
\label{sec:image_representation}

\noindent\textbf{Coding prior representation.}
The four metadata groups are mapped to separate prior
representations through group-specific lightweight networks:
\begin{equation}\small
	P_i^k=E_k(M_i^k), \qquad k\in\{S,C,D,B\},
	\label{eq:method_prior_encoding}
\end{equation}
where $M_i^k$ denotes the corresponding structure, compression, direction, or boundary metadata group, and $E_k$ is its prior representation network, with weights shared across the two input branches.

\noindent\textbf{Coding prior-conditioned image representation.}
A shared Restormer~\cite{zamir2022restormer} backbone maps each compressed input $X_i$ to  $F_i=E_{\mathrm{img}}(X_i)$.
The structure, direction, and compression priors are
concatenated and passed to a modulator $G_A$, yielding
$[\gamma_i,\beta_i]=G_A([P_i^S,P_i^D,P_i^C])$,
where brackets denote channel concatenation.
These parameters match the spatial and channel dimensions
of $F_i$ and inject coding context through affine
modulation~\cite{Perez2018FiLM}:
\begin{equation}\small
	\widetilde F_i=(1+\alpha\tanh\gamma_i)\odot\operatorname{LN}(F_i)+\alpha\times\beta_i,
	\label{eq:method_prior_modulation}
\end{equation}
where $\operatorname{LN}$ denotes layer normalization,
$\odot$ denotes element-wise multiplication, and $\alpha$ controls the modulation strength. The multiplicative term $(1+\alpha\tanh\gamma_i)$ adaptively rescales feature responses, while the additive term $\alpha\beta_i$ introduces
prior-dependent offsets. Together, these operations adjust image representations according to local coding states, facilitating the
interpretation of image content affected by compression. The modulated features enter the attention module of the prior-modulated transformer, which produces the compression-aware representations $B_i$ for fusion.

\definecolor{CIFBest}{RGB}{255,0,0}
\definecolor{CIFSecond}{RGB}{0,0,255}
\definecolor{CIFThird}{RGB}{0,0,0}
\definecolor{CIFRowGray}{RGB}{245,245,245}
\definecolor{CIFVenueGray}{RGB}{150,150,150}
\def\best#1{\textcolor{CIFBest}{\textbf{#1}}}
\def\second#1{\textcolor{CIFSecond}{\textbf{#1}}}
\def\third#1{\textcolor{CIFThird}{\underline{\textbf{#1}}}}
\def\venue#1{%
	\nobreakspace\textcolor{CIFVenueGray}{\fontsize{5pt}{6pt}\selectfont[#1]}%
}
\def\mytablesize{\fontsize{5.5}{6}\selectfont 
}

\renewcommand{\arraystretch}{1.0}
\setlength{\tabcolsep}{4pt}
\begin{table*}[t!]
	\centering
	\scriptsize
	\caption{\textbf{Quantitative comparison on IVIF in CIF benchmark.}
		Results are averaged over all IVIF test pairs. The final group reports the average over CRF~27, 32, 37, 42, and 47.
		\best{Red}, \second{blue}, and \third{underlining} indicate the best, second-best,
		and third-best results, respectively.
	}\vspace{-1em}
	\begin{tabular}{ccccccccc|cccccccc}
		\toprule
		\multirow{3}{*}{Method} 
		& AG$\uparrow$ & VIFF$\uparrow$ & Qabf$\uparrow$ & FMI$\uparrow$ & $Q_W$$\uparrow$ & $Q_E$$\uparrow$ & $Q_Y$$\uparrow$ & $Q_{CV}$$\downarrow$
		& AG$\uparrow$ & VIFF$\uparrow$ & Qabf$\uparrow$ & FMI$\uparrow$ & $Q_W$$\uparrow$ & $Q_E$$\uparrow$ & $Q_Y$$\uparrow$ & $Q_{CV}$$\downarrow$ \\
		\cmidrule(lr){2-9}  \cmidrule(lr){10-17}
		& \multicolumn{8}{c|}{CRF = 27} & \multicolumn{8}{c}{CRF = 37} \\
		\cmidrule{1-1}  \cmidrule(lr){2-9}  \cmidrule(lr){10-17}
		U2Fusion~\cite{xu2020u2fusion}\venue{TPAMI 2020} & 3.69 & 0.31 & 0.45 & 0.28 & 0.71 & 0.52 & 0.53 & 1534.8 & 3.26 & 0.28 & 0.34 & 0.22 & 0.67 & 0.45 & 0.38 & 1543.2  \\
		TarDAL~\cite{datasetM3FD}\venue{CVPR 2022} & 3.43 & 0.50 & 0.40 & 0.27 & 0.72 & 0.43 & 0.51 & 531.7 & 3.14 & 0.47 & 0.31 & 0.22 & 0.69 & 0.37 & 0.40 & 533.5  \\
		CDDFuse~\cite{zhao2023cddfuse}\venue{CVPR 2023} & 4.06 & 0.59 & 0.58 & 0.29 & 0.89 & 0.77 & 0.65 & 346.6 & 3.67 & \third{0.55} & 0.45 & 0.23 & 0.85 & 0.67 & 0.49 & 350.7  \\
		SegMIF~\cite{datasetFMB}\venue{ICCV 2023} & 2.27 & 0.35 & 0.33 & 0.28 & 0.71 & 0.41 & 0.49 & 667.3 & 2.05 & 0.32 & 0.25 & 0.22 & 0.67 & 0.34 & 0.38 & 666.2  \\
		DDFM~\cite{zhao2023ddfm}\venue{ICCV 2023}  & 2.64 & 0.47 & 0.45 & 0.28 & 0.79 & 0.55 & 0.53 & 619.6 & 2.39 & 0.43 & 0.33 & 0.22 & 0.75 & 0.46 & 0.41 & 618.7  \\
		TIMFusion~\cite{liu2024task}\venue{TPAMI 2024} & 3.07 & 0.32 & 0.43 & 0.22 & 0.69 & 0.51 & 0.41 & 721.4 & 2.82 & 0.31 & 0.34 & 0.19 & 0.66 & 0.45 & 0.32 & 712.8  \\
		FILM~\cite{zhao2024image}\venue{ICML 2024}  & 4.26 & 0.55 & \third{0.61} & 0.30 & \third{0.90} & \third{0.81} & 0.64 & 351.1 & 3.84 & 0.51 & \second{0.47} & 0.23 & \third{0.87} & \third{0.71} & 0.49 & 352.9  \\
		ReFusion~\cite{bai2025refusion}\venue{IJCV 2025} & \third{4.31} & \best{0.60} & 0.61 & 0.30 & \second{0.90} & \second{0.81} & \third{0.65} & \best{314.6} & \third{3.89} & \second{0.55} & \third{0.47} & 0.23 & \second{0.87} & \second{0.72} & \second{0.50} & \best{318.5} \\
		SAGE~\cite{wu2025every}\venue{CVPR 2025}  & 3.59 & 0.53 & 0.53 & 0.28 & 0.86 & 0.71 & 0.58 & 361.8 & 3.25 & 0.49 & 0.41 & 0.22 & 0.82 & 0.62 & 0.44 & 365.1  \\
		DCEvo~\cite{liu2025dcevo}\venue{CVPR 2025} & 4.03 & 0.57 & 0.60 & 0.30 & 0.90 & 0.80 & \best{0.65} & 361.7 & 3.64 & 0.53 & 0.46 & 0.23 & 0.86 & 0.70 & \third{0.50} & 364.7  \\
		EFRUF~\cite{wang2026general}\venue{TPAMI 2026} & 3.93 & \third{0.59} & 0.59 & 0.30 & 0.89 & 0.78 & 0.62 & 383.0 & 3.53 & 0.54 & 0.45 & 0.24 & 0.86 & 0.68 & 0.48 & 385.5  \\
		ISFuse~\cite{wang2026multi}\venue{CVPR 2026} & \best{4.48} & 0.57 & 0.54 & 0.28 & 0.86 & 0.71 & 0.59 & 536.4 & \second{3.96} & 0.51 & 0.43 & 0.22 & 0.82 & 0.63 & 0.45 & 534.5  \\
		CLDyN~\cite{yang2026customized}\venue{CVPR 2026} & 3.85 & 0.53 & \second{0.62} & \second{0.31} & 0.89 & 0.79 & 0.63 & 334.5 & 3.46 & 0.49 & 0.47 & \third{0.24} & 0.85 & 0.68 & 0.48 & 338.0  \\
		UniFusion~\cite{li2026unifusion}\venue{CVPR 2026} & 4.11 & 0.58 & 0.61 & \third{0.30} & 0.89 & 0.80 & 0.64 & \third{333.8} & 3.71 & 0.53 & 0.47 & 0.24 & 0.86 & 0.70 & 0.49 & \third{336.2} \\
		P2Fusion~\cite{shi2026p}\venue{ECCV 2026} & 4.14 & 0.55 & 0.59 & 0.30 & 0.89 & 0.79 & 0.64 & 373.0 & 3.75 & 0.51 & 0.47 & \second{0.24} & 0.86 & 0.70 & 0.50 & 373.9  \\
		\rowcolor{CIFRowGray} CIF (Ours) & \second{4.41} & \second{0.60} & \best{0.62} & \best{0.31} & \best{0.90} & \best{0.82} & \second{0.65} & \second{318.8} & \best{4.18} & \best{0.57} & \best{0.49} & \best{0.26} & \best{0.87} & \best{0.73} & \best{0.51} & \second{328.4} \\
		
		\midrule
		
		Method & \multicolumn{8}{c|}{CRF = 47} & \multicolumn{8}{c}{Average CRF=\{27,32,37,42,47\}} \\
		\cmidrule{1-1}  \cmidrule(lr){2-9}  \cmidrule(lr){10-17}
		U2Fusion~\cite{xu2020u2fusion}\venue{TPAMI 2020} & 2.40  & 0.19  & 0.19  & 0.18  & 0.52  & 0.20  & 0.25  & 1586.7  & 3.16  & 0.26  & 0.33  & 0.22  & 0.65  & 0.40  & 0.38  & 1551.7  \\
		TarDAL~\cite{datasetM3FD}\venue{CVPR 2022} & 2.65  & 0.39  & 0.21  & 0.19  & 0.56  & 0.19  & 0.27  & 554.8  & 3.09  & 0.46  & 0.31  & 0.22  & 0.67  & 0.34  & 0.40  & 538.1  \\
		CDDFuse~\cite{zhao2023cddfuse}\venue{CVPR 2023} & 2.84  & \second{0.44} & 0.27  & 0.19  & 0.69  & 0.35  & 0.32  & 375.9  & 3.56  & \third{0.53} & 0.44  & 0.23  & 0.82  & 0.62  & 0.49  & 355.7  \\
		SegMIF~\cite{datasetFMB}\venue{ICCV 2023} & 1.61  & 0.25  & 0.15  & 0.18  & 0.53  & 0.15  & 0.26  & 670.3  & 2.00  & 0.31  & 0.24  & 0.23  & 0.65  & 0.31  & 0.38  & 667.1  \\
		DDFM~\cite{zhao2023ddfm}\venue{ICCV 2023}  & 1.93  & 0.35  & 0.20  & 0.18  & 0.60  & 0.22  & 0.27  & 624.0  & 2.34  & 0.42  & 0.33  & 0.23  & 0.72  & 0.42  & 0.40  & 620.0  \\
		TIMFusion~\cite{liu2024task}\venue{TPAMI 2024} & 2.22  & 0.26  & 0.20  & 0.15  & 0.53  & 0.22  & 0.20  & 714.3  & 2.73  & 0.30  & 0.33  & 0.19  & 0.64  & 0.41  & 0.32  & 714.8  \\
		FILM~\cite{zhao2024image}\venue{ICML 2024}  & \third{3.00} & 0.40  & \third{0.28} & 0.19  & \third{0.70} & \third{0.38} & 0.31  & 372.5  & 3.74  & 0.50  & \second{0.46} & 0.24  & \third{0.83} & \third{0.65} & 0.48  & 357.2  \\
		ReFusion~\cite{bai2025refusion}\venue{IJCV 2025} & \second{3.01} & \third{0.44} & \second{0.28} & 0.19  & \second{0.71} & \second{0.38} & \second{0.32} & \best{344.4} & \third{3.78} & \second{0.54} & \third{0.46} & 0.24  & \second{0.84} & \second{0.66} & \second{0.49} & \best{323.8} \\
		SAGE~\cite{wu2025every}\venue{CVPR 2025}  & 2.52  & 0.39  & 0.24  & 0.18  & 0.66  & 0.32  & 0.29  & 391.9  & 3.16  & 0.48  & 0.39  & 0.23  & 0.79  & 0.57  & 0.43  & 370.7  \\
		DCEvo~\cite{liu2025dcevo}\venue{CVPR 2025} & 2.82  & 0.41  & 0.28  & 0.19  & 0.70  & 0.37  & 0.32  & 389.2  & 3.53  & 0.51  & 0.45  & 0.24  & 0.83  & 0.64  & \third{0.49} & 369.8  \\
		EFRUF~\cite{wang2026general}\venue{TPAMI 2026} & 2.70  & 0.42  & 0.27  & 0.19  & 0.69  & 0.35  & 0.32  & 409.9  & 3.42  & 0.53  & 0.44  & 0.24  & 0.82  & 0.63  & 0.48  & 390.8  \\
		ISFuse~\cite{wang2026multi}\venue{CVPR 2026} & 2.97  & 0.39  & 0.26  & 0.19  & 0.66  & 0.32  & 0.29  & 544.7  & \second{3.84} & 0.50  & 0.41  & 0.23  & 0.79  & 0.57  & 0.44  & 537.4  \\
		CLDyN~\cite{yang2026customized}\venue{CVPR 2026} & 2.67  & 0.38  & 0.27  & \third{0.19} & 0.68  & 0.34  & 0.31  & 364.7  & 3.36  & 0.47  & 0.45  & \third{0.24} & 0.82  & 0.62  & 0.48  & 343.5  \\
		UniFusion~\cite{li2026unifusion}\venue{CVPR 2026} & 2.87  & 0.42  & 0.28  & 0.19  & 0.70  & 0.37  & 0.32  & \third{359.7} & 3.60  & 0.52  & 0.45  & 0.24  & 0.83  & 0.64  & 0.48  & \third{341.2} \\
		P2Fusion~\cite{shi2026p}\venue{ECCV 2026} & 2.95  & 0.40  & 0.28  & \second{0.20} & 0.70  & 0.37  & \third{0.32} & 395.8  & 3.65  & 0.50  & 0.45  & \second{0.25} & 0.83  & 0.64  & 0.49  & 378.9  \\
		\rowcolor{CIFRowGray} CIF (Ours) & \best{3.41} & \best{0.46} & \best{0.31} & \best{0.22} & \best{0.72} & \best{0.42} & \best{0.34} & \second{358.5} & \best{4.05} & \best{0.55} & \best{0.48} & \best{0.26} & \best{0.84} & \best{0.68} & \best{0.50} & \second{333.4} \\
		\bottomrule
	\end{tabular}
	\vspace{-1.8em}
	\label{tab:ivif_res}
\end{table*}

\subsection{Coding Prior-Guided CIF}
\label{sec:content_coding_fusion}

The coding prior-guided aggregation module combines image representations with coding priors to integrate complementary information while accounting for coding-induced distortion. For each input branch $i\in\{1,2\}$, two lightweight heads
predict spatial score maps: a content-preference score $S_i=H_S([B_i,P_i^S,P_i^D])$ and a coding-related suppression score $R_i=H_R([B_i,P_i^C,P_i^B])$. This design is intended to favor useful complementary
content while limiting coding-related interference.
Both heads are learned jointly through the fusion objective. Each head shares its weights across the two input branches. These scores jointly determine the weights:
\begin{equation}\small
	w_i(p)=\frac{\exp(S_i(p)-\lambda R_i(p))}{\sum_{j=1}^{2}\exp(S_j(p)-\lambda R_j(p))},
	\label{eq:method_fusion_weights}
\end{equation}
where $p$ denotes a spatial position and $\lambda\geq0$
controls the strength of suppression. A higher content
score increases an input's contribution, whereas a higher suppression score reduces it. The weights are normalized across inputs, satisfying $w_1(p)+w_2(p)=1$. They are broadcast over feature channels and applied to the corresponding representations $B_1$ and $B_2$, controlling their local contributions before fusion and reconstruction. The weighted representations pass through a 
fusion layer $G_{\mathrm{fuse}}$ and a lightweight convolutional reconstruction head $D_{\mathrm{rec}}$ to produce the fused image:
\begin{equation}\small
	Y=D_{\mathrm{rec}}\!\left(G_{\mathrm{fuse}}\!\left(2\sum_{i=1}^{2}w_i\odot B_i\right)\right).
	\label{eq:method_weighted_fusion}
\end{equation}

\subsection{Loss Function}
\label{sec:method_training}

The training objective combines spatial fidelity and gradient
preservation, using original images $I_1,I_2$ as references:\vspace{-0.3em}
\begin{equation}
\mathcal{L}^{(t)}=\mathcal{L}_{\mathrm{spatial}}^{(t)}+\eta_t\times\mathcal{L}_{\mathrm{grad}},
\label{eq:method_training_objective}
\vspace{-0.3em}
\end{equation}
where $t$ denotes the fusion task. The spatial loss is constructed from the intensity term
$\mathcal{L}_{\mathrm{int}}^{(t)}=\|Y-T_\mathrm{task}\|_1/(H\times W)$, where $T_\mathrm{task}$ is a task-dependent reference and $H,W$ denote image dimensions. For IVIF and MFF,
$\mathcal{L}_{\mathrm{spatial}}^{(t)}
=\mathcal{L}_{\mathrm{int}}^{(t)}$,
with $T_{\mathrm{IVIF}}=\max(I_1,I_2)$ and
$T_{\mathrm{MFF}}=(I_1+I_2)/2$.
For MEF,
$\mathcal{L}_{\mathrm{spatial}}^{(t)}
=\mathcal{L}_{\mathrm{int}}^{(t)}+\mathcal{L}_{\mathrm{MEF}}$,
where $T_{\mathrm{MEF}}=(I_1+I_2)/2$ and
$\mathcal{L}_{\mathrm{MEF}}
=1-\operatorname{MEF\text{-}SSIM}(Y;I_1,I_2)$
encourages structural preservation across exposures.
The gradient loss $\mathcal{L}_{\mathrm{grad}}$
adopts the formulation in~\cite{zhao2023cddfuse},
with $\eta_t$ set to $5$, $10$, and $1$ for IVIF,
MEF, and MFF, respectively.\vspace{-0.4em}

\renewcommand{\arraystretch}{1}
\setlength{\tabcolsep}{4pt}
\begin{table*}[t!]
	\centering
	\scriptsize
	\caption{\textbf{Quantitative comparison on MFF in CIF benchmark.} Results are averaged over all MFF test pairs. The final group reports the average over CRF~27, 32, 37, 42, and 47. \best{Red}, \second{blue}, and \third{underlining} indicate the best, second-best,
		and third-best results, respectively.}\vspace{-1.2em}
	\begin{tabular}{ccccccccc|cccccccc}
		\toprule
		\multirow{3}{*}{Method} 
		& AG$\uparrow$ & VIFF$\uparrow$ & Qabf$\uparrow$ & FMI$\uparrow$ & $Q_W$$\uparrow$ & $Q_E$$\uparrow$ & $Q_Y$$\uparrow$ & $Q_{CV}$$\downarrow$
		& AG$\uparrow$ & VIFF$\uparrow$ & Qabf$\uparrow$ & FMI$\uparrow$ & $Q_W$$\uparrow$ & $Q_E$$\uparrow$ & $Q_Y$$\uparrow$ & $Q_{CV}$$\downarrow$ \\
		\cmidrule(lr){2-9}  \cmidrule(lr){10-17}
		& \multicolumn{8}{c|}{CRF = 27} & \multicolumn{8}{c}{CRF = 37} \\
		\cmidrule{1-1}  \cmidrule(lr){2-9}  \cmidrule(lr){10-17}
		U2Fusion~\cite{xu2020u2fusion}\venue{TPAMI 2020} & 6.70 & \best{0.96} & 0.64 & 0.43 & 0.90 & 0.78 & 0.76 & 83.0 & 6.14 & \best{0.89} & 0.53 & \second{0.36} & 0.87 & 0.69 & 0.63 & 85.5 \\
		RFL~\cite{wang2022self}\venue{TIP 2022} & \second{6.94} & 0.91 & \second{0.69} & \second{0.46} & \third{0.93} & \second{0.86} & \best{0.82} & \third{41.1} & \third{6.30} & 0.84 & 0.55 & \third{0.35} & 0.89 & 0.75 & 0.66 & \third{47.1} \\
		EPT~\cite{wang2023multi}\venue{IJCV 2023} & \best{6.94} & 0.91 & 0.69 & \best{0.46} & 0.93 & \third{0.85} & \second{0.82} & \second{40.9} & 6.29 & 0.84 & 0.55 & 0.35 & 0.89 & \third{0.75} & 0.66 & \second{45.9} \\
		ReFusion~\cite{bai2025refusion}\venue{IJCV 2025} & 6.62 & \second{0.94} & 0.68 & 0.44 & 0.93 & 0.84 & 0.80 & 50.3 & 6.04 & \second{0.87} & 0.55 & 0.35 & 0.89 & 0.73 & \third{0.66} & 53.8 \\
		VDMUFusion~\cite{shi2024vdmufusion}\venue{TIP 2025} & 4.85 & 0.78 & 0.59 & 0.42 & 0.87 & 0.67 & 0.72 & 91.4 & 4.47 & 0.73 & 0.48 & 0.35 & 0.83 & 0.57 & 0.61 & 97.2 \\
		PBFNet~\cite{he2026image}\venue{TPAMI 2026} & 6.77 & \third{0.93} & 0.69 & 0.45 & 0.93 & 0.85 & 0.81 & 47.6 & 6.20 & \third{0.86} & \third{0.55} & 0.35 & \third{0.89} & 0.74 & 0.66 & 52.5 \\
		EFRUF~\cite{wang2026general}\venue{TPAMI 2026} & \third{6.93} & 0.93 & \third{0.69} & 0.44 & \second{0.93} & 0.85 & \third{0.81} & 67.6 & \second{6.33} & 0.86 & \second{0.55} & 0.35 & \second{0.89} & \second{0.75} & \second{0.66} & 70.8 \\
		\rowcolor{CIFRowGray} CIF (Ours) & 6.80 & 0.91 & \best{0.70} & \third{0.45} & \best{0.94} & \best{0.86} & 0.81 & \best{37.9} & \best{6.37} & 0.86 & \best{0.56} & \best{0.37} & \best{0.90} & \best{0.76} & \best{0.67} & \best{43.2} \\
		\midrule
		
		Method & \multicolumn{8}{c|}{CRF = 47} & \multicolumn{8}{c}{Average CRF=\{27,32,37,42,47\}} \\
		\cmidrule{1-1}  \cmidrule(lr){2-9}  \cmidrule(lr){10-17}
		U2Fusion~\cite{xu2020u2fusion}\venue{TPAMI 2020} & 4.78 & \best{0.73} & 0.36 & \third{0.29} & 0.72 & 0.37 & 0.46 & 118.4 & 5.94 & \best{0.87} & 0.51 & 0.36 & 0.84 & 0.63 & 0.62 & 92.5 \\
		RFL~\cite{wang2022self}\venue{TIP 2022} & 4.75 & 0.67 & 0.35 & 0.29 & 0.72 & 0.37 & 0.45 & 96.5 & \third{6.06} & 0.81 & 0.53 & \second{0.36} & 0.86 & 0.68 & 0.65 & \third{57.4} \\
		EPT~\cite{wang2023multi}\venue{IJCV 2023} & 4.73 & 0.67 & 0.35 & 0.29 & 0.72 & 0.37 & 0.45 & \second{93.8} & 6.06 & 0.82 & 0.53 & \third{0.36} & 0.86 & 0.68 & 0.65 & \second{56.5} \\
		ReFusion~\cite{bai2025refusion}\venue{IJCV 2025} & 4.52 & \third{0.71} & 0.35 & 0.29 & 0.71 & 0.36 & \second{0.47} & 99.3 & 5.80 & \second{0.85} & 0.53 & 0.36 & 0.85 & 0.66 & \third{0.65} & 63.8 \\
		VDMUFusion~\cite{shi2024vdmufusion}\venue{TIP 2025} & 3.55 & 0.61 & 0.31 & 0.28 & 0.66 & 0.27 & \third{0.47} & 137.8 & 4.33 & 0.71 & 0.47 & 0.35 & 0.80 & 0.52 & 0.60 & 105.3 \\
		PBFNet~\cite{he2026image}\venue{TPAMI 2026} & \third{4.83} & 0.71 & \third{0.36} & \second{0.29} & \second{0.72} & \second{0.38} & 0.46 & \third{94.9} & 6.00 & 0.84 & \third{0.53} & 0.36 & \third{0.86} & \third{0.68} & 0.65 & 61.5 \\
		EFRUF~\cite{wang2026general}\venue{TPAMI 2026} & \second{4.84} & 0.69 & \second{0.36} & 0.29 & \third{0.72} & \third{0.38} & 0.46 & 114.7 & \second{6.10} & 0.83 & \second{0.54} & 0.36 & \second{0.86} & \second{0.68} & \second{0.65} & 80.6 \\
		\rowcolor{CIFRowGray} CIF (Ours) & \best{5.01} & \second{0.73} & \best{0.37} & \best{0.30} & \best{0.74} & \best{0.41} & \best{0.48} & \best{85.1} & \best{6.13} & \third{0.84} & \best{0.55} & \best{0.37} & \best{0.87} & \best{0.70} & \best{0.66} & \best{51.7} \\
		\bottomrule
	\end{tabular}%
	\vspace{-.6em}
	\label{tab:mff_res}%
\end{table*}%

\renewcommand{\arraystretch}{1}
\setlength{\tabcolsep}{4pt}
\begin{table*}[t!]
	\centering
	\scriptsize
	\caption{\textbf{Quantitative comparison on MEF in CIF benchmark.} Results are averaged over all MEF test pairs. The final group reports the average over CRF~27, 32, 37, 42, and 47. \best{Red}, \second{blue}, and \third{underlining} indicate the best, second-best,
		and third-best results, respectively.}\vspace{-1.2em}
	\begin{tabular}{ccccccccc|cccccccc}
		\toprule
		\multirow{3}{*}{Method} 
		& AG$\uparrow$ & VIFF$\uparrow$ & Qabf$\uparrow$ & FMI$\uparrow$ & $Q_W$$\uparrow$ & $Q_E$$\uparrow$ & $Q_Y$$\uparrow$ & $Q_{CV}$$\downarrow$
		& AG$\uparrow$ & VIFF$\uparrow$ & Qabf$\uparrow$ & FMI$\uparrow$ & $Q_W$$\uparrow$ & $Q_E$$\uparrow$ & $Q_Y$$\uparrow$ & $Q_{CV}$$\downarrow$ \\
		\cmidrule(lr){2-9}  \cmidrule(lr){10-17}
		& \multicolumn{8}{c|}{CRF = 27} & \multicolumn{8}{c}{CRF = 37} \\
		\cmidrule{1-1}  \cmidrule(lr){2-9}  \cmidrule(lr){10-17}
		U2Fusion~\cite{xu2020u2fusion}\venue{TPAMI 2020} & 5.36 & 0.63 & 0.58 & 0.31 & 0.73 & 0.58 & 0.52 & \second{226.5} & 4.72 & 0.58 & 0.45 & 0.23 & 0.68 & 0.50 & 0.41 & \second{228.8} \\
		DDMEF~\cite{tan2023deep}\venue{TIP 2023} & \second{6.76} & \best{0.91} & 0.61 & 0.32 & 0.70 & 0.56 & 0.54 & 282.0 & \second{5.77} & \second{0.78} & 0.47 & 0.24 & 0.65 & 0.46 & 0.42 & 290.0 \\
		HoLoCo~\cite{liu2023holoco}\venue{Inf Fus 2023} & 5.31 & 0.71 & 0.51 & 0.29 & 0.70 & 0.49 & 0.51 & \third{229.5} & 4.64 & 0.65 & 0.41 & 0.23 & 0.65 & 0.41 & 0.40 & \third{234.6} \\
		MEFLUT~\cite{jiang2023meflut}\venue{ICCV 2023} & 3.31 & 0.49 & 0.35 & \third{0.34} & 0.53 & 0.30 & 0.41 & 287.6 & 2.84 & 0.45 & 0.26 & 0.24 & 0.48 & 0.23 & 0.32 & 296.8 \\
		TC-MoA~\cite{zhu2024task}\venue{CVPR 2024} & 5.43 & 0.67 & \second{0.65} & 0.32 & 0.77 & \second{0.66} & 0.57 & 244.5 & 4.87 & 0.61 & \second{0.50} & \third{0.24} & \third{0.72} & \second{0.55} & 0.43 & 249.0 \\
		ReFusion~\cite{bai2025refusion}\venue{IJCV 2025} & 5.21 & 0.76 & 0.61 & 0.33 & \second{0.79} & \third{0.64} & \third{0.58} & 252.7 & 4.56 & \third{0.69} & 0.45 & 0.24 & \second{0.72} & 0.52 & \second{0.45} & 256.6 \\
		VDMUFusion~\cite{shi2024vdmufusion}\venue{TIP 2025} & 4.12 & 0.47 & 0.48 & 0.32 & 0.69 & 0.47 & 0.49 & 242.9 & 3.56 & 0.42 & 0.34 & 0.23 & 0.62 & 0.36 & 0.36 & 256.4 \\
		Retinex-MEF~\cite{bai2025retinex}\venue{ICCV 2025} & 4.89 & 0.43 & 0.44 & 0.32 & 0.63 & 0.42 & 0.46 & 329.4 & 4.07 & 0.38 & 0.33 & 0.23 & 0.58 & 0.35 & 0.35 & 326.7 \\
		PBFNet~\cite{he2026image}\venue{TPAMI 2026} & 6.26 & 0.70 & 0.62 & \second{0.34} & 0.76 & 0.62 & \second{0.59} & 270.4 & 5.26 & 0.61 & 0.47 & \second{0.24} & 0.70 & 0.51 & \third{0.44} & 281.3 \\
		Diff-MEF~\cite{xu2026diff}\venue{TIP 2026} & \third{6.29} & \third{0.78} & \third{0.63} & 0.32 & \third{0.77} & 0.63 & 0.56 & 295.4 & \third{5.36} & 0.68 & \third{0.47} & 0.23 & 0.71 & \third{0.52} & 0.42 & 305.9 \\
		\rowcolor{CIFRowGray} CIF (Ours) & \best{7.17} & \second{0.86} & \best{0.71} & \best{0.34} & \best{0.82} & \best{0.75} & \best{0.60} & \best{166.4} & \best{6.58} & \best{0.80} & \best{0.55} & \best{0.24} & \best{0.76} & \best{0.64} & \best{0.45} & \best{180.0} \\
		\midrule
		
		Method & \multicolumn{8}{c|}{CRF = 47} & \multicolumn{8}{c}{Average CRF=\{27,32,37,42,47\}} \\
		\cmidrule{1-1}  \cmidrule(lr){2-9}  \cmidrule(lr){10-17}
		U2Fusion~\cite{xu2020u2fusion}\venue{TPAMI 2020} & 3.22 & 0.46 & 0.26 & 0.17 & 0.50 & \third{0.22} & \third{0.26} & \second{258.2} & 4.50 & 0.56 & 0.44 & 0.24 & 0.65 & 0.45 & 0.40 & \second{235.3} \\
		DDMEF~\cite{tan2023deep}\venue{TIP 2023} & \second{3.71} & \second{0.58} & \third{0.27} & 0.17 & 0.45 & 0.17 & 0.24 & 362.3 & \second{5.49} & \second{0.76} & 0.45 & 0.24 & 0.61 & 0.41 & 0.40 & 308.3 \\
		HoLoCo~\cite{liu2023holoco}\venue{Inf Fus 2023} & 3.26 & 0.50 & 0.25 & \third{0.17} & 0.47 & 0.17 & 0.25 & 278.4 & 4.46 & 0.63 & 0.40 & 0.23 & 0.62 & 0.37 & 0.39 & \third{243.9} \\
		MEFLUT~\cite{jiang2023meflut}\venue{ICCV 2023} & 1.90 & 0.37 & 0.16 & 0.16 & 0.33 & 0.09 & 0.22 & 337.6 & 2.72 & 0.44 & 0.26 & \third{0.24} & 0.45 & 0.21 & 0.32 & 304.3 \\
		TC-MoA~\cite{zhu2024task}\venue{CVPR 2024} & 3.46 & 0.49 & \second{0.28} & \second{0.17} & \second{0.52} & \second{0.24} & 0.25 & \third{277.8} & 4.65 & 0.59 & \second{0.48} & 0.24 & \second{0.68} & \second{0.50} & 0.42 & 254.7 \\
		ReFusion~\cite{bai2025refusion}\venue{IJCV 2025} & 3.08 & \third{0.58} & 0.25 & 0.17 & \third{0.50} & 0.21 & \best{0.27} & 292.5 & 4.33 & \third{0.68} & 0.44 & 0.24 & \third{0.68} & \third{0.47} & \second{0.43} & 264.3 \\
		VDMUFusion~\cite{shi2024vdmufusion}\venue{TIP 2025} & 2.36 & 0.33 & 0.19 & 0.16 & 0.42 & 0.14 & 0.22 & 294.7 & 3.39 & 0.41 & 0.34 & 0.23 & 0.59 & 0.33 & 0.36 & 262.8 \\
		Retinex-MEF~\cite{bai2025retinex}\venue{ICCV 2025} & 2.54 & 0.29 & 0.19 & 0.16 & 0.41 & 0.15 & 0.21 & 351.7 & 3.89 & 0.37 & 0.32 & 0.24 & 0.55 & 0.31 & 0.34 & 333.6 \\
		PBFNet~\cite{he2026image}\venue{TPAMI 2026} & 3.20 & 0.44 & 0.25 & 0.17 & 0.47 & 0.19 & 0.26 & 327.6 & 4.99 & 0.59 & 0.45 & \second{0.25} & 0.66 & 0.45 & \third{0.43} & 288.9 \\
		Diff-MEF~\cite{xu2026diff}\venue{TIP 2026} & \third{3.49} & 0.50 & 0.26 & 0.16 & 0.49 & 0.20 & 0.24 & 343.0 & \third{5.11} & 0.66 & \third{0.46} & 0.24 & 0.67 & 0.47 & 0.41 & 312.1 \\
		\rowcolor{CIFRowGray} CIF (Ours) & \best{5.32} & \best{0.70} & \best{0.34} & \best{0.17} & \best{0.55} & \best{0.31} & \second{0.27} & \best{240.4} & \best{6.40} & \best{0.79} & \best{0.54} & \best{0.25} & \best{0.72} & \best{0.58} & \best{0.44} & \best{190.6} \\
		\bottomrule
	\end{tabular}%
	\vspace{-2em}
	\label{tab:mef_res}%
\end{table*}%

\section{Experiments}
\label{sec:experiments}
\vspace{-0.3em}
\subsection{Experimental Setup}
\label{sec:experimental_setup}
\vspace{-0.2em}

\noindent\textbf{Datasets and evaluation protocol.}
We evaluate the proposed CIF framework on IVIF, MFF, MEF on CIF benchmark described in Sec.~\ref{sec:cif_sources}. The training and test splits of the CIF benchmark are detailed in supplementary material. A separate model is trained for each task using CIF train splits from all CRF settings, and the same model is evaluated across all compression levels. For each task with different CRF setting, results are averaged over all corresponding test pairs, and we also report the average over the five CRF settings. Due to space limitations, detailed results at all five CRF settings are provided in supplementary material.

\begin{figure*}
    \centering
    \includegraphics[width=0.99\linewidth]{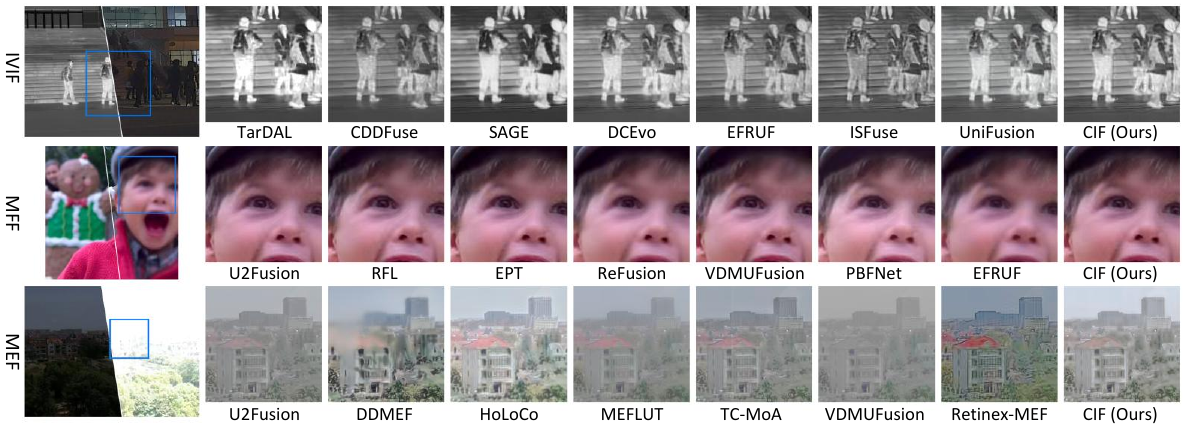}
    \vspace{-0.7em}
    \caption{\textbf{Qualitative comparisons on IVIF, MFF, MEF (CRF=37).} Enlarged results for blue-boxed regions are shown on the right.}
\vspace{-0.3em} 
\label{fig:cif_qualitative}
    \label{fig:vis}
\end{figure*}

\renewcommand{\arraystretch}{0.98}
\setlength{\tabcolsep}{13pt}
\begin{table*}[t!]
    \centering
    \scriptsize
    \vspace{-0.5em}
    \caption{\textbf{Ablation study on CIF.}
    Results are averaged over all IVIF test pairs and five CRF settings.
    Best in \best{red} and second-best in \second{blue}.
    }
    \vspace{-1em}
    \begin{tabular}{lcccccccc}
        \toprule
        Variant
        & AG$\uparrow$
        & VIFF$\uparrow$
        & $Q_{abf}$$\uparrow$
        & FMI$\uparrow$
        & $Q_W$$\uparrow$
        & $Q_E$$\uparrow$
        & $Q_Y$$\uparrow$
        & $Q_{CV}$$\downarrow$ \\
        \midrule
        \emph{w/o Prior Condition} 
        & \best{4.113} & 0.533 & 0.477 & \best{0.263}
        & 0.839 & 0.668 & 0.497 & 339.8 \\
        \emph{w/o Prior Modulation}
        & 4.011 & 0.542 & \second{0.477} & 0.262
        & 0.841 & 0.671 & \second{0.502} & \second{338.8} \\
        \emph{w/o Prior Modulation and Aggregation}
        & 3.998 & 0.537 & 0.473 & 0.260
        & \second{0.842} & 0.671 & 0.499 & 340.4 \\
        \emph{w/o Learned Weighting}
        & 4.023 & \second{0.545} & 0.477 & 0.261
        & 0.842 & \second{0.674} & 0.502 & 341.1 \\
        \emph{Full Model}
        & \second{4.050} & \best{0.548} & \best{0.479}
        & \second{0.262} & \best{0.843} & \best{0.676}
        & \best{0.503} & \best{333.4} \\
        \bottomrule
    \end{tabular}
    \vspace{-1.4em}
    \label{tab:ablation}
\end{table*}

\noindent\textbf{Implementation details.}
Each model is trained using AdamW with a batch size 8 and zero weight decay. Training comprises 60,000
optimizer updates, with one update per batch.
The initial learning rate is $10^{-4}$ and is halved every
10,000 updates. Training images are randomly cropped to
$128\times128$ patches. The shared image encoder contains four Restormer~\cite{zamir2022restormer} blocks with 64 channels. Each coding prior is represented using 16 channels, and both
score heads use 32 hidden channels. We set the modulation coefficient $\alpha=0.1$ and the suppression coefficient $\lambda=1.0$. The final layers of the modulation network and both score heads are zero-initialized. Consequently, modulation starts with unit scaling and zero offsets on the normalized features, while fusion starts with equal weights $w_1=w_2=0.5$. With the factor of two in
Eq.~\ref{eq:method_weighted_fusion}, the initial weighted
aggregation reduces to feature summation.

\noindent\textbf{Evaluation metrics and competing methods.}
We report eight metrics: average gradient (AG),
visual information fidelity for fusion (VIFF),
the edge-based fusion quality metric ($Q_{abf}$),
feature mutual information (FMI),
Piella's weighted and edge-dependent fusion quality measures
($Q_W$ and $Q_E$),
Yang's structural similarity-based fusion quality metric ($Q_Y$),
and the Chen--Varshney perceptual fusion quality metric ($Q_{CV}$).
Higher values indicate better performance for all metrics
except $Q_{CV}$.
For metrics requiring source images as references, we use
the original uncompressed observations.
We compare our CIF framework with fifteen IVIF, seven MFF, and ten
MEF representative methods, as listed in Tables~\ref{tab:ivif_res}--\ref{tab:mef_res}. All competing methods are constructed based on their official codes.

\subsection{Comparison with Existing Methods}
\label{sec:quantitative_comparison}

Tables~\ref{tab:ivif_res}--\ref{tab:mef_res} report results at CRF~27, 37, and 47, together with the averages over all five CRF levels.

\textbf{IVIF.}
As shown in Table~\ref{tab:ivif_res}, CIF achieves the best
five-level averages on seven of the eight metrics. Across CRF~27, 37, and 47, CIF consistently obtains the best
 $Q_{abf}$, $Q_W$, and $Q_E$, showing advantages
at different compression levels. In particular, its $Q_E$ ranks first at all three reported settings, with a five-level average of $0.68$, compared with $0.66$ of ReFusion, the strongest baseline on this metric. These results verify strong IVIF performance across different CRF levels, particularly at high CRF settings.

\textbf{MFF.}
Table~\ref{tab:mff_res} shows that CIF achieves the best
five-level averages on seven metrics.
This advantage is consistent across CRF~27, 37, 47,
with CIF obtaining the best results on
$Q_{abf}$, $Q_W$, $Q_E$, $Q_{CV}$ at each setting.
In particular, CIF achieves the lowest $Q_{CV}$ across
all three reported settings, with a five-level average
of $51.7$, compared with $56.5$ for EPT.
These results demonstrate the effectiveness of our CIF
framework in fusing compressed multi-focus observations.

\textbf{MEF.}
CIF also performs favorably on MEF (Table~\ref{tab:mef_res}),
obtaining the best five-level averages across
all eight metrics. Across CRF~27, 37, 47, CIF consistently achieves the best
 $Q_{abf}$, $Q_W$, $Q_E$, and $Q_{CV}$.
In particular, its five-level average $Q_{CV}$ of $190.6$
is approximately $19.0\%$ lower than U2Fusion's $235.3$,
the strongest baseline result on this metric.
These results demonstrate the applicability of the proposed CIF framework to compressed observations captured under different
exposure conditions.

\vspace{-0.3em}
\subsection{Ablation Studies}
\vspace{-0.1em}
\label{sec:ablation}

Here we examine the individual and joint contributions of
prior modulation and prior-guided aggregation in our proposed
coding-prior-driven CIF framework.
Experiments are conducted on the complete IVIF test split,
with results in Table~\ref{tab:ablation} averaged over
all test pairs and the five CRF settings.

\noindent\textbf{Ablation settings.}
Here we evaluate five variants, as shown in
Table~\ref{tab:ablation}. 
In \emph{w/o Prior Condition}, coding priors are excluded
from both image representation learning and aggregation.
In \emph{w/o Prior Modulation}, coding priors are excluded from representation learning, while prior-guided aggregation is retained. 
In \emph{w/o Prior Modulation and Aggregation}, prior
modulation is disabled and coding-prior inputs to aggregation
are set to zero.
In \emph{w/o Learned Weighting}, prior modulation is retained, while prior-guided aggregation is replaced with fixed weights $w_1=w_2=0.5$. The \emph{Full Model} corresponds to our  CIF framework.

\noindent\textbf{Component analysis.}
The full model achieves the best results on most metrics. The gains over the ablated variants support the effectiveness of the proposed components and the benefit of jointly incorporating coding priors into image representation learning and fusion.

\vspace{-0.3em}
\subsection{Qualitative Comparisons}
\vspace{-0.1em}
\label{sec:qualitative_comparison}

Fig.~\ref{fig:cif_qualitative} compares fusion results on
compressed observations across three tasks.
In the enlarged regions, CIF preserves salient pedestrians
and background structures for IVIF, retains facial details
for MFF, and maintains building details with balanced
brightness for MEF.
These visual comparisons support its effectiveness in
preserving complementary information under compression.

\vspace{-0.3em}
\section{Limitation and Broader Impact}
\vspace{-0.3em}
Our formulation considers fusion of independently compressed
observations transmitted from resource-constrained acquisition devices to a remote computing platform. The current setting focuses on pairs
coded at the same CRF quality, while practical devices may face asymmetric bandwidth constraints and require different target bitrates. Extending evaluation to diverse compression
and transmission budgets remains an important direction. More broadly, this work formulates the fundamental CIF problem to account for compression-related challenges that may arise
in the practical deployment of fusion models, providing a benchmark and offering coding-inspired insights
to guide fusion, encouraging further research toward practical
deployment.

\vspace{-0.3em}
\section{Conclusion}
\vspace{-0.1em}
\label{sec:conclusion}

In this paper, we formulate and address CIF problem in
resource-constrained scenarios.
We construct a benchmark covering diverse fusion tasks and
multiple compression levels, and propose a coding-prior-driven
framework for compressed image representation and fusion.
Future work will explore downstream detection and segmentation
under compression, focusing on preserving task-relevant
information during fusion.
We will also extend CIF to video fusion to address the greater transmission demands of video streams, while exploiting temporal coding information and maintaining consistency
across frames.

\appendix

\section{Dataset Construction Details}
\label{sec:supp_dataset}

\paragraph{Test dataset construction.}
The CIF test set contains 1,531 source pairs from ten datasets covering
infrared--visible image fusion (IVIF), multi-focus fusion (MFF), and
multi-exposure fusion (MEF). Table~\ref{tab:supp_dataset_splits}
summarizes the split for each dataset. For RealMFF, SICE, and MEFB,
we sample test pairs without replacement, initializing a separate
random number generator with seed~42 for each dataset.

For IVIF, we retain the official test splits of FMB~\cite{datasetFMB} and MSRS~\cite{datasetMSRS}, comprising
280 and 361 pairs, respectively. For LLVIP~\cite{datasetLLVIP}, we use the 347-pair test
split specified in the official split release of TDFusion~\cite{fusionTDFusion}.
For M3FD, we use the 300 pairs released by the official dataset release for
fusion evaluation~\cite{datasetM3FD}. For MFF, we sort the 710 RealMFF~\cite{zhang2020real} pairs by numerical pair ID and
randomly select 50 for testing. For MFI-WHU~\cite{datasetMFIWHU}, our test set consists of the same
30 pairs used in the comparative study of \cite{zhang2021deep}. We also include all 20 two-image pairs from Lytro~\cite{datasetLytro}
and all 13 pairs from the two-input subset of MFFW~\cite{datasetMFFW}. For MEF, we use the paired version of SICE~\cite{datasetSICE}, in which each underexposed
image is paired with the overexposed image bearing the same ID.
We sort the 589 pairs by numerical ID and randomly select 100 for
testing. For MEFB~\cite{datasetMEFB}, we retain the two exposures provided for each
scene. We sort the 100 scene names in lexicographic
order and randomly select 30 scenes for testing.

\begin{table}[h]
    \centering
    \small
    \vspace{-0.5em}
    \setlength{\tabcolsep}{8pt}
    \caption{\textbf{Training and test splits of CIF.}
    Counts refer to source image pairs before compression.}\vspace{-0.7em}
    \label{tab:supp_dataset_splits}
    \begin{tabular}{@{}llrr@{}}
        \toprule
        Task & Dataset & Train & Test \\
        \midrule
        IVIF & FMB~\cite{datasetFMB}        & 1,220 & 280 \\
             & LLVIP~\cite{datasetLLVIP}    & 1,203 & 347 \\
             & M3FD~\cite{datasetM3FD}      & 3,150 & 300 \\
             & MSRS~\cite{datasetMSRS}      & 1,083 & 361 \\
        \midrule
        MFF  & RealMFF~\cite{zhang2020real} &   660 &  50 \\
             & MFI-WHU~\cite{datasetMFIWHU} &    90 &  30 \\
             & Lytro~\cite{datasetLytro}    &     0 &  20 \\
             & MFFW$_2$~\cite{datasetMFFW}  &     0 &  13 \\
        \midrule
        MEF  & SICE~\cite{datasetSICE}      &   489 & 100 \\
             & MEFB~\cite{datasetMEFB}      &    70 &  30 \\
        \midrule
        \multicolumn{2}{l}{Total}           & 7,965 & 1,531 \\
        \bottomrule
    \end{tabular}
    \vspace{-2em}
\end{table}

\paragraph{Training dataset construction.}
The CIF training set contains 7,965 source pairs. For IVIF, we retain
the official training splits of FMB~\cite{datasetFMB} and
MSRS~\cite{datasetMSRS}, comprising 1,220 and 1,083 pairs,
respectively. For LLVIP~\cite{datasetLLVIP} and M3FD~\cite{datasetM3FD},
we follow the training splits specified in the official TDFusion
release~\cite{fusionTDFusion}, using 1,203 LLVIP pairs and 3,150
M3FD pairs. For MFF, we use the 660 RealMFF~\cite{zhang2020real} pairs remaining
after randomly selecting 50 pairs for testing. For MFI-WHU~\cite{datasetMFIWHU}, we use the same 30 test pairs
as in the comparative study of \cite{zhang2021deep} and train
on the remaining 90 pairs. For MEF, we use the 489 exposure pairs remaining after the test split
is drawn from the paired version of SICE~\cite{datasetSICE}. For MEFB~\cite{datasetMEFB}, we use the exposure pairs from the
70 scenes outside the test set for training.

Both images in each pair and all their compressed versions remain in
the same split. Section~\ref{sec:supp_metadata} describes how we generate the compressed images and their corresponding coding metadata.

\section{Codec Configuration and Metadata Parsing}
\label{sec:supp_metadata}

\paragraph{Codec configuration.}
We use x265\footnote{\url{https://www.x265.org/}} with the
\texttt{medium} preset to encode each source image independently
via intra coding configuration~\cite{sullivan2012overview}.
Grayscale inputs are represented as 8-bit YUV400 (\texttt{i400}).
Color inputs are converted from RGB to full-range 8-bit YUV444
(\texttt{i444}) using the BT.709 matrix~\cite{ITU_BT709}.
We code both images in a pair at the same CRF and repeat the
process at CRF~27, 32, 37, 42, and 47. The x265 configurations for each
image are listed below.

\begingroup
\begin{verbatim}
--input <input.yuv>
--input-res <width>x<height>
--input-csp <csp>
--input-depth 8 --output-depth 8
--fps 1 --frames 1 --preset medium
--keyint 1 --bframes 0 --no-scenecut
--ctu 64 --min-cu-size 8 --qg-size 16
--crf <CRF>
--aq-mode 2 --aq-strength 1.0
--no-cutree --ipratio 1
--sao --deblock 0:0 --scaling-list off
--range full --colormatrix bt709
--frame-threads 1 --pools none --no-wpp
--no-info --log-level debug
--recon <encoder_recon.yuv>
--output <bitstream.hevc>
\end{verbatim}
\endgroup

The input width and height include any padding applied at the right
and bottom edges to reach multiples of eight. The CRF sets the
image-level quality target, while adaptive quantization allows the
luma quantization parameter (QP) to vary within each image. These
local QP values can be obtained from the bitstream during decoding.

\begin{table}[t]
    \centering
    \small
    \setlength{\tabcolsep}{3pt}
    \caption{\textbf{Coding metadata stored for each compressed image.}
    PNG values are the decoded labels or binary indicators.}\vspace{-0.7em}
    \label{tab:cif_metadata_files}
    \begin{tabular}{@{}ll@{}}
        \toprule
        File & Stored values \\
        \midrule
        \texttt{cu\_depth.png}
            & Leaf CU depth ($0$--$3$) \\
        \texttt{qp\_y.png}
            & Local QP ($0$--$51$) \\
        \texttt{intra\_mode\_y.png}
            & Planar ($0$), DC ($1$), angular ($2$--$34$) \\
        \texttt{tu\_log2\_size.png}
            & $\log_2$ of luma TU width in pixels ($2$--$5$) \\
        \texttt{cu\_boundary.png}
            & Leaf CU perimeter ($1$), elsewhere $0$ \\
        \texttt{tu\_boundary.png}
            & Leaf TU perimeter ($1$), elsewhere $0$ \\
        \texttt{residual.npz}
            & Signed spatial-domain residual samples \\
        \bottomrule
    \end{tabular}
\vspace{-1.5em}
\end{table}

\paragraph{Metadata parsing.}
We decode each x265 bitstream with the decoder from HM-16.8%
\footnote{\url{https://vcgit.hhi.fraunhofer.de/jvet/HM/-/tags/HM-16.8}},
the official HEVC reference software. 
To extract coding metadata during bitstream parsing, we modify the
HM decoder to record the block structure, local coding parameters,
and residuals, as summarized in Algorithm~\ref{alg:cif_metadata}.
For each leaf coding unit (CU), we record its depth over the pixels
it covers. For each leaf transform unit (TU), we similarly
record the local QP, intra prediction mode, and $\log_2$ of
the TU width. We construct separate CU and TU boundary maps by
marking the one-pixel inner perimeter of each block. For each coded
component, we extract the signed residual samples immediately
before the decoder adds them to the  prediction value.

We crop all maps and residual planes to the original image dimensions
so that they align with the reconstructed image.
Table~\ref{tab:cif_metadata_files} lists the resulting files.
We save the six block maps as single-channel \texttt{uint8} PNGs
and the signed residual planes as \texttt{int16} arrays in
\texttt{residual.npz}. This archive contains the luma residual for
every image and both chroma residuals for color images. 

\section{Implementation Details}
\label{sec:supp_implementation}

\begin{algorithm}[t]
    \caption{Decoder-side metadata parsing for one image}
    \label{alg:cif_metadata}
    \small
    \begin{algorithmic}[1]
        \Require HEVC intra bitstream, original dimensions $H,W$
        \State Allocate maps at the coded dimensions and set both
        boundary masks to zero.
        \For{each leaf CU $C$ visited during decoding}
            \State Fill $C$ with its depth in the CU depth map.
            \State Mark its inner perimeter in the CU boundary mask.
            \For{each leaf transform block $T$ of component $c$ in $C$}
                \State Copy the decoded residual samples of $T$ into
                $R_c$ before adding them to the prediction.
                \If{$c$ is luma}
                    \State Fill the region of $T$ in the QP, mode, and
                    TU size maps with its local QP, intra mode, and
                    $\log_2$ width.
                    \State Mark its inner perimeter in the TU boundary mask.
                \EndIf
            \EndFor
        \EndFor
        \State Crop the reconstruction, maps, and residuals to $H\times W$.
        \State Save the six maps as PNGs and the component residuals
        $\{R_c\}$ in one NPZ file.
    \end{algorithmic}
\end{algorithm}

\paragraph{Training.}
For each fusion task, we train a single model on data from all five
CRF settings. We use the same model weights to evaluate that task
at each CRF setting.
For each training pair, we apply the same random $128\times128$ crop to both reconstructed images, their coding
metadata, and the corresponding uncompressed images. The network
takes the reconstructed images and their metadata as inputs. The
uncompressed images provide the references for the task-specific
fusion loss described in Sec.~4.4 of the main paper.

We train each model for 60,000 AdamW updates with zero weight decay,
using one batch of eight source pairs per update. The learning rate
starts at $10^{-4}$ and is halved every 10,000 updates.

\paragraph{Model configuration.}
The shared image encoder comprises four Restormer
blocks~\cite{zamir2022restormer}, each with 64 channels and eight
attention heads. Each prior encoder produces a 16-channel feature
map. For the direction prior, the 35 intra prediction modes are
mapped to learned eight-dimensional embeddings before convolution.
Both score heads use 32 hidden channels.

We set the modulation coefficient to $\alpha=0.1$ and the
suppression coefficient to $\lambda=1.0$. The final layers of
the modulator and both score heads are initialized to zero.
Thus, modulation initially preserves the normalized features,
and the two inputs receive equal weights. With the factor of two
in the aggregation rule, the fusion layer initially receives
$B_1+B_2$.

\definecolor{CIFBest}{RGB}{255,0,0}
\definecolor{CIFSecond}{RGB}{0,0,255}
\definecolor{CIFThird}{RGB}{0,0,0}
\definecolor{CIFRowGray}{RGB}{245,245,245}
\definecolor{CIFVenueGray}{RGB}{150,150,150}
\def\best#1{\textcolor{CIFBest}{\textbf{#1}}}
\def\second#1{\textcolor{CIFSecond}{\textbf{#1}}}
\def\third#1{\textcolor{CIFThird}{\underline{\textbf{#1}}}}
\def\venue#1{%
	\nobreakspace\textcolor{CIFVenueGray}{\fontsize{5pt}{6pt}\selectfont[#1]}%
}

\section{Additional Quantitative Results}
\label{sec:supp_quantitative}

\paragraph{Direct fusion across compression levels.}
Tables~\ref{tab:ivif_res_supp}, \ref{tab:mff_res_supp}, and~\ref{tab:mef_res_supp} report CRF~32 and~42, completing the five-level comparison in the main paper.
At each CRF, we average scores over pairs within each dataset and give each dataset equal weight.
Across all five levels, CIF ranks first on $Q_{abf}$, $Q_W$, and $Q_E$ for all three tasks.
The absolute scores still decrease as compression becomes stronger.
For example, from CRF~27 to~47, CIF's $Q_{abf}$ decreases from 0.62 to 0.31 on IVIF, from 0.70 to 0.37 on MFF, and from 0.71 to 0.34 on MEF.
For $Q_{CV}$, where lower is better, CIF ranks first at each CRF on MFF and MEF and second to ReFusion on IVIF.

\paragraph{Restoration before fusion.}
Compression can weaken fine details and introduce artifacts in the
source images, raising the question of whether existing fusion methods
benefit from restoring their inputs before fusion.
To examine this, we apply PromptCIR~\cite{li2024promptcir} independently
to the two compressed images and pass the restored pair to each competing
fusion method.

Tables~\ref{tab:ivif_promptcir_supp}, \ref{tab:mff_promptcir_supp}, and~\ref{tab:mef_promptcir_supp} compare baselines that restore each source independently with PromptCIR~\cite{li2024promptcir} before fusion against CIF under the main-paper protocol.
The six column groups correspond to the five test CRFs and their arithmetic mean.
CIF leads on AG, $Q_{abf}$, $Q_W$, and $Q_E$ at every CRF for all three tasks in this comparison.
On the five-CRF average, it ranks first on seven metrics for IVIF and MFF and on all eight for MEF.
Its mean $Q_{CV}$ is 51.7 on MFF and 190.6 on MEF, compared with 56.8 for EPT and 218.6 for U2Fusion, the respective best restoration-first baselines on this metric.
For IVIF, ReFusion with PromptCIR retains a lower mean $Q_{CV}$ of 324.4 compared with 333.4 for CIF.
The effect of restoration also varies across tasks for the same fusion method.
For U2Fusion, the mean $Q_{CV}$ improves from 235.3 to 218.6 on MEF and increases from 92.5 to 102.2 on MFF when PromptCIR is applied.

\begin{table*}[t!]
    \centering
    \renewcommand{\arraystretch}{1.0}
    \setlength{\tabcolsep}{4pt}
    \scriptsize
    \caption{\textbf{Quantitative comparison on IVIF in the CIF benchmark at CRF 32 and 42.}
        \best{Red}, \second{blue}, and \third{underlining} indicate the best, second-best, and third-best results, respectively.}
    \label{tab:ivif_res_supp}
    \begin{tabular}{ccccccccc|cccccccc}
        \toprule
        \multirow{2}{*}{Method} & \multicolumn{8}{c|}{CRF = 32} & \multicolumn{8}{c}{CRF = 42} \\
        \cmidrule(lr){2-9} \cmidrule(lr){10-17}
        & AG$\uparrow$ & VIFF$\uparrow$ & Qabf$\uparrow$ & FMI$\uparrow$ & $Q_W$$\uparrow$ & $Q_E$$\uparrow$ & $Q_Y$$\uparrow$ & $Q_{CV}$$\downarrow$
        & AG$\uparrow$ & VIFF$\uparrow$ & Qabf$\uparrow$ & FMI$\uparrow$ & $Q_W$$\uparrow$ & $Q_E$$\uparrow$ & $Q_Y$$\uparrow$ & $Q_{CV}$$\downarrow$ \\
        \midrule
        U2Fusion~\cite{xu2020u2fusion}\venue{TPAMI 2020} & 3.50 & 0.30 & 0.40 & 0.24 & 0.70 & 0.50 & 0.45 & 1536.7 & 2.93 & 0.24 & 0.27 & 0.20 & 0.62 & 0.35 & 0.32 & 1557.2 \\
        TarDAL~\cite{datasetM3FD}\venue{CVPR 2022} & 3.28 & 0.49 & 0.36 & 0.24 & 0.71 & 0.41 & 0.46 & 532.2 & 2.97 & 0.44 & 0.26 & 0.20 & 0.64 & 0.30 & 0.34 & 538.3 \\
        CDDFuse~\cite{zhao2023cddfuse}\venue{CVPR 2023} & 3.89 & 0.57 & 0.52 & 0.26 & 0.87 & 0.74 & 0.57 & 347.9 & 3.35 & \third{0.50} & 0.36 & 0.21 & 0.80 & 0.55 & 0.41 & 357.2 \\
        SegMIF~\cite{datasetFMB}\venue{ICCV 2023} & 2.17 & 0.34 & 0.29 & 0.25 & 0.70 & 0.39 & 0.44 & 666.3 & 1.88 & 0.30 & 0.20 & 0.20 & 0.62 & 0.26 & 0.32 & 665.2 \\
        DDFM~\cite{zhao2023ddfm}\venue{ICCV 2023}  & 2.52 & 0.45 & 0.40 & 0.25 & 0.78 & 0.52 & 0.47 & 618.2 & 2.21 & 0.40 & 0.26 & 0.20 & 0.69 & 0.36 & 0.34 & 619.3 \\
        TIMFusion~\cite{liu2024task}\venue{TPAMI 2024} & 2.97 & 0.32 & 0.40 & 0.20 & 0.68 & 0.49 & 0.37 & 717.1 & 2.59 & 0.29 & 0.27 & 0.17 & 0.62 & 0.36 & 0.27 & 708.5 \\
        FILM~\cite{zhao2024image}\venue{ICML 2024}  & 4.08 & 0.54 & \third{0.55} & 0.26 & \third{0.89} & \third{0.78} & 0.57 & 351.6 & 3.52 & 0.47 & \third{0.38} & 0.21 & \third{0.81} & \third{0.58} & 0.40 & 358.1 \\
        ReFusion~\cite{bai2025refusion}\venue{IJCV 2025} & \third{4.13} & \second{0.58} & 0.54 & 0.26 & \second{0.89} & \second{0.78} & \second{0.58} & \best{315.9} & \third{3.55} & \second{0.51} & \second{0.38} & 0.21 & \second{0.82} & \second{0.59} & \second{0.42} & \best{325.4} \\
        SAGE~\cite{wu2025every}\venue{CVPR 2025}  & 3.45 & 0.52 & 0.47 & 0.25 & 0.85 & 0.68 & 0.51 & 362.6 & 2.98 & 0.45 & 0.33 & 0.20 & 0.77 & 0.50 & 0.36 & 372.2 \\
        DCEvo~\cite{liu2025dcevo}\venue{CVPR 2025} & 3.86 & 0.55 & 0.54 & 0.26 & 0.89 & 0.77 & \third{0.57} & 362.6 & 3.33 & 0.48 & 0.37 & 0.21 & 0.81 & 0.57 & 0.41 & 370.6 \\
        EFRUF~\cite{wang2026general}\venue{TPAMI 2026} & 3.75 & \third{0.58} & 0.53 & 0.26 & 0.88 & 0.75 & 0.55 & 383.5 & 3.21 & 0.50 & 0.36 & 0.21 & 0.80 & 0.56 & 0.40 & 392.1 \\
        ISFuse~\cite{wang2026multi}\venue{CVPR 2026} & \second{4.24} & 0.55 & 0.49 & 0.25 & 0.85 & 0.69 & 0.52 & 535.2 & \second{3.57} & 0.46 & 0.35 & 0.21 & 0.77 & 0.51 & 0.37 & 536.0 \\
        CLDyN~\cite{yang2026customized}\venue{CVPR 2026} & 3.67 & 0.51 & \second{0.55} & \second{0.27} & 0.88 & 0.76 & 0.56 & 335.7 & 3.15 & 0.44 & 0.37 & \third{0.22} & 0.79 & 0.55 & 0.40 & 344.6 \\
        UniFusion~\cite{li2026unifusion}\venue{CVPR 2026} & 3.93 & 0.56 & 0.55 & 0.27 & 0.88 & 0.77 & 0.57 & \third{334.6} & 3.39 & 0.49 & 0.37 & 0.21 & 0.80 & 0.57 & 0.41 & \third{342.0} \\
        P2Fusion~\cite{shi2026p}\venue{ECCV 2026} & 3.97 & 0.54 & 0.54 & \third{0.27} & 0.88 & 0.77 & 0.57 & 373.1 & 3.45 & 0.47 & 0.38 & \second{0.22} & 0.81 & 0.58 & \third{0.41} & 378.8 \\
        \rowcolor{CIFRowGray} CIF (Ours) & \best{4.33} & \best{0.59} & \best{0.57} & \best{0.28} & \best{0.89} & \best{0.79} & \best{0.58} & \second{323.2} & \best{3.92} & \best{0.53} & \best{0.41} & \best{0.24} & \best{0.82} & \best{0.62} & \best{0.43} & \second{338.2} \\
        \bottomrule
    \end{tabular}
\end{table*}

\begin{table*}[t!]
    \centering
    \renewcommand{\arraystretch}{1.0}
    \setlength{\tabcolsep}{4pt}
    \scriptsize
    \caption{\textbf{Quantitative comparison on MFF in the CIF benchmark at CRF 32 and 42.}
        \best{Red}, \second{blue}, and \third{underlining} indicate the best, second-best, and third-best results, respectively.}
    \label{tab:mff_res_supp}
    \begin{tabular}{ccccccccc|cccccccc}
        \toprule
        \multirow{2}{*}{Method} & \multicolumn{8}{c|}{CRF = 32} & \multicolumn{8}{c}{CRF = 42} \\
        \cmidrule(lr){2-9} \cmidrule(lr){10-17}
        & AG$\uparrow$ & VIFF$\uparrow$ & Qabf$\uparrow$ & FMI$\uparrow$ & $Q_W$$\uparrow$ & $Q_E$$\uparrow$ & $Q_Y$$\uparrow$ & $Q_{CV}$$\downarrow$
        & AG$\uparrow$ & VIFF$\uparrow$ & Qabf$\uparrow$ & FMI$\uparrow$ & $Q_W$$\uparrow$ & $Q_E$$\uparrow$ & $Q_Y$$\uparrow$ & $Q_{CV}$$\downarrow$ \\
        \midrule
        U2Fusion~\cite{xu2020u2fusion}\venue{TPAMI 2020} & 6.49 & \best{0.94} & 0.59 & 0.39 & 0.90 & 0.75 & 0.70 & 83.4 & 5.60 & \best{0.82} & 0.45 & \second{0.32} & 0.82 & 0.57 & 0.55 & 92.3 \\
        RFL~\cite{wang2022self}\venue{TIP 2022} & \third{6.70} & 0.89 & \third{0.63} & \third{0.40} & \third{0.92} & \second{0.82} & \second{0.75} & \third{43.0} & \third{5.63} & 0.76 & 0.45 & 0.31 & 0.83 & 0.60 & 0.55 & \second{59.3} \\
        EPT~\cite{wang2023multi}\venue{IJCV 2023} & \second{6.70} & 0.89 & 0.63 & \second{0.40} & 0.92 & \third{0.82} & \third{0.75} & \second{42.6} & 5.62 & 0.76 & 0.45 & 0.31 & 0.83 & 0.59 & 0.55 & \third{59.4} \\
        ReFusion~\cite{bai2025refusion}\venue{IJCV 2025} & 6.41 & \second{0.92} & 0.62 & 0.40 & 0.92 & 0.81 & 0.73 & 50.2 & 5.41 & \second{0.80} & 0.45 & \third{0.32} & 0.83 & 0.58 & \second{0.57} & 65.4 \\
        VDMUFusion~\cite{shi2024vdmufusion}\venue{TIP 2025} & 4.71 & 0.76 & 0.55 & 0.38 & 0.86 & 0.64 & 0.67 & 92.8 & 4.09 & 0.68 & 0.40 & 0.31 & 0.77 & 0.44 & 0.55 & 107.4 \\
        PBFNet~\cite{he2026image}\venue{TPAMI 2026} & 6.56 & \third{0.90} & 0.63 & 0.40 & 0.92 & 0.82 & 0.74 & 48.9 & 5.63 & 0.79 & \third{0.45} & 0.32 & \third{0.83} & \third{0.60} & 0.56 & 63.5 \\
        EFRUF~\cite{wang2026general}\venue{TPAMI 2026} & \best{6.71} & 0.90 & \second{0.63} & 0.40 & \second{0.92} & 0.82 & 0.74 & 67.9 & \second{5.71} & 0.79 & \second{0.46} & 0.31 & \second{0.83} & \second{0.60} & \third{0.56} & 82.0 \\
        \rowcolor{CIFRowGray} CIF (Ours) & 6.66 & 0.90 & \best{0.64} & \best{0.41} & \best{0.93} & \best{0.83} & \best{0.75} & \best{39.4} & \best{5.81} & \third{0.80} & \best{0.47} & \best{0.33} & \best{0.84} & \best{0.62} & \best{0.58} & \best{53.1} \\
        \bottomrule
    \end{tabular}
\end{table*}

\begin{table*}[t!]
    \centering
    \renewcommand{\arraystretch}{1.0}
    \setlength{\tabcolsep}{4pt}
    \scriptsize
    \caption{\textbf{Quantitative comparison on MEF in the CIF benchmark at CRF 32 and 42.}
        \best{Red}, \second{blue}, and \third{underlining} indicate the best, second-best, and third-best results, respectively.}
    \label{tab:mef_res_supp}
    \begin{tabular}{ccccccccc|cccccccc}
        \toprule
        \multirow{2}{*}{Method} & \multicolumn{8}{c|}{CRF = 32} & \multicolumn{8}{c}{CRF = 42} \\
        \cmidrule(lr){2-9} \cmidrule(lr){10-17}
        & AG$\uparrow$ & VIFF$\uparrow$ & Qabf$\uparrow$ & FMI$\uparrow$ & $Q_W$$\uparrow$ & $Q_E$$\uparrow$ & $Q_Y$$\uparrow$ & $Q_{CV}$$\downarrow$
        & AG$\uparrow$ & VIFF$\uparrow$ & Qabf$\uparrow$ & FMI$\uparrow$ & $Q_W$$\uparrow$ & $Q_E$$\uparrow$ & $Q_Y$$\uparrow$ & $Q_{CV}$$\downarrow$ \\
        \midrule
        U2Fusion~\cite{xu2020u2fusion}\venue{TPAMI 2020} & 5.13 & 0.61 & 0.53 & 0.27 & 0.71 & 0.56 & 0.47 & \second{226.7} & 4.07 & 0.52 & 0.36 & 0.19 & 0.61 & 0.37 & 0.33 & \second{236.5} \\
        DDMEF~\cite{tan2023deep}\venue{TIP 2023} & \second{6.38} & \best{0.86} & 0.55 & 0.28 & 0.68 & 0.52 & 0.49 & 280.8 & \second{4.83} & \second{0.68} & \third{0.36} & 0.19 & 0.56 & 0.32 & 0.32 & 326.6 \\
        HoLoCo~\cite{liu2023holoco}\venue{Inf Fus 2023} & 5.04 & 0.69 & 0.47 & 0.26 & 0.68 & 0.46 & 0.46 & \third{230.5} & 4.06 & 0.59 & 0.33 & 0.20 & 0.58 & 0.30 & 0.33 & \third{246.8} \\
        MEFLUT~\cite{jiang2023meflut}\venue{ICCV 2023} & 3.13 & 0.47 & 0.31 & \third{0.29} & 0.51 & 0.27 & 0.37 & 290.0 & 2.40 & 0.41 & 0.21 & 0.19 & 0.42 & 0.16 & 0.27 & 309.5 \\
        TC-MoA~\cite{zhu2024task}\venue{CVPR 2024} & 5.22 & 0.65 & \second{0.58} & 0.28 & \third{0.76} & \second{0.63} & 0.51 & 244.9 & 4.26 & 0.55 & \second{0.39} & \second{0.20} & \second{0.64} & \second{0.42} & 0.34 & 257.5 \\
        ReFusion~\cite{bai2025refusion}\venue{IJCV 2025} & 4.98 & 0.73 & 0.54 & 0.29 & \second{0.77} & \third{0.60} & \third{0.52} & 253.3 & 3.85 & \third{0.63} & 0.34 & 0.19 & \third{0.63} & \third{0.37} & \second{0.35} & 266.5 \\
        VDMUFusion~\cite{shi2024vdmufusion}\venue{TIP 2025} & 3.89 & 0.45 & 0.42 & 0.28 & 0.66 & 0.43 & 0.43 & 249.4 & 3.02 & 0.38 & 0.26 & 0.19 & 0.54 & 0.26 & 0.29 & 270.6 \\
        Retinex-MEF~\cite{bai2025retinex}\venue{ICCV 2025} & 4.57 & 0.41 & 0.39 & 0.28 & 0.62 & 0.40 & 0.41 & 328.5 & 3.37 & 0.34 & 0.26 & 0.19 & 0.51 & 0.25 & 0.28 & 331.9 \\
        PBFNet~\cite{he2026image}\venue{TPAMI 2026} & 5.90 & 0.67 & 0.56 & \second{0.29} & 0.74 & 0.59 & \second{0.52} & 272.8 & 4.30 & 0.53 & 0.35 & \third{0.20} & 0.61 & 0.36 & \third{0.35} & 292.5 \\
        Diff-MEF~\cite{xu2026diff}\venue{TIP 2026} & \third{5.92} & \third{0.74} & \third{0.57} & 0.28 & 0.76 & 0.60 & 0.50 & 298.7 & \third{4.50} & 0.60 & 0.36 & 0.19 & 0.62 & 0.37 & 0.33 & 317.5 \\
        \rowcolor{CIFRowGray} CIF (Ours) & \best{6.95} & \second{0.84} & \best{0.65} & \best{0.29} & \best{0.80} & \best{0.72} & \best{0.54} & \best{171.3} & \best{5.96} & \best{0.75} & \best{0.44} & \best{0.20} & \best{0.67} & \best{0.49} & \best{0.36} & \best{194.9} \\
        \bottomrule
    \end{tabular}
\end{table*}

\begin{table*}[t!]
    \centering
    \renewcommand{\arraystretch}{1.0}
    \setlength{\tabcolsep}{3.5pt}
    \scriptsize
    \caption{\textbf{IVIF comparison with PromptCIR-based baselines.}
        For the baselines, each source image is restored with PromptCIR~\cite{li2024promptcir} before fusion.
        CIF (Ours) uses the same evaluation protocol as in the main paper.
        Scores are first averaged within each dataset and then averaged equally across the four datasets.
        The last group reports the mean over the five CRF levels.
        \best{Red}, \second{blue}, and \third{underlining} indicate the best, second-best, and third-best results, respectively.}
    \label{tab:ivif_promptcir_supp}
    \begin{tabular}{ccccccccc|cccccccc}
        \toprule
        \multirow{2}{*}{Method} & \multicolumn{8}{c|}{CRF = 27} & \multicolumn{8}{c}{CRF = 32} \\
        \cmidrule(lr){2-9} \cmidrule(lr){10-17}
        & AG$\uparrow$ & VIFF$\uparrow$ & Qabf$\uparrow$ & FMI$\uparrow$ & $Q_W$$\uparrow$ & $Q_E$$\uparrow$ & $Q_Y$$\uparrow$ & $Q_{CV}$$\downarrow$
        & AG$\uparrow$ & VIFF$\uparrow$ & Qabf$\uparrow$ & FMI$\uparrow$ & $Q_W$$\uparrow$ & $Q_E$$\uparrow$ & $Q_Y$$\uparrow$ & $Q_{CV}$$\downarrow$ \\
        \midrule
        U2Fusion~\cite{xu2020u2fusion}\venue{TPAMI 2020} & 3.55 & 0.31 & 0.45 & 0.27 & 0.71 & 0.52 & 0.52 & 1533.1 & 3.40 & 0.30 & 0.40 & 0.25 & 0.70 & 0.50 & 0.45 & 1535.3 \\
        TarDAL~\cite{datasetM3FD}\venue{CVPR 2022} & 3.28 & 0.50 & 0.40 & 0.27 & 0.72 & 0.44 & 0.51 & 532.6 & 3.17 & 0.49 & 0.36 & 0.25 & 0.71 & 0.42 & 0.46 & 532.8 \\
        CDDFuse~\cite{zhao2023cddfuse}\venue{CVPR 2023} & 3.93 & 0.59 & 0.58 & 0.29 & 0.89 & 0.77 & 0.64 & 347.7 & 3.80 & \third{0.58} & 0.52 & 0.26 & 0.88 & 0.74 & 0.57 & 348.7 \\
        SegMIF~\cite{datasetFMB}\venue{ICCV 2023} & 2.17 & 0.35 & 0.32 & 0.28 & 0.71 & 0.40 & 0.48 & 666.4 & 2.11 & 0.34 & 0.29 & 0.25 & 0.70 & 0.38 & 0.43 & 665.1 \\
        DDFM~\cite{zhao2023ddfm}\venue{ICCV 2023} & 2.60 & 0.46 & 0.44 & 0.28 & 0.78 & 0.54 & 0.53 & 615.1 & 2.51 & 0.45 & 0.39 & 0.26 & 0.77 & 0.51 & 0.48 & 614.3 \\
        TIMFusion~\cite{liu2024task}\venue{TPAMI 2024} & 2.91 & 0.32 & 0.43 & 0.22 & 0.69 & 0.51 & 0.41 & 726.0 & 2.85 & 0.32 & 0.39 & 0.21 & 0.68 & 0.49 & 0.37 & 722.6 \\
        FILM~\cite{zhao2024image}\venue{ICML 2024} & 4.12 & 0.55 & \third{0.61} & 0.29 & \third{0.90} & \third{0.81} & 0.63 & 350.8 & 3.98 & 0.54 & \third{0.55} & 0.27 & \third{0.89} & \third{0.78} & 0.57 & 351.5 \\
        ReFusion~\cite{bai2025refusion}\venue{IJCV 2025} & \third{4.18} & \best{0.60} & 0.60 & 0.30 & \second{0.90} & \second{0.81} & \second{0.64} & \best{315.6} & \third{4.03} & \second{0.58} & 0.55 & 0.27 & \second{0.89} & \second{0.78} & \second{0.58} & \best{316.7} \\
        SAGE~\cite{wu2025every}\venue{CVPR 2025} & 3.47 & 0.53 & 0.52 & 0.28 & 0.86 & 0.71 & 0.57 & 361.8 & 3.35 & 0.52 & 0.47 & 0.25 & 0.85 & 0.68 & 0.51 & 362.4 \\
        DCEvo~\cite{liu2025dcevo}\venue{CVPR 2025} & 3.89 & 0.57 & 0.60 & 0.30 & 0.90 & 0.80 & \third{0.64} & 362.2 & 3.76 & 0.55 & 0.54 & 0.27 & 0.89 & 0.77 & \third{0.58} & 363.0 \\
        EFRUF~\cite{wang2026general}\venue{TPAMI 2026} & 3.81 & \third{0.59} & 0.58 & 0.29 & 0.89 & 0.78 & 0.61 & 382.6 & 3.66 & 0.57 & 0.53 & 0.27 & 0.88 & 0.75 & 0.56 & 383.1 \\
        ISFuse~\cite{wang2026multi}\venue{CVPR 2026} & \second{4.28} & 0.56 & 0.54 & 0.28 & 0.86 & 0.72 & 0.59 & 533.1 & \second{4.10} & 0.55 & 0.50 & 0.26 & 0.85 & 0.69 & 0.52 & 532.3 \\
        CLDyN~\cite{yang2026customized}\venue{CVPR 2026} & 3.72 & 0.53 & \second{0.62} & \second{0.30} & 0.89 & 0.79 & 0.62 & 334.5 & 3.58 & 0.51 & \second{0.55} & \second{0.27} & 0.88 & 0.76 & 0.56 & 335.5 \\
        UniFusion~\cite{li2026unifusion}\venue{CVPR 2026} & 3.96 & 0.58 & 0.61 & \third{0.30} & 0.89 & 0.80 & 0.63 & \third{334.3} & 3.83 & 0.56 & 0.55 & \third{0.27} & 0.88 & 0.77 & 0.57 & \third{334.9} \\
        P2Fusion~\cite{shi2026p}\venue{ECCV 2026} & 4.01 & 0.55 & 0.59 & 0.29 & 0.89 & 0.79 & 0.63 & 375.6 & 3.89 & 0.54 & 0.54 & 0.27 & 0.88 & 0.77 & 0.57 & 375.6 \\
        \rowcolor{CIFRowGray} CIF (Ours) & \best{4.41} & \second{0.60} & \best{0.62} & \best{0.31} & \best{0.90} & \best{0.82} & \best{0.65} & \second{318.8} & \best{4.33} & \best{0.59} & \best{0.57} & \best{0.28} & \best{0.89} & \best{0.79} & \best{0.58} & \second{323.2} \\

        \midrule
        \multirow{2}{*}{Method} & \multicolumn{8}{c|}{CRF = 37} & \multicolumn{8}{c}{CRF = 42} \\
        \cmidrule(lr){2-9} \cmidrule(lr){10-17}
        & AG$\uparrow$ & VIFF$\uparrow$ & Qabf$\uparrow$ & FMI$\uparrow$ & $Q_W$$\uparrow$ & $Q_E$$\uparrow$ & $Q_Y$$\uparrow$ & $Q_{CV}$$\downarrow$
        & AG$\uparrow$ & VIFF$\uparrow$ & Qabf$\uparrow$ & FMI$\uparrow$ & $Q_W$$\uparrow$ & $Q_E$$\uparrow$ & $Q_Y$$\uparrow$ & $Q_{CV}$$\downarrow$ \\
        \midrule
        U2Fusion~\cite{xu2020u2fusion}\venue{TPAMI 2020} & 3.19 & 0.28 & 0.34 & 0.22 & 0.68 & 0.45 & 0.38 & 1540.9 & 2.88 & 0.24 & 0.27 & 0.20 & 0.62 & 0.35 & 0.32 & 1555.2 \\
        TarDAL~\cite{datasetM3FD}\venue{CVPR 2022} & 3.05 & 0.47 & 0.31 & 0.23 & 0.69 & 0.38 & 0.41 & 534.1 & 2.90 & 0.44 & 0.26 & 0.21 & 0.65 & 0.30 & 0.35 & 538.7 \\
        CDDFuse~\cite{zhao2023cddfuse}\venue{CVPR 2023} & 3.60 & \third{0.55} & 0.45 & 0.24 & 0.85 & 0.68 & 0.50 & 351.3 & 3.30 & \third{0.51} & 0.36 & 0.21 & 0.80 & 0.55 & 0.41 & 358.0 \\
        SegMIF~\cite{datasetFMB}\venue{ICCV 2023} & 2.01 & 0.32 & 0.25 & 0.23 & 0.68 & 0.34 & 0.38 & 665.5 & 1.86 & 0.30 & 0.20 & 0.20 & 0.62 & 0.26 & 0.33 & 665.2 \\
        DDFM~\cite{zhao2023ddfm}\venue{ICCV 2023} & 2.39 & 0.43 & 0.33 & 0.23 & 0.74 & 0.46 & 0.42 & 615.5 & 2.22 & 0.39 & 0.26 & 0.21 & 0.69 & 0.36 & 0.36 & 616.7 \\
        TIMFusion~\cite{liu2024task}\venue{TPAMI 2024} & 2.75 & 0.31 & 0.34 & 0.19 & 0.66 & 0.44 & 0.32 & 719.5 & 2.55 & 0.29 & 0.27 & 0.17 & 0.62 & 0.35 & 0.27 & 716.0 \\
        FILM~\cite{zhao2024image}\venue{ICML 2024} & 3.78 & 0.51 & \second{0.47} & 0.24 & \third{0.87} & \third{0.71} & 0.49 & 353.1 & 3.47 & 0.47 & \third{0.38} & 0.22 & \third{0.81} & \third{0.59} & 0.41 & 358.3 \\
        ReFusion~\cite{bai2025refusion}\venue{IJCV 2025} & \third{3.82} & \second{0.55} & \third{0.47} & 0.24 & \second{0.87} & \second{0.72} & \second{0.50} & \best{319.2} & \second{3.50} & \second{0.51} & \second{0.38} & 0.22 & \second{0.82} & \second{0.60} & \second{0.42} & \best{325.9} \\
        SAGE~\cite{wu2025every}\venue{CVPR 2025} & 3.19 & 0.49 & 0.41 & 0.23 & 0.82 & 0.62 & 0.44 & 364.7 & 2.93 & 0.45 & 0.33 & 0.20 & 0.77 & 0.50 & 0.37 & 371.8 \\
        DCEvo~\cite{liu2025dcevo}\venue{CVPR 2025} & 3.57 & 0.53 & 0.46 & 0.24 & 0.86 & 0.70 & \third{0.50} & 364.7 & 3.28 & 0.48 & 0.37 & 0.22 & 0.81 & 0.57 & \third{0.42} & 370.8 \\
        EFRUF~\cite{wang2026general}\venue{TPAMI 2026} & 3.47 & 0.55 & 0.45 & 0.24 & 0.86 & 0.69 & 0.49 & 385.0 & 3.17 & 0.50 & 0.36 & 0.22 & 0.80 & 0.56 & 0.41 & 391.6 \\
        ISFuse~\cite{wang2026multi}\venue{CVPR 2026} & \second{3.85} & 0.51 & 0.43 & 0.23 & 0.83 & 0.63 & 0.46 & 532.1 & \third{3.49} & 0.46 & 0.35 & 0.21 & 0.77 & 0.51 & 0.38 & 534.3 \\
        CLDyN~\cite{yang2026customized}\venue{CVPR 2026} & 3.39 & 0.49 & 0.47 & \third{0.24} & 0.85 & 0.69 & 0.49 & 337.7 & 3.11 & 0.45 & 0.37 & \third{0.22} & 0.79 & 0.55 & 0.40 & 344.7 \\
        UniFusion~\cite{li2026unifusion}\venue{CVPR 2026} & 3.64 & 0.54 & 0.47 & 0.24 & 0.86 & 0.71 & 0.50 & \third{336.4} & 3.34 & 0.49 & 0.38 & 0.22 & 0.81 & 0.58 & 0.41 & \third{342.3} \\
        P2Fusion~\cite{shi2026p}\venue{ECCV 2026} & 3.71 & 0.51 & 0.47 & \second{0.24} & 0.86 & 0.70 & 0.50 & 375.6 & 3.43 & 0.47 & 0.38 & \second{0.22} & 0.81 & 0.58 & 0.42 & 379.7 \\
        \rowcolor{CIFRowGray} CIF (Ours) & \best{4.18} & \best{0.57} & \best{0.49} & \best{0.26} & \best{0.87} & \best{0.73} & \best{0.51} & \second{328.4} & \best{3.92} & \best{0.53} & \best{0.41} & \best{0.24} & \best{0.82} & \best{0.62} & \best{0.43} & \second{338.2} \\

        \midrule
        \multirow{2}{*}{Method} & \multicolumn{8}{c|}{CRF = 47} & \multicolumn{8}{c}{Average CRF = \{27, 32, 37, 42, 47\}} \\
        \cmidrule(lr){2-9} \cmidrule(lr){10-17}
        & AG$\uparrow$ & VIFF$\uparrow$ & Qabf$\uparrow$ & FMI$\uparrow$ & $Q_W$$\uparrow$ & $Q_E$$\uparrow$ & $Q_Y$$\uparrow$ & $Q_{CV}$$\downarrow$
        & AG$\uparrow$ & VIFF$\uparrow$ & Qabf$\uparrow$ & FMI$\uparrow$ & $Q_W$$\uparrow$ & $Q_E$$\uparrow$ & $Q_Y$$\uparrow$ & $Q_{CV}$$\downarrow$ \\
        \midrule
        U2Fusion~\cite{xu2020u2fusion}\venue{TPAMI 2020} & 2.37 & 0.19 & 0.19 & 0.18 & 0.52 & 0.21 & 0.25 & 1584.7 & 3.08 & 0.26 & 0.33 & 0.22 & 0.65 & 0.41 & 0.38 & 1549.8 \\
        TarDAL~\cite{datasetM3FD}\venue{CVPR 2022} & 2.61 & 0.39 & 0.21 & 0.19 & 0.56 & 0.19 & 0.28 & 555.1 & 3.00 & 0.46 & 0.31 & 0.23 & 0.67 & 0.35 & 0.40 & 538.7 \\
        CDDFuse~\cite{zhao2023cddfuse}\venue{CVPR 2023} & 2.81 & \second{0.44} & 0.27 & 0.19 & 0.69 & 0.35 & 0.32 & 376.3 & 3.49 & \third{0.53} & 0.44 & 0.24 & 0.82 & 0.62 & 0.49 & 356.4 \\
        SegMIF~\cite{datasetFMB}\venue{ICCV 2023} & 1.60 & 0.25 & 0.15 & 0.18 & 0.53 & 0.16 & 0.26 & 670.2 & 1.95 & 0.31 & 0.24 & 0.23 & 0.65 & 0.31 & 0.38 & 666.5 \\
        DDFM~\cite{zhao2023ddfm}\venue{ICCV 2023} & 1.94 & 0.34 & 0.19 & 0.19 & 0.59 & 0.22 & 0.29 & 620.6 & 2.33 & 0.41 & 0.32 & 0.23 & 0.71 & 0.42 & 0.41 & 616.4 \\
        TIMFusion~\cite{liu2024task}\venue{TPAMI 2024} & 2.19 & 0.26 & 0.20 & 0.15 & 0.53 & 0.22 & 0.20 & 721.3 & 2.65 & 0.30 & 0.33 & 0.19 & 0.64 & 0.40 & 0.31 & 721.1 \\
        FILM~\cite{zhao2024image}\venue{ICML 2024} & \third{2.97} & 0.40 & \third{0.28} & 0.20 & \third{0.70} & \third{0.38} & 0.32 & 372.7 & 3.66 & 0.49 & \second{0.46} & 0.24 & \third{0.84} & \third{0.65} & 0.48 & 357.3 \\
        ReFusion~\cite{bai2025refusion}\venue{IJCV 2025} & \second{2.98} & \third{0.44} & \second{0.28} & 0.19 & \second{0.71} & \second{0.39} & \second{0.33} & \best{344.7} & \third{3.70} & \second{0.54} & \third{0.46} & 0.24 & \second{0.84} & \second{0.66} & \second{0.49} & \best{324.4} \\
        SAGE~\cite{wu2025every}\venue{CVPR 2025} & 2.50 & 0.39 & 0.24 & 0.18 & 0.66 & 0.32 & 0.29 & 391.5 & 3.09 & 0.48 & 0.39 & 0.23 & 0.79 & 0.57 & 0.43 & 370.4 \\
        DCEvo~\cite{liu2025dcevo}\venue{CVPR 2025} & 2.80 & 0.42 & 0.28 & 0.19 & 0.70 & 0.37 & 0.32 & 389.2 & 3.46 & 0.51 & 0.45 & 0.24 & 0.83 & 0.64 & \third{0.49} & 370.0 \\
        EFRUF~\cite{wang2026general}\venue{TPAMI 2026} & 2.68 & 0.42 & 0.27 & 0.19 & 0.69 & 0.36 & 0.32 & 409.4 & 3.36 & 0.53 & 0.44 & 0.24 & 0.82 & 0.63 & 0.48 & 390.3 \\
        ISFuse~\cite{wang2026multi}\venue{CVPR 2026} & 2.92 & 0.39 & 0.26 & 0.19 & 0.67 & 0.33 & 0.30 & 543.4 & \second{3.73} & 0.50 & 0.42 & 0.24 & 0.80 & 0.58 & 0.45 & 535.0 \\
        CLDyN~\cite{yang2026customized}\venue{CVPR 2026} & 2.64 & 0.38 & 0.27 & \third{0.20} & 0.68 & 0.34 & 0.31 & 365.1 & 3.29 & 0.47 & 0.45 & \second{0.25} & 0.82 & 0.63 & 0.48 & 343.5 \\
        UniFusion~\cite{li2026unifusion}\venue{CVPR 2026} & 2.84 & 0.42 & 0.28 & 0.19 & 0.70 & 0.37 & 0.32 & \third{359.8} & 3.52 & 0.52 & 0.45 & 0.24 & 0.83 & 0.64 & 0.49 & \third{341.5} \\
        P2Fusion~\cite{shi2026p}\venue{ECCV 2026} & 2.94 & 0.40 & 0.28 & \second{0.20} & 0.70 & 0.37 & \third{0.32} & 396.3 & 3.59 & 0.50 & 0.45 & \third{0.25} & 0.83 & 0.64 & 0.49 & 380.6 \\
        \rowcolor{CIFRowGray} CIF (Ours) & \best{3.41} & \best{0.46} & \best{0.31} & \best{0.22} & \best{0.72} & \best{0.42} & \best{0.34} & \second{358.5} & \best{4.05} & \best{0.55} & \best{0.48} & \best{0.26} & \best{0.84} & \best{0.68} & \best{0.50} & \second{333.4} \\
        \bottomrule
    \end{tabular}
\end{table*}

\begin{table*}[t!]
    \centering
    \renewcommand{\arraystretch}{1.0}
    \setlength{\tabcolsep}{3.5pt}
    \scriptsize
    \caption{\textbf{MFF comparison with PromptCIR-based baselines.}
        For the baselines, each source image is restored with PromptCIR~\cite{li2024promptcir} before fusion.
        CIF (Ours) uses the same evaluation protocol as in the main paper.
        Scores are first averaged within each dataset and then averaged equally across the four datasets.
        The last group reports the mean over the five CRF levels.
        The EFRUF scores for MFI-WHU use BT.601 luminance.
        \best{Red}, \second{blue}, and \third{underlining} indicate the best, second-best, and third-best results, respectively.}
    \label{tab:mff_promptcir_supp}
    \begin{tabular}{ccccccccc|cccccccc}
        \toprule
        \multirow{2}{*}{Method} & \multicolumn{8}{c|}{CRF = 27} & \multicolumn{8}{c}{CRF = 32} \\
        \cmidrule(lr){2-9} \cmidrule(lr){10-17}
        & AG$\uparrow$ & VIFF$\uparrow$ & Qabf$\uparrow$ & FMI$\uparrow$ & $Q_W$$\uparrow$ & $Q_E$$\uparrow$ & $Q_Y$$\uparrow$ & $Q_{CV}$$\downarrow$
        & AG$\uparrow$ & VIFF$\uparrow$ & Qabf$\uparrow$ & FMI$\uparrow$ & $Q_W$$\uparrow$ & $Q_E$$\uparrow$ & $Q_Y$$\uparrow$ & $Q_{CV}$$\downarrow$ \\
        \midrule
        U2Fusion~\cite{xu2020u2fusion}\venue{TPAMI 2020} & 6.55 & \best{0.96} & 0.63 & 0.43 & 0.90 & 0.78 & 0.76 & 93.3 & 6.36 & \best{0.93} & 0.60 & 0.40 & 0.90 & 0.75 & 0.71 & 93.0 \\
        RFL~\cite{wang2022self}\venue{TIP 2022} & \second{6.70} & 0.91 & \second{0.69} & \best{0.46} & \third{0.93} & \second{0.85} & \best{0.81} & \second{42.2} & \second{6.51} & 0.89 & \third{0.63} & \best{0.41} & \third{0.92} & \second{0.83} & \best{0.75} & \third{43.4} \\
        EPT~\cite{wang2023multi}\venue{IJCV 2023} & \third{6.69} & 0.91 & 0.69 & \second{0.46} & 0.93 & 0.85 & \second{0.81} & \third{42.6} & \third{6.51} & 0.89 & 0.63 & \second{0.41} & 0.92 & 0.82 & \second{0.75} & \second{42.7} \\
        ReFusion~\cite{bai2025refusion}\venue{IJCV 2025} & 6.46 & \second{0.94} & 0.68 & 0.45 & 0.92 & 0.83 & 0.79 & 50.4 & 6.28 & \second{0.92} & 0.63 & 0.41 & 0.92 & 0.81 & 0.74 & 49.7 \\
        VDMUFusion~\cite{shi2024vdmufusion}\venue{TIP 2025} & 4.75 & 0.78 & 0.59 & 0.41 & 0.87 & 0.66 & 0.71 & 91.1 & 4.63 & 0.76 & 0.55 & 0.39 & 0.86 & 0.64 & 0.67 & 92.4 \\
        PBFNet~\cite{he2026image}\venue{TPAMI 2026} & 6.52 & \third{0.92} & 0.69 & 0.45 & 0.93 & 0.85 & 0.80 & 48.3 & 6.36 & \third{0.90} & 0.63 & 0.41 & 0.92 & 0.82 & 0.74 & 49.1 \\
        EFRUF~\cite{wang2026general}\venue{TPAMI 2026} & 6.67 & 0.92 & \third{0.69} & 0.45 & \second{0.93} & \third{0.85} & 0.80 & 68.0 & 6.50 & 0.90 & \second{0.64} & 0.41 & \second{0.92} & \third{0.83} & 0.75 & 68.8 \\
        \rowcolor{CIFRowGray} CIF (Ours) & \best{6.80} & 0.91 & \best{0.70} & \third{0.45} & \best{0.94} & \best{0.86} & \third{0.81} & \best{37.9} & \best{6.66} & 0.90 & \best{0.64} & \third{0.41} & \best{0.93} & \best{0.83} & \third{0.75} & \best{39.4} \\

        \midrule
        \multirow{2}{*}{Method} & \multicolumn{8}{c|}{CRF = 37} & \multicolumn{8}{c}{CRF = 42} \\
        \cmidrule(lr){2-9} \cmidrule(lr){10-17}
        & AG$\uparrow$ & VIFF$\uparrow$ & Qabf$\uparrow$ & FMI$\uparrow$ & $Q_W$$\uparrow$ & $Q_E$$\uparrow$ & $Q_Y$$\uparrow$ & $Q_{CV}$$\downarrow$
        & AG$\uparrow$ & VIFF$\uparrow$ & Qabf$\uparrow$ & FMI$\uparrow$ & $Q_W$$\uparrow$ & $Q_E$$\uparrow$ & $Q_Y$$\uparrow$ & $Q_{CV}$$\downarrow$ \\
        \midrule
        U2Fusion~\cite{xu2020u2fusion}\venue{TPAMI 2020} & 6.03 & \best{0.89} & 0.53 & 0.36 & 0.87 & 0.69 & 0.64 & 94.7 & 5.51 & \best{0.82} & 0.45 & 0.33 & 0.82 & 0.57 & 0.56 & 102.1 \\
        RFL~\cite{wang2022self}\venue{TIP 2022} & \third{6.18} & 0.84 & 0.55 & \second{0.37} & 0.89 & \third{0.75} & 0.67 & \third{47.4} & \third{5.58} & 0.77 & 0.45 & 0.33 & 0.83 & 0.60 & 0.56 & \third{59.8} \\
        EPT~\cite{wang2023multi}\venue{IJCV 2023} & 6.16 & 0.84 & 0.55 & \third{0.37} & 0.89 & 0.75 & 0.67 & \second{46.1} & 5.56 & 0.77 & 0.45 & 0.32 & 0.83 & 0.60 & 0.56 & \second{58.5} \\
        ReFusion~\cite{bai2025refusion}\venue{IJCV 2025} & 5.95 & \second{0.87} & 0.55 & 0.37 & 0.89 & 0.74 & \second{0.67} & 52.5 & 5.37 & \second{0.80} & 0.45 & \second{0.33} & 0.83 & 0.59 & \second{0.58} & 64.2 \\
        VDMUFusion~\cite{shi2024vdmufusion}\venue{TIP 2025} & 4.42 & 0.73 & 0.48 & 0.35 & 0.83 & 0.57 & 0.62 & 96.1 & 4.06 & 0.68 & 0.40 & 0.31 & 0.77 & 0.44 & 0.55 & 106.7 \\
        PBFNet~\cite{he2026image}\venue{TPAMI 2026} & 6.08 & \third{0.86} & \third{0.55} & 0.37 & \third{0.89} & 0.75 & 0.67 & 52.5 & 5.56 & 0.80 & \third{0.46} & \third{0.33} & \third{0.83} & \third{0.60} & 0.57 & 63.4 \\
        EFRUF~\cite{wang2026general}\venue{TPAMI 2026} & \second{6.19} & 0.86 & \second{0.56} & 0.36 & \second{0.90} & \second{0.75} & \third{0.67} & 70.7 & \second{5.63} & 0.79 & \second{0.46} & 0.32 & \second{0.83} & \second{0.60} & \third{0.57} & 81.8 \\
        \rowcolor{CIFRowGray} CIF (Ours) & \best{6.37} & 0.86 & \best{0.56} & \best{0.37} & \best{0.90} & \best{0.76} & \best{0.67} & \best{43.2} & \best{5.81} & \third{0.80} & \best{0.47} & \best{0.33} & \best{0.84} & \best{0.62} & \best{0.58} & \best{53.1} \\

        \midrule
        \multirow{2}{*}{Method} & \multicolumn{8}{c|}{CRF = 47} & \multicolumn{8}{c}{Average CRF = \{27, 32, 37, 42, 47\}} \\
        \cmidrule(lr){2-9} \cmidrule(lr){10-17}
        & AG$\uparrow$ & VIFF$\uparrow$ & Qabf$\uparrow$ & FMI$\uparrow$ & $Q_W$$\uparrow$ & $Q_E$$\uparrow$ & $Q_Y$$\uparrow$ & $Q_{CV}$$\downarrow$
        & AG$\uparrow$ & VIFF$\uparrow$ & Qabf$\uparrow$ & FMI$\uparrow$ & $Q_W$$\uparrow$ & $Q_E$$\uparrow$ & $Q_Y$$\uparrow$ & $Q_{CV}$$\downarrow$ \\
        \midrule
        U2Fusion~\cite{xu2020u2fusion}\venue{TPAMI 2020} & 4.71 & \second{0.72} & 0.36 & 0.29 & 0.72 & 0.37 & 0.46 & 127.8 & 5.83 & \best{0.87} & 0.51 & 0.36 & 0.84 & 0.63 & 0.63 & 102.2 \\
        RFL~\cite{wang2022self}\venue{TIP 2022} & 4.74 & 0.67 & 0.35 & 0.29 & 0.72 & 0.37 & 0.46 & 96.5 & \third{5.94} & 0.81 & 0.54 & \second{0.37} & 0.86 & 0.68 & 0.65 & \third{57.9} \\
        EPT~\cite{wang2023multi}\venue{IJCV 2023} & 4.71 & 0.67 & 0.35 & 0.29 & 0.72 & 0.37 & 0.46 & \second{93.9} & 5.93 & 0.82 & 0.53 & \third{0.37} & 0.86 & 0.68 & 0.65 & \second{56.8} \\
        ReFusion~\cite{bai2025refusion}\venue{IJCV 2025} & 4.50 & 0.71 & 0.35 & \second{0.30} & 0.72 & 0.36 & \best{0.48} & 98.1 & 5.71 & \second{0.85} & 0.53 & 0.37 & 0.85 & 0.67 & \second{0.65} & 63.0 \\
        VDMUFusion~\cite{shi2024vdmufusion}\venue{TIP 2025} & 3.54 & 0.61 & 0.31 & 0.28 & 0.66 & 0.27 & 0.47 & 136.9 & 4.28 & 0.71 & 0.47 & 0.35 & 0.80 & 0.52 & 0.60 & 104.7 \\
        PBFNet~\cite{he2026image}\venue{TPAMI 2026} & \third{4.79} & \third{0.71} & \third{0.36} & \third{0.30} & \second{0.72} & \second{0.38} & 0.47 & \third{94.7} & 5.86 & 0.84 & \third{0.54} & 0.37 & \third{0.86} & \third{0.68} & 0.65 & 61.6 \\
        EFRUF~\cite{wang2026general}\venue{TPAMI 2026} & \second{4.81} & 0.70 & \second{0.36} & 0.29 & \third{0.72} & \third{0.38} & \third{0.47} & 114.4 & \second{5.96} & 0.83 & \second{0.54} & 0.37 & \second{0.86} & \second{0.68} & \third{0.65} & 80.7 \\
        \rowcolor{CIFRowGray} CIF (Ours) & \best{5.01} & \best{0.73} & \best{0.37} & \best{0.30} & \best{0.74} & \best{0.41} & \second{0.48} & \best{85.1} & \best{6.13} & \third{0.84} & \best{0.55} & \best{0.37} & \best{0.87} & \best{0.70} & \best{0.66} & \best{51.7} \\
        \bottomrule
    \end{tabular}
\end{table*}

\begin{table*}[t!]
    \centering
    \renewcommand{\arraystretch}{1.0}
    \setlength{\tabcolsep}{3.5pt}
    \scriptsize
    \caption{\textbf{MEF comparison with PromptCIR-based baselines.}
        For the baselines, each source image is restored with PromptCIR~\cite{li2024promptcir} before fusion.
        CIF (Ours) uses the same evaluation protocol as in the main paper.
        Scores are first averaged within each dataset and then averaged equally across the two datasets.
        The last group reports the mean over the five CRF levels.
        \best{Red}, \second{blue}, and \third{underlining} indicate the best, second-best, and third-best results, respectively.}
    \label{tab:mef_promptcir_supp}
    \begin{tabular}{ccccccccc|cccccccc}
        \toprule
        \multirow{2}{*}{Method} & \multicolumn{8}{c|}{CRF = 27} & \multicolumn{8}{c}{CRF = 32} \\
        \cmidrule(lr){2-9} \cmidrule(lr){10-17}
        & AG$\uparrow$ & VIFF$\uparrow$ & Qabf$\uparrow$ & FMI$\uparrow$ & $Q_W$$\uparrow$ & $Q_E$$\uparrow$ & $Q_Y$$\uparrow$ & $Q_{CV}$$\downarrow$
        & AG$\uparrow$ & VIFF$\uparrow$ & Qabf$\uparrow$ & FMI$\uparrow$ & $Q_W$$\uparrow$ & $Q_E$$\uparrow$ & $Q_Y$$\uparrow$ & $Q_{CV}$$\downarrow$ \\
        \midrule
        U2Fusion~\cite{xu2020u2fusion}\venue{TPAMI 2020} & \third{6.11} & 0.75 & 0.58 & 0.30 & 0.71 & 0.58 & 0.50 & \second{208.8} & \third{5.82} & 0.72 & 0.54 & 0.27 & 0.70 & 0.56 & 0.46 & \second{209.0} \\
        DDMEF~\cite{tan2023deep}\venue{TIP 2023} & \second{6.68} & \best{0.91} & 0.60 & 0.31 & 0.70 & 0.55 & 0.53 & 287.0 & \second{6.33} & \best{0.87} & 0.55 & 0.28 & 0.69 & 0.53 & 0.48 & 276.6 \\
        HoLoCo~\cite{liu2023holoco}\venue{Inf Fus 2023} & 5.33 & 0.72 & 0.51 & 0.28 & 0.69 & 0.48 & 0.50 & \third{232.0} & 5.04 & 0.69 & 0.47 & 0.26 & 0.68 & 0.46 & 0.46 & \third{233.4} \\
        MEFLUT~\cite{jiang2023meflut}\venue{ICCV 2023} & 3.25 & 0.49 & 0.35 & \third{0.32} & 0.53 & 0.30 & 0.39 & 285.8 & 3.05 & 0.48 & 0.31 & \third{0.29} & 0.51 & 0.28 & 0.36 & 290.2 \\
        TC-MoA~\cite{zhu2024task}\venue{CVPR 2024} & 5.31 & 0.67 & \second{0.64} & 0.31 & \third{0.77} & \second{0.65} & \third{0.56} & 242.2 & 5.12 & 0.65 & \second{0.58} & 0.28 & \third{0.76} & \second{0.63} & \third{0.51} & 244.7 \\
        ReFusion~\cite{bai2025refusion}\venue{IJCV 2025} & 5.07 & 0.76 & 0.60 & 0.32 & \second{0.78} & \third{0.64} & 0.56 & 253.7 & 4.82 & 0.73 & 0.54 & 0.28 & \second{0.76} & \third{0.60} & 0.51 & 255.3 \\
        VDMUFusion~\cite{shi2024vdmufusion}\venue{TIP 2025} & 3.94 & 0.47 & 0.47 & 0.31 & 0.68 & 0.46 & 0.46 & 243.1 & 3.75 & 0.45 & 0.41 & 0.27 & 0.66 & 0.43 & 0.42 & 247.9 \\
        Retinex-MEF~\cite{bai2025retinex}\venue{ICCV 2025} & 4.75 & 0.43 & 0.43 & 0.31 & 0.62 & 0.42 & 0.45 & 335.7 & 4.42 & 0.41 & 0.39 & 0.28 & 0.61 & 0.40 & 0.40 & 336.2 \\
        PBFNet~\cite{he2026image}\venue{TPAMI 2026} & 6.03 & 0.70 & 0.61 & \second{0.33} & 0.76 & 0.62 & \second{0.57} & 269.9 & 5.70 & 0.67 & 0.56 & \second{0.29} & 0.74 & 0.59 & \second{0.52} & 273.1 \\
        Diff-MEF~\cite{xu2026diff}\venue{TIP 2026} & 6.09 & \third{0.78} & \third{0.62} & 0.31 & 0.77 & 0.62 & 0.55 & 294.2 & 5.75 & \third{0.74} & \third{0.56} & 0.28 & 0.75 & 0.60 & 0.50 & 296.5 \\
        \rowcolor{CIFRowGray} CIF (Ours) & \best{7.17} & \second{0.86} & \best{0.71} & \best{0.34} & \best{0.82} & \best{0.75} & \best{0.60} & \best{166.4} & \best{6.95} & \second{0.84} & \best{0.65} & \best{0.29} & \best{0.80} & \best{0.72} & \best{0.54} & \best{171.3} \\

        \midrule
        \multirow{2}{*}{Method} & \multicolumn{8}{c|}{CRF = 37} & \multicolumn{8}{c}{CRF = 42} \\
        \cmidrule(lr){2-9} \cmidrule(lr){10-17}
        & AG$\uparrow$ & VIFF$\uparrow$ & Qabf$\uparrow$ & FMI$\uparrow$ & $Q_W$$\uparrow$ & $Q_E$$\uparrow$ & $Q_Y$$\uparrow$ & $Q_{CV}$$\downarrow$
        & AG$\uparrow$ & VIFF$\uparrow$ & Qabf$\uparrow$ & FMI$\uparrow$ & $Q_W$$\uparrow$ & $Q_E$$\uparrow$ & $Q_Y$$\uparrow$ & $Q_{CV}$$\downarrow$ \\
        \midrule
        U2Fusion~\cite{xu2020u2fusion}\venue{TPAMI 2020} & \third{5.38} & 0.68 & 0.47 & 0.23 & 0.67 & 0.51 & 0.41 & \second{210.8} & \third{4.66} & 0.62 & \third{0.37} & 0.20 & 0.60 & \third{0.39} & 0.33 & \second{220.2} \\
        DDMEF~\cite{tan2023deep}\venue{TIP 2023} & \second{5.71} & \second{0.79} & 0.47 & 0.24 & 0.65 & 0.46 & 0.41 & 295.5 & \second{4.81} & \second{0.69} & 0.36 & 0.20 & 0.56 & 0.32 & 0.32 & 325.6 \\
        HoLoCo~\cite{liu2023holoco}\venue{Inf Fus 2023} & 4.64 & 0.65 & 0.41 & 0.23 & 0.65 & 0.41 & 0.40 & \third{238.4} & 4.06 & 0.59 & 0.33 & 0.20 & 0.58 & 0.30 & 0.33 & \third{251.6} \\
        MEFLUT~\cite{jiang2023meflut}\venue{ICCV 2023} & 2.80 & 0.45 & 0.27 & 0.24 & 0.48 & 0.23 & 0.32 & 297.6 & 2.39 & 0.41 & 0.21 & 0.20 & 0.42 & 0.16 & 0.26 & 311.9 \\
        TC-MoA~\cite{zhu2024task}\venue{CVPR 2024} & 4.78 & 0.61 & \second{0.50} & 0.24 & \third{0.72} & \second{0.56} & 0.44 & 248.0 & 4.22 & 0.56 & \second{0.39} & \best{0.20} & \second{0.64} & \second{0.42} & 0.35 & 257.0 \\
        ReFusion~\cite{bai2025refusion}\venue{IJCV 2025} & 4.46 & \third{0.69} & 0.45 & \third{0.24} & \second{0.72} & \third{0.52} & \third{0.44} & 258.2 & 3.81 & \third{0.64} & 0.34 & 0.20 & \third{0.63} & 0.38 & \second{0.35} & 268.9 \\
        VDMUFusion~\cite{shi2024vdmufusion}\venue{TIP 2025} & 3.47 & 0.42 & 0.34 & 0.23 & 0.62 & 0.37 & 0.36 & 255.7 & 2.99 & 0.38 & 0.26 & 0.19 & 0.54 & 0.26 & 0.29 & 271.3 \\
        Retinex-MEF~\cite{bai2025retinex}\venue{ICCV 2025} & 3.96 & 0.38 & 0.33 & 0.24 & 0.58 & 0.35 & 0.34 & 333.6 & 3.31 & 0.34 & 0.26 & 0.19 & 0.51 & 0.25 & 0.27 & 338.9 \\
        PBFNet~\cite{he2026image}\venue{TPAMI 2026} & 5.12 & 0.61 & 0.47 & \best{0.24} & 0.70 & 0.51 & \second{0.44} & 280.9 & 4.22 & 0.54 & 0.35 & \second{0.20} & 0.61 & 0.36 & \third{0.35} & 294.4 \\
        Diff-MEF~\cite{xu2026diff}\venue{TIP 2026} & 5.22 & 0.69 & \third{0.48} & 0.24 & 0.71 & 0.52 & 0.42 & 304.1 & 4.42 & 0.61 & 0.36 & 0.19 & 0.62 & 0.37 & 0.33 & 317.0 \\
        \rowcolor{CIFRowGray} CIF (Ours) & \best{6.58} & \best{0.80} & \best{0.55} & \second{0.24} & \best{0.76} & \best{0.64} & \best{0.45} & \best{180.0} & \best{5.96} & \best{0.75} & \best{0.44} & \third{0.20} & \best{0.67} & \best{0.49} & \best{0.36} & \best{194.9} \\

        \midrule
        \multirow{2}{*}{Method} & \multicolumn{8}{c|}{CRF = 47} & \multicolumn{8}{c}{Average CRF = \{27, 32, 37, 42, 47\}} \\
        \cmidrule(lr){2-9} \cmidrule(lr){10-17}
        & AG$\uparrow$ & VIFF$\uparrow$ & Qabf$\uparrow$ & FMI$\uparrow$ & $Q_W$$\uparrow$ & $Q_E$$\uparrow$ & $Q_Y$$\uparrow$ & $Q_{CV}$$\downarrow$
        & AG$\uparrow$ & VIFF$\uparrow$ & Qabf$\uparrow$ & FMI$\uparrow$ & $Q_W$$\uparrow$ & $Q_E$$\uparrow$ & $Q_Y$$\uparrow$ & $Q_{CV}$$\downarrow$ \\
        \midrule
        U2Fusion~\cite{xu2020u2fusion}\venue{TPAMI 2020} & \third{3.69} & 0.55 & \third{0.28} & \third{0.17} & 0.50 & \third{0.24} & \third{0.27} & \second{244.3} & \third{5.13} & 0.67 & 0.45 & 0.24 & 0.64 & 0.45 & 0.39 & \second{218.6} \\
        DDMEF~\cite{tan2023deep}\venue{TIP 2023} & \second{3.74} & \second{0.59} & 0.27 & 0.17 & 0.45 & 0.17 & 0.24 & 365.9 & \second{5.46} & \second{0.77} & 0.45 & 0.24 & 0.61 & 0.41 & 0.40 & 310.1 \\
        HoLoCo~\cite{liu2023holoco}\venue{Inf Fus 2023} & 3.28 & 0.51 & 0.25 & 0.17 & 0.47 & 0.17 & 0.25 & 284.9 & 4.47 & 0.63 & 0.39 & 0.23 & 0.62 & 0.37 & 0.39 & \third{248.0} \\
        MEFLUT~\cite{jiang2023meflut}\venue{ICCV 2023} & 1.90 & 0.37 & 0.16 & 0.16 & 0.33 & 0.09 & 0.22 & 340.1 & 2.68 & 0.44 & 0.26 & 0.24 & 0.45 & 0.21 & 0.31 & 305.1 \\
        TC-MoA~\cite{zhu2024task}\venue{CVPR 2024} & 3.45 & 0.49 & \second{0.28} & \best{0.17} & \second{0.52} & \second{0.24} & 0.25 & \third{277.8} & 4.58 & 0.60 & \second{0.48} & 0.24 & \second{0.68} & \second{0.50} & 0.42 & 253.9 \\
        ReFusion~\cite{bai2025refusion}\venue{IJCV 2025} & 3.07 & \third{0.58} & 0.25 & 0.17 & \third{0.50} & 0.21 & \best{0.27} & 295.3 & 4.25 & \third{0.68} & 0.44 & \third{0.24} & \third{0.68} & \third{0.47} & \third{0.43} & 266.3 \\
        VDMUFusion~\cite{shi2024vdmufusion}\venue{TIP 2025} & 2.36 & 0.33 & 0.19 & 0.16 & 0.42 & 0.14 & 0.22 & 298.6 & 3.30 & 0.41 & 0.33 & 0.23 & 0.58 & 0.33 & 0.35 & 263.3 \\
        Retinex-MEF~\cite{bai2025retinex}\venue{ICCV 2025} & 2.53 & 0.29 & 0.19 & 0.16 & 0.41 & 0.15 & 0.21 & 360.7 & 3.80 & 0.37 & 0.32 & 0.24 & 0.55 & 0.31 & 0.34 & 341.0 \\
        PBFNet~\cite{he2026image}\venue{TPAMI 2026} & 3.18 & 0.44 & 0.25 & 0.17 & 0.47 & 0.19 & 0.26 & 330.6 & 4.85 & 0.59 & 0.45 & \second{0.25} & 0.66 & 0.45 & \second{0.43} & 289.8 \\
        Diff-MEF~\cite{xu2026diff}\venue{TIP 2026} & 3.46 & 0.51 & 0.26 & 0.16 & 0.49 & 0.20 & 0.24 & 343.5 & 4.99 & 0.66 & \third{0.45} & 0.24 & 0.67 & 0.46 & 0.41 & 311.0 \\
        \rowcolor{CIFRowGray} CIF (Ours) & \best{5.32} & \best{0.70} & \best{0.34} & \second{0.17} & \best{0.55} & \best{0.31} & \second{0.27} & \best{240.4} & \best{6.40} & \best{0.79} & \best{0.54} & \best{0.25} & \best{0.72} & \best{0.58} & \best{0.44} & \best{190.6} \\
        \bottomrule
    \end{tabular}
\end{table*}

\section{Additional Qualitative Results}
\label{sec:supp_qualitative}

\begin{figure*}
    \centering
    \includegraphics[width=1\linewidth]{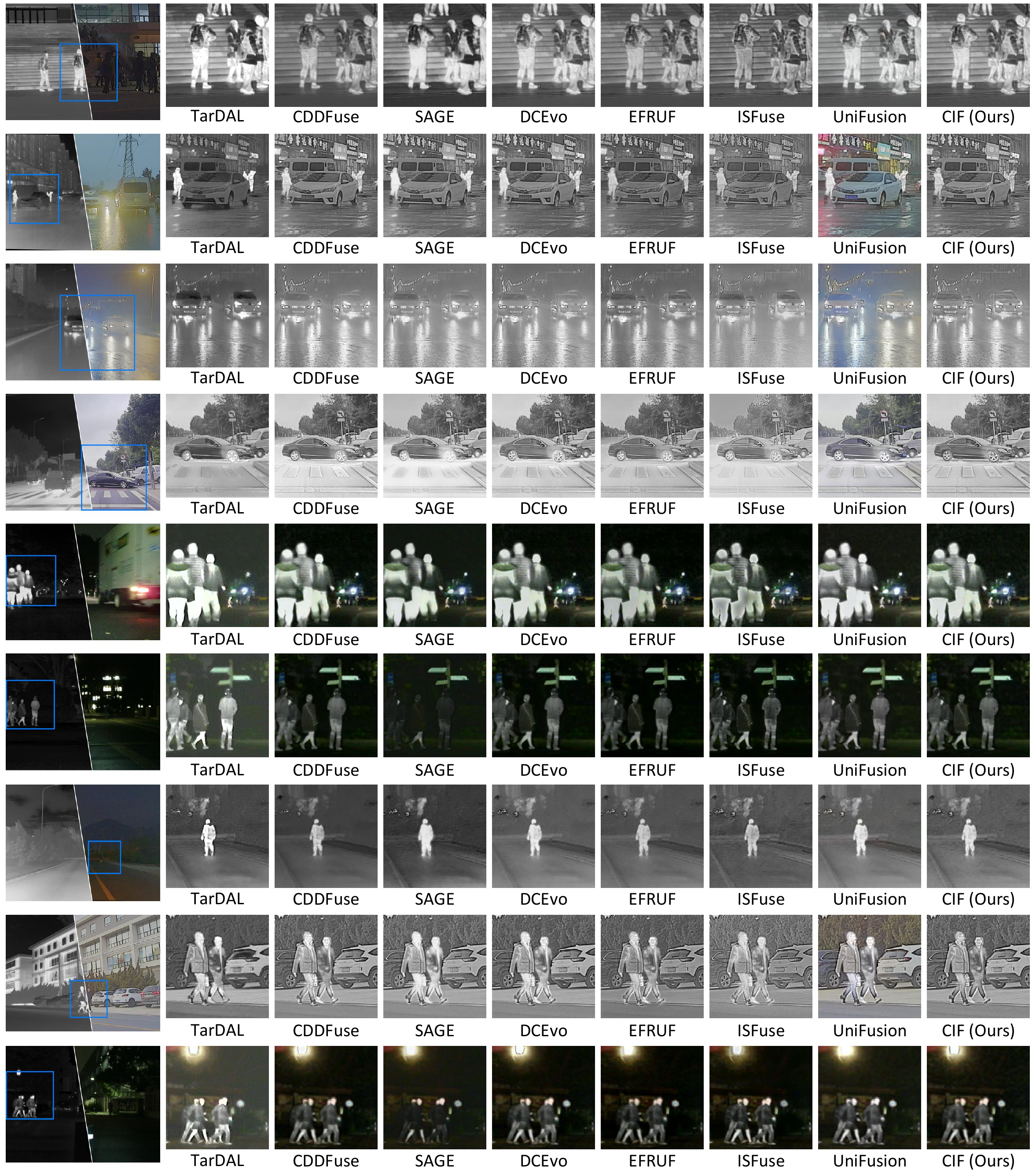}
    \caption{\textbf{Qualitative comparison on IVIF at CRF~27.}
        The examples are from FMB, M3FD, and MSRS.
        The leftmost panel in each row shows a split view of the original infrared and visible sources.
        The blue box marks the region enlarged in the fused outputs.}
    \label{fig:supp_figs_ivif-C27}
\end{figure*}

\begin{figure*}
    \centering
    \includegraphics[width=1\linewidth]{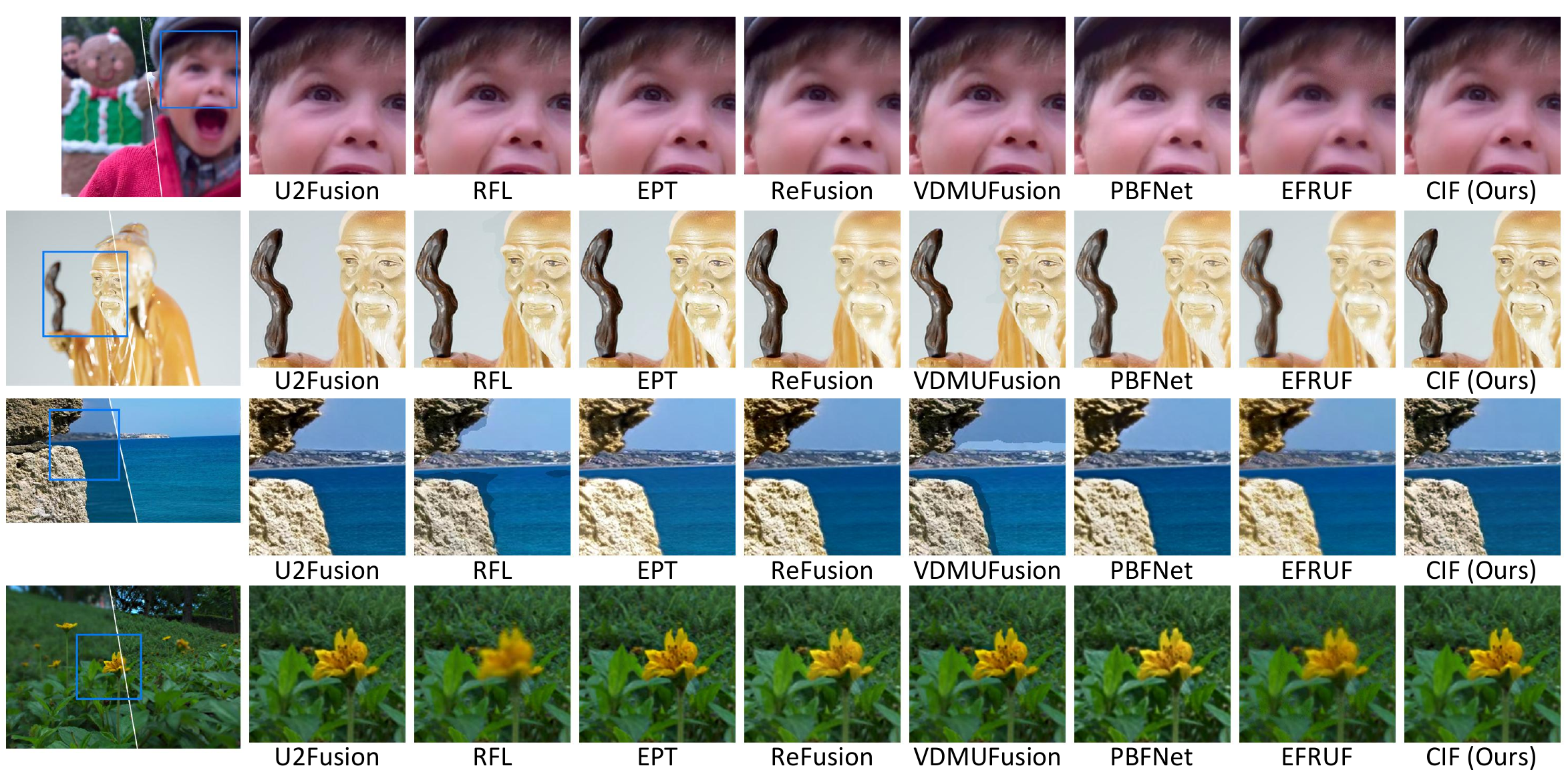}
    \caption{\textbf{Qualitative comparison on MFF at CRF~27.}
        The examples are from Lytro, MFFW$_2$, and RealMFF.
        The leftmost panel in each row shows a split view of the two compressed inputs with different focus settings.
        The blue box marks the region enlarged in the fused outputs.}
    \label{fig:supp_figs_mff-C27}
\end{figure*}

\begin{figure*}
    \centering
    \includegraphics[width=1\linewidth]{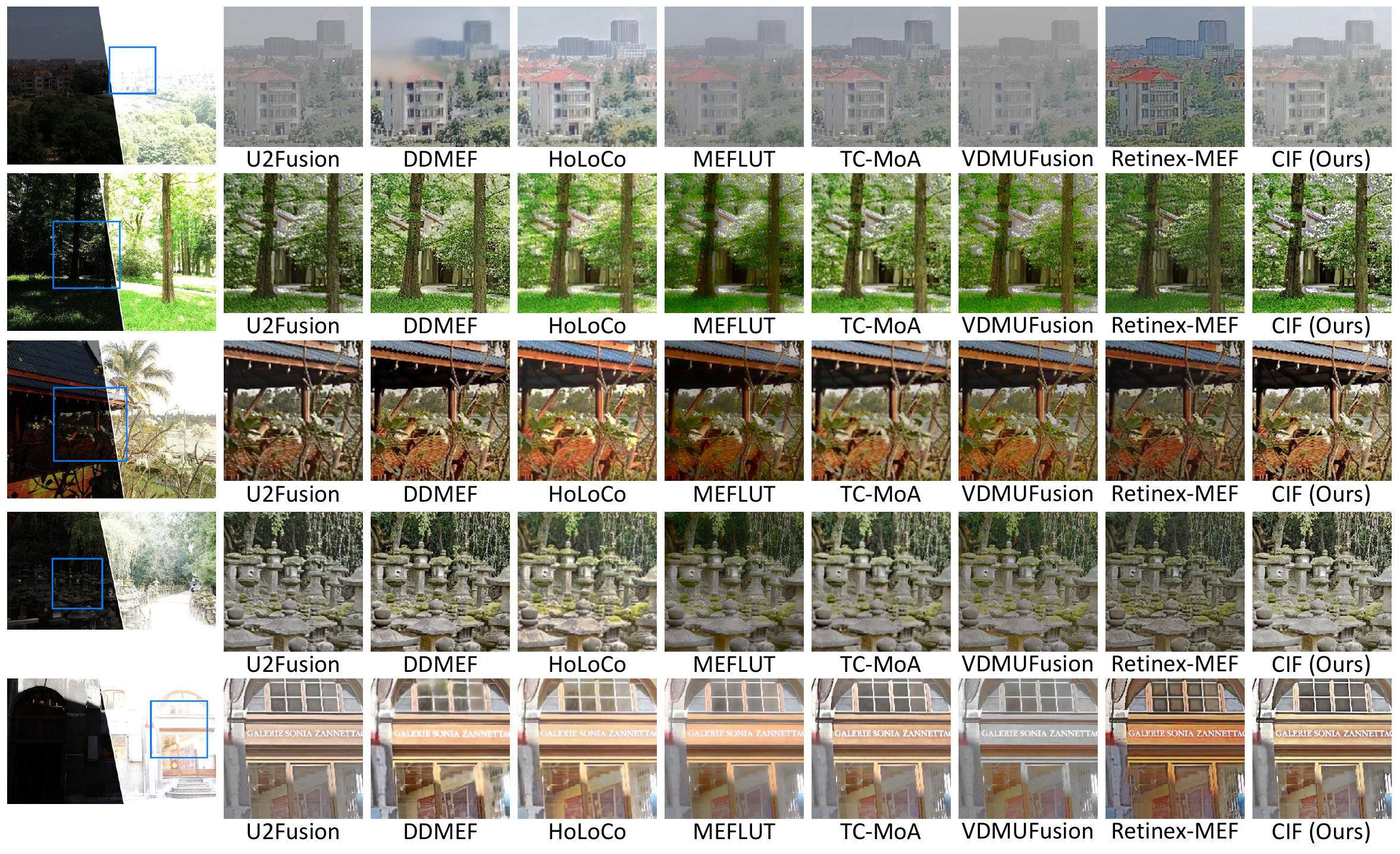}
    \caption{\textbf{Qualitative comparison on MEF at CRF~27.}
        The examples are from MEFB and SICE.
        The leftmost panel in each row shows a split view of the two compressed inputs with different exposures.
        The blue box marks the region enlarged in the fused outputs.}
    \label{fig:supp_figs_mef-C27}
\end{figure*}

\begin{figure*}
    \centering
    \includegraphics[width=1\linewidth]{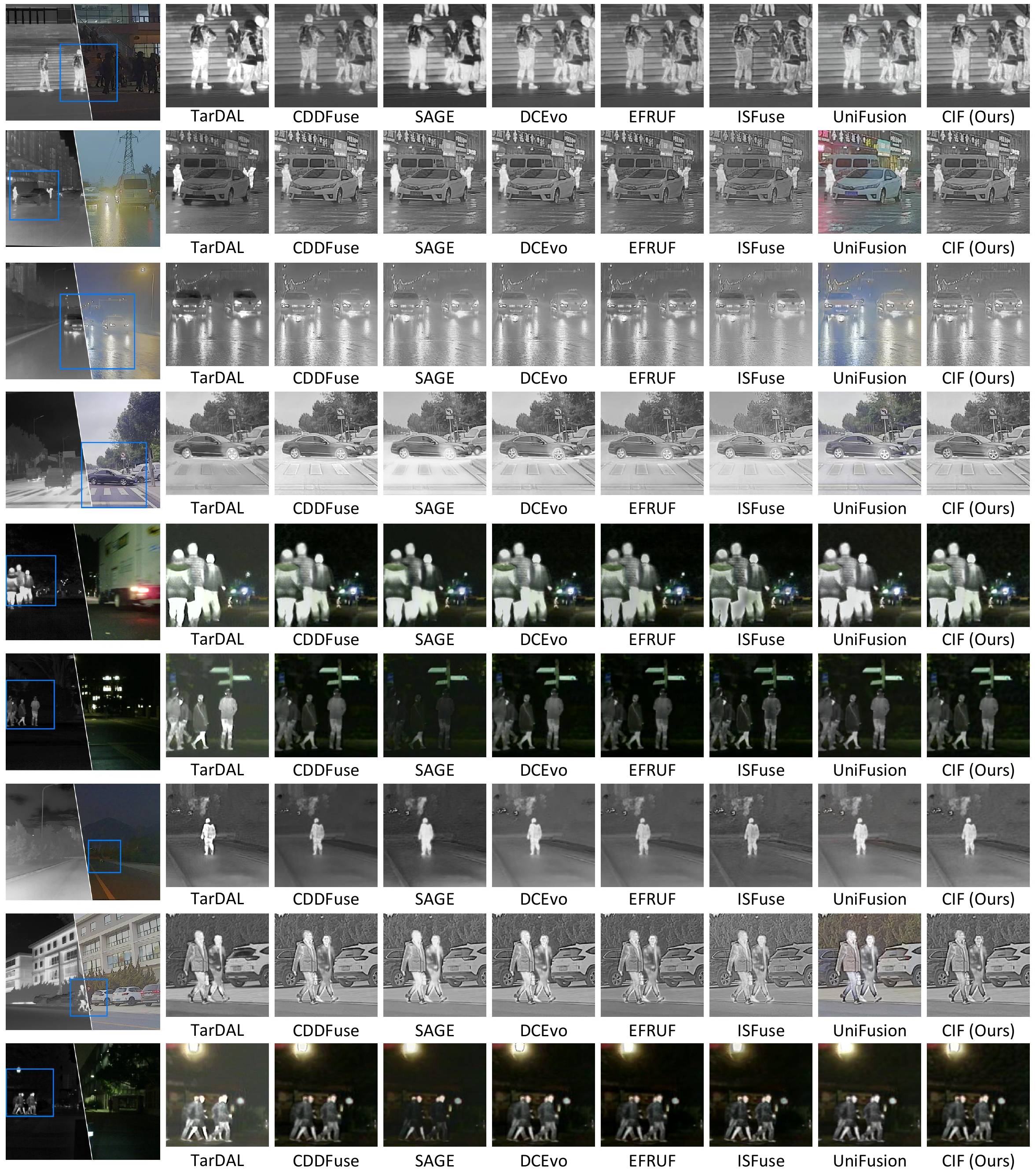}
    \caption{\textbf{Qualitative comparison on IVIF at CRF~32.}
        The examples are from FMB, M3FD, and MSRS.
        The leftmost panel in each row shows a split view of the original infrared and visible sources.
        The blue box marks the region enlarged in the fused outputs.}
    \label{fig:supp_figs_ivif-C32}
\end{figure*}

\begin{figure*}
    \centering
    \includegraphics[width=1\linewidth]{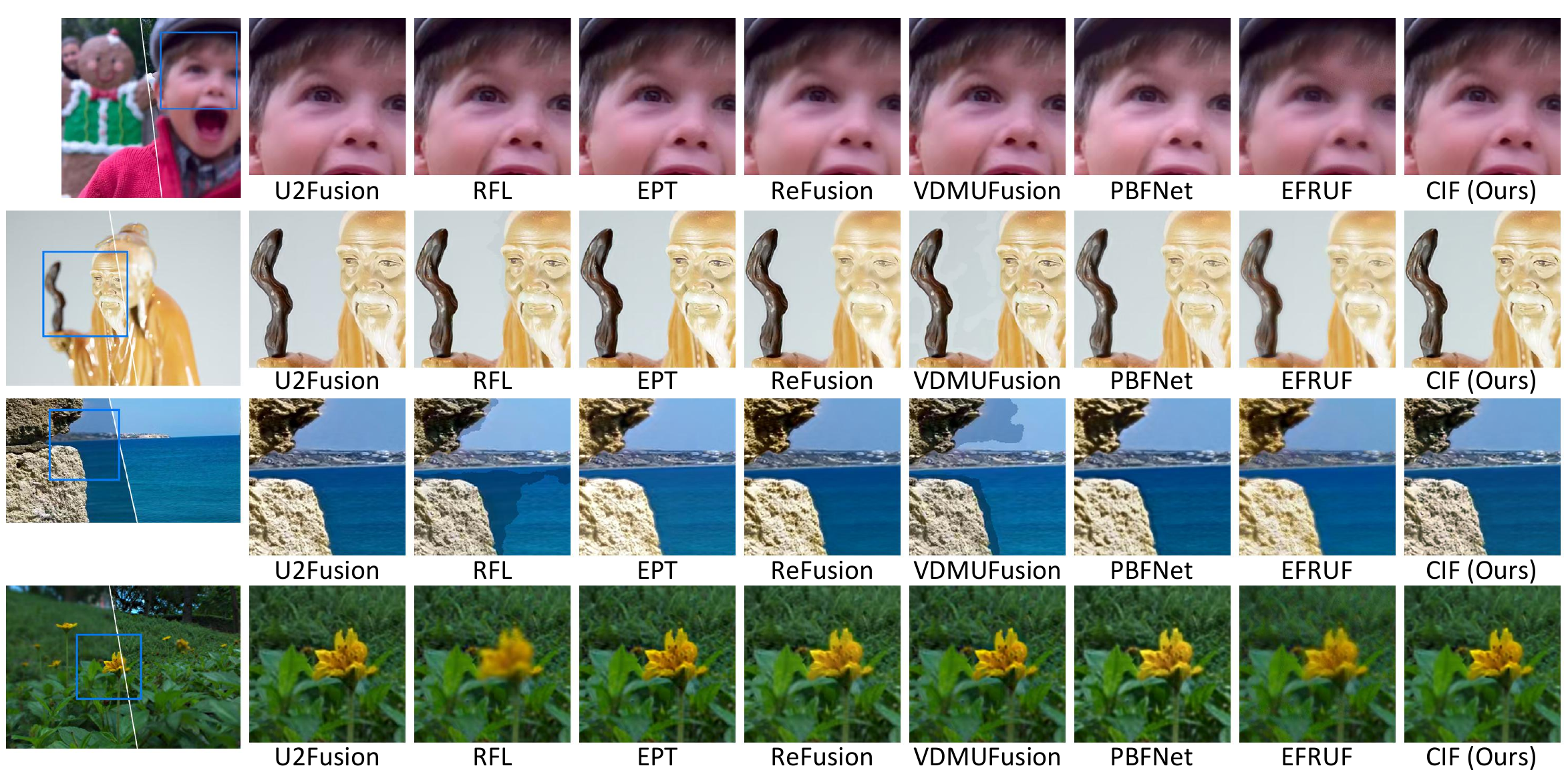}
    \caption{\textbf{Qualitative comparison on MFF at CRF~32.}
        The examples are from Lytro, MFFW$_2$, and RealMFF.
        The leftmost panel in each row shows a split view of the two compressed inputs with different focus settings.
        The blue box marks the region enlarged in the fused outputs.}
    \label{fig:supp_figs_mff-C32}
\end{figure*}

\begin{figure*}
    \centering
    \includegraphics[width=1\linewidth]{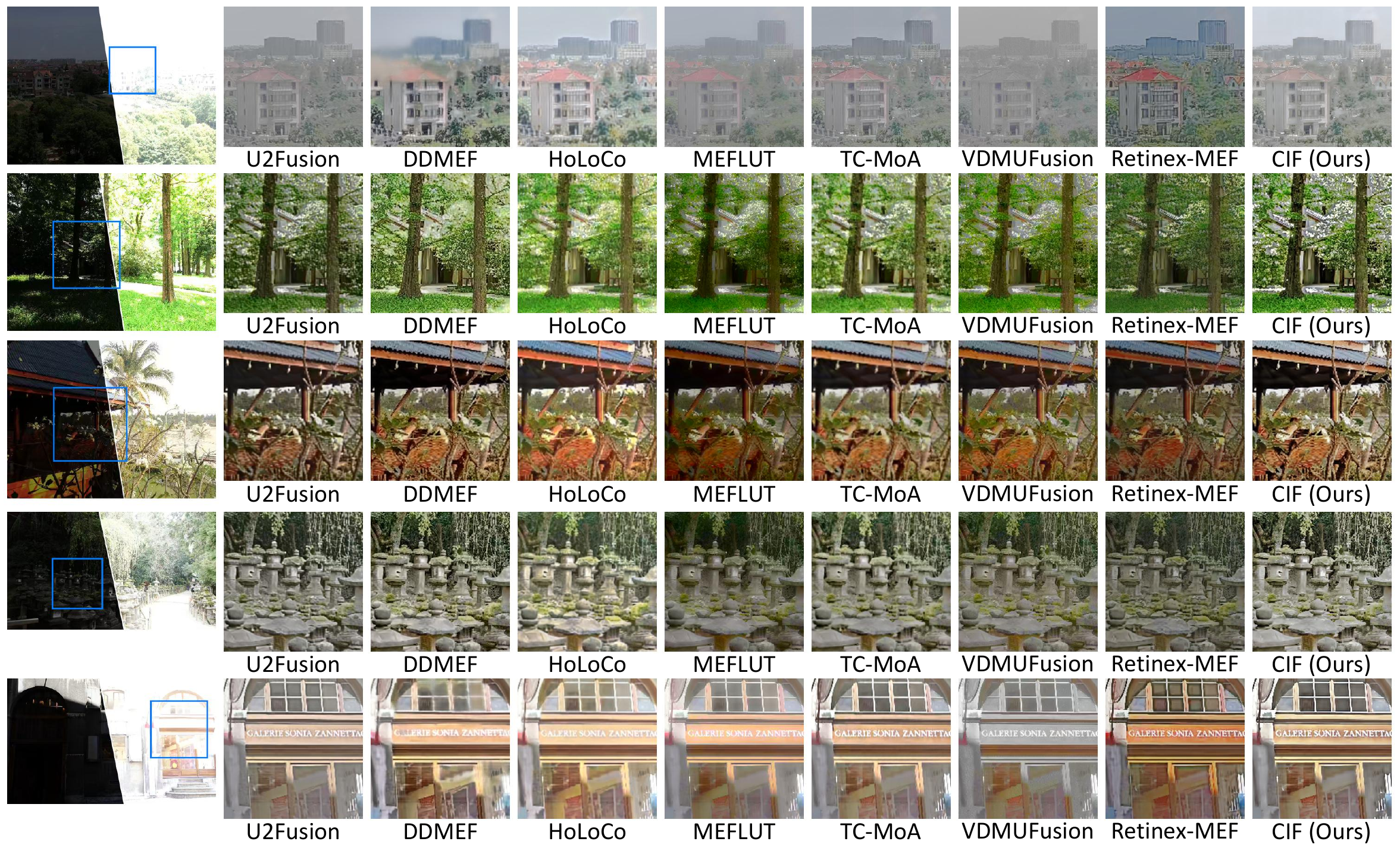}
    \caption{\textbf{Qualitative comparison on MEF at CRF~32.}
        The examples are from MEFB and SICE.
        The leftmost panel in each row shows a split view of the two compressed inputs with different exposures.
        The blue box marks the region enlarged in the fused outputs.}
    \label{fig:supp_figs_mef-C32}
\end{figure*}

\begin{figure*}
    \centering
    \includegraphics[width=1\linewidth]{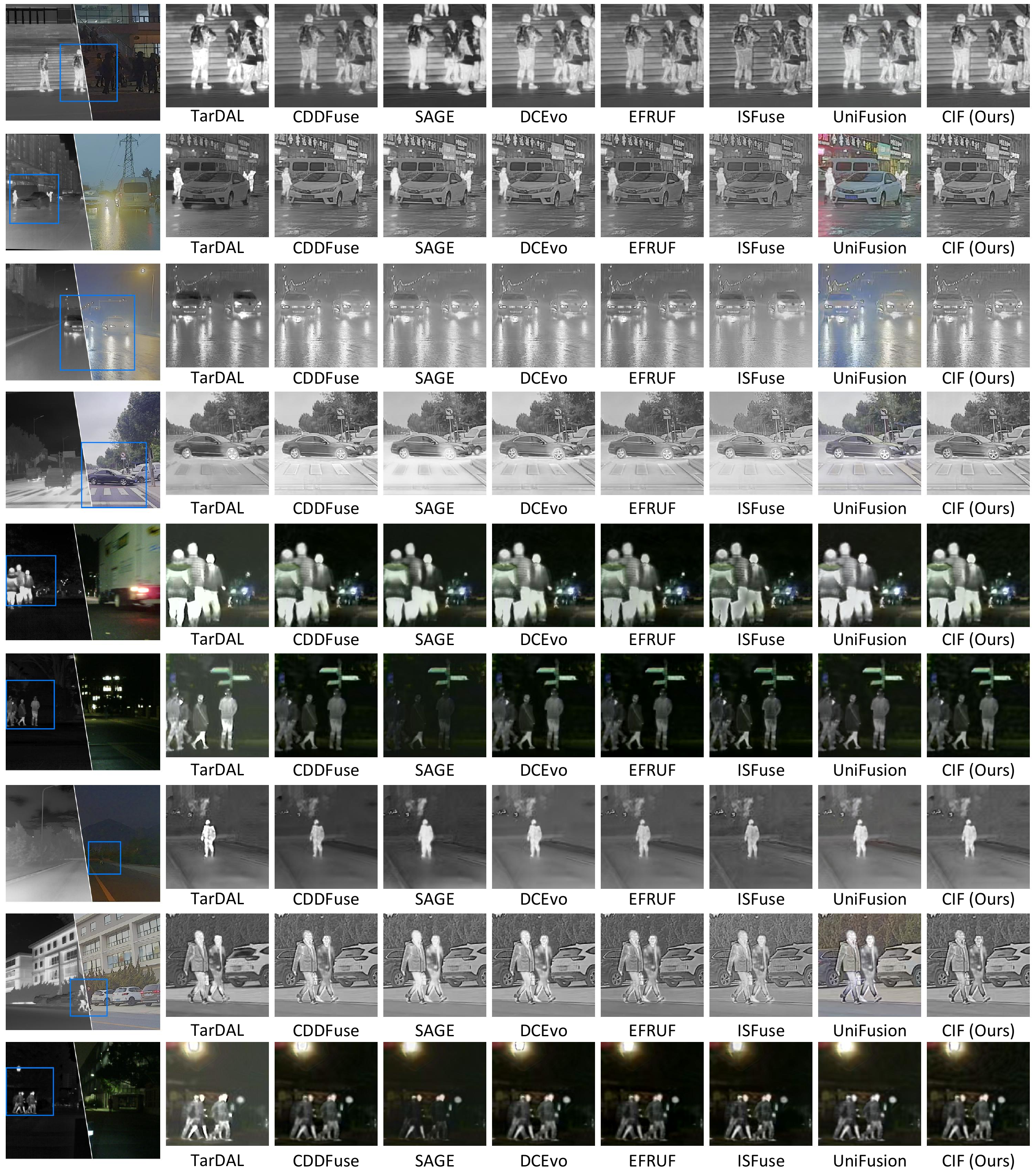}
    \caption{\textbf{Qualitative comparison on IVIF at CRF~37.}
        The examples are from FMB, M3FD, and MSRS.
        The leftmost panel in each row shows a split view of the original infrared and visible sources.
        The blue box marks the region enlarged in the fused outputs.}
    \label{fig:supp_figs_ivif-C37}
\end{figure*}

\begin{figure*}
    \centering
    \includegraphics[width=1\linewidth]{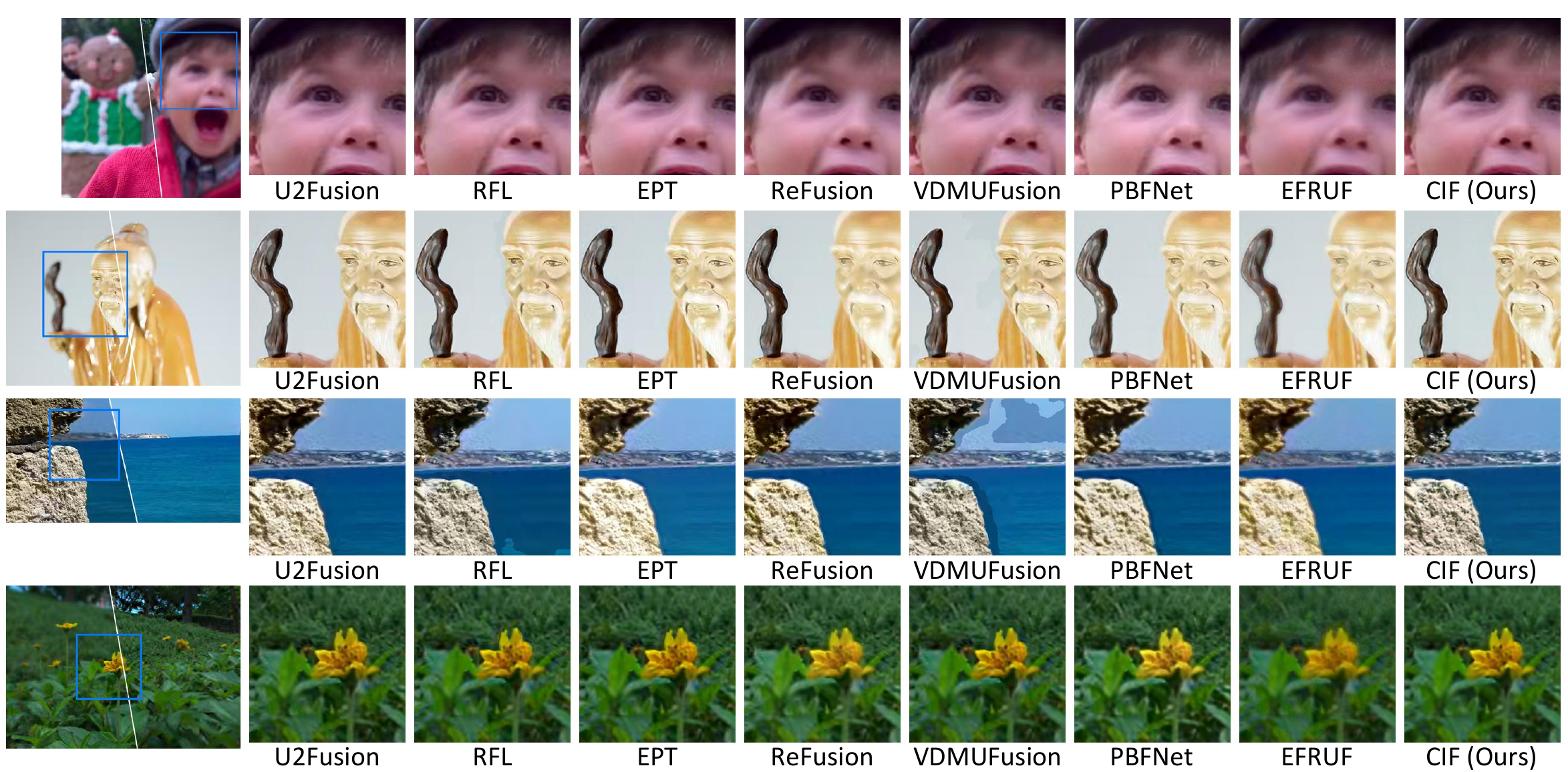}
    \caption{\textbf{Qualitative comparison on MFF at CRF~37.}
        The examples are from Lytro, MFFW$_2$, and RealMFF.
        The leftmost panel in each row shows a split view of the two compressed inputs with different focus settings.
        The blue box marks the region enlarged in the fused outputs.}
    \label{fig:supp_figs_mff-C37}
\end{figure*}

\begin{figure*}
    \centering
    \includegraphics[width=1\linewidth]{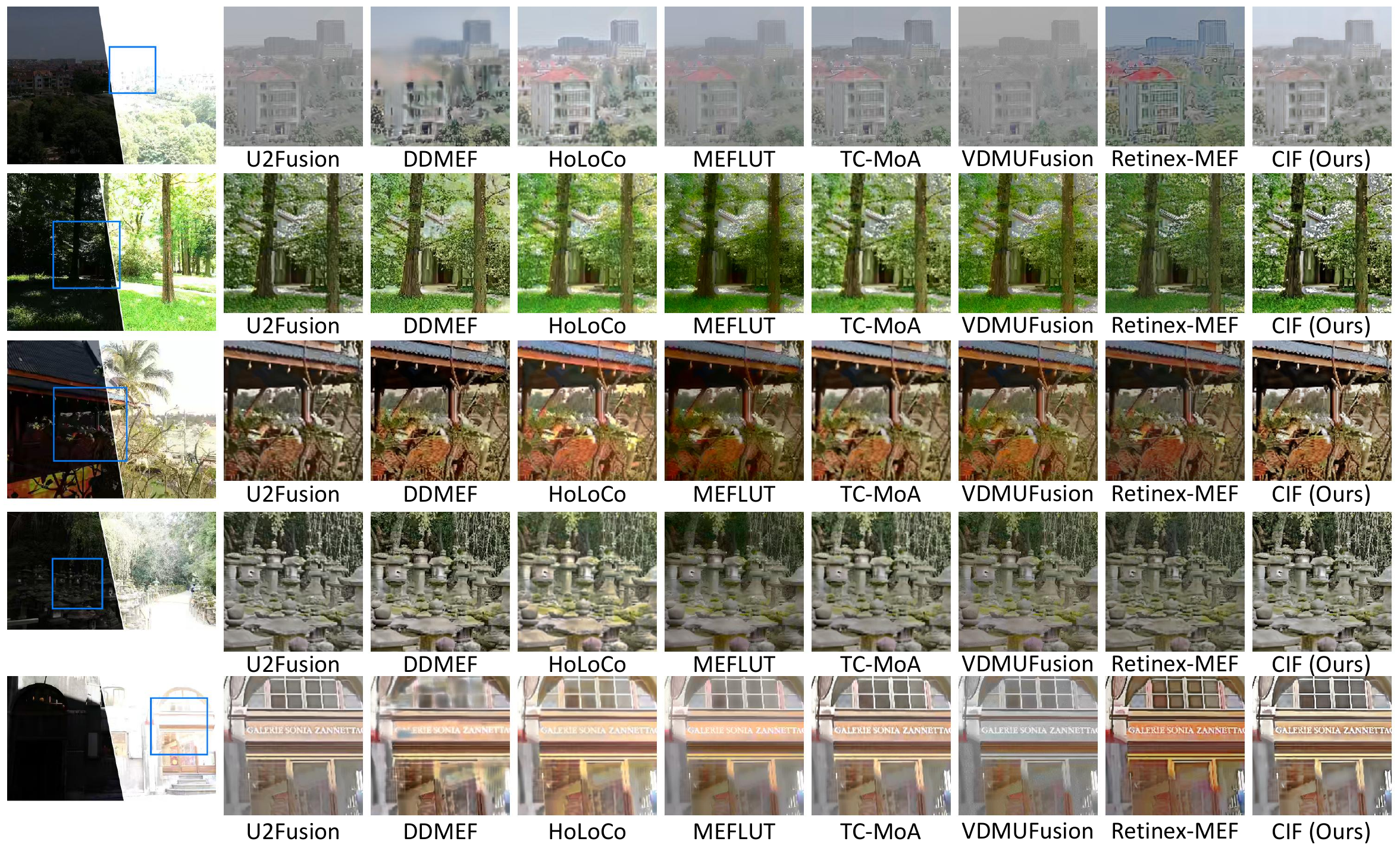}
    \caption{\textbf{Qualitative comparison on MEF at CRF~37.}
        The examples are from MEFB and SICE.
        The leftmost panel in each row shows a split view of the two compressed inputs with different exposures.
        The blue box marks the region enlarged in the fused outputs.}
    \label{fig:supp_figs_mef-C37}
\end{figure*}

\begin{figure*}
    \centering
    \includegraphics[width=1\linewidth]{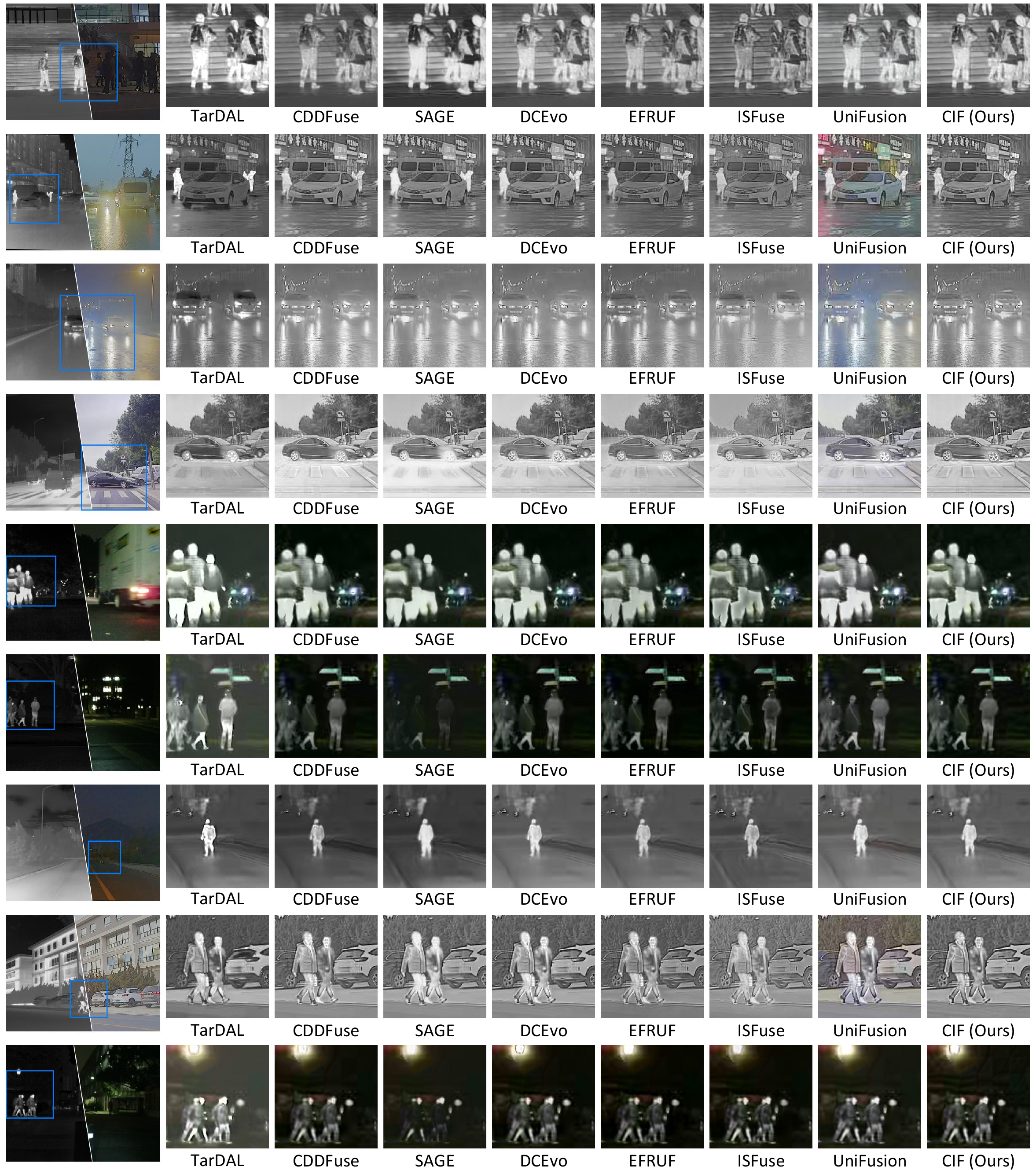}
    \caption{\textbf{Qualitative comparison on IVIF at CRF~42.}
        The examples are from FMB, M3FD, and MSRS.
        The leftmost panel in each row shows a split view of the original infrared and visible sources.
        The blue box marks the region enlarged in the fused outputs.}
    \label{fig:supp_figs_ivif-C42}
\end{figure*}

\begin{figure*}
    \centering
    \includegraphics[width=1\linewidth]{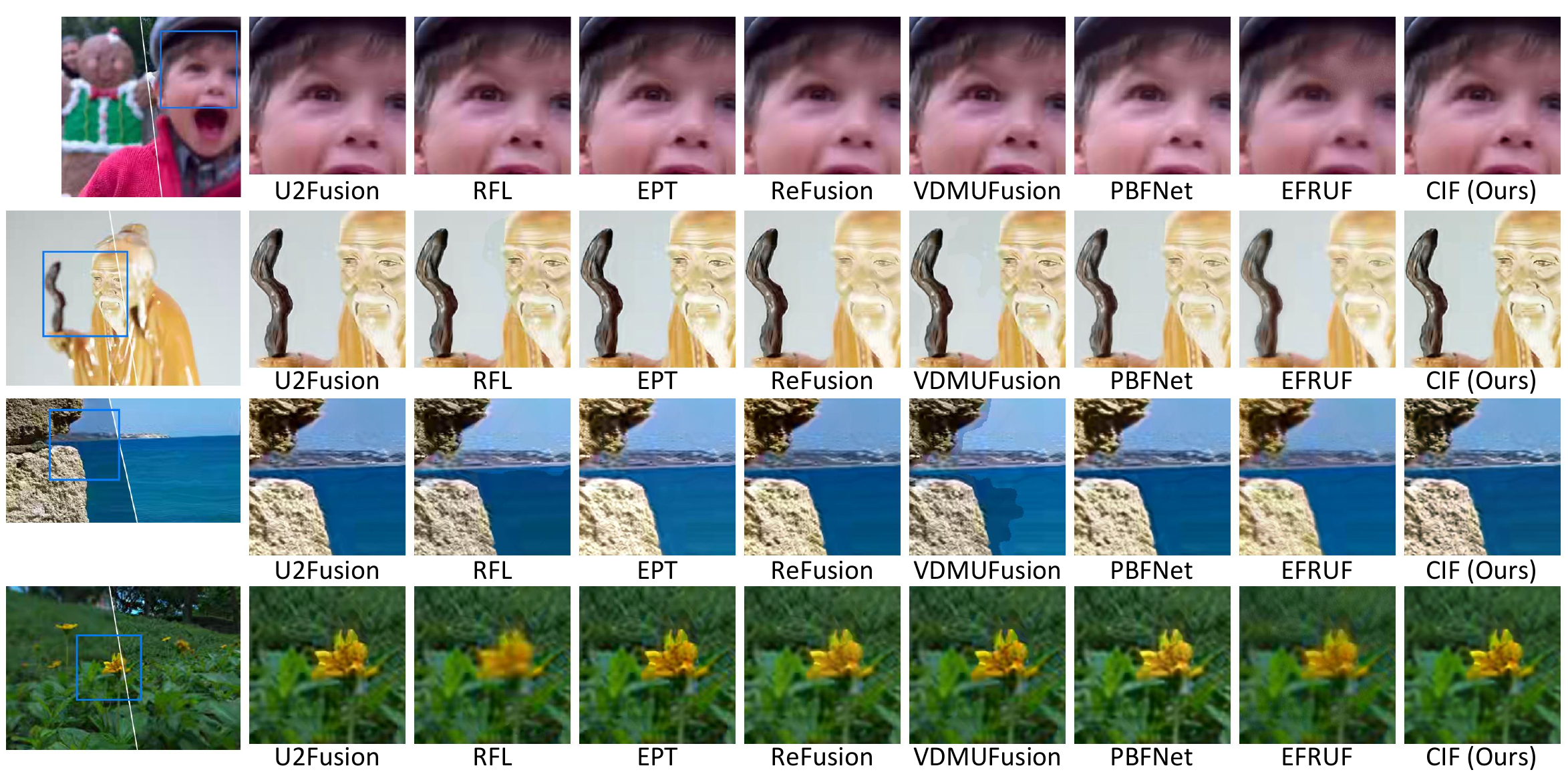}
    \caption{\textbf{Qualitative comparison on MFF at CRF~42.}
        The examples are from Lytro, MFFW$_2$, and RealMFF.
        The leftmost panel in each row shows a split view of the two compressed inputs with different focus settings.
        The blue box marks the region enlarged in the fused outputs.}
    \label{fig:supp_figs_mff-C42}
\end{figure*}

\begin{figure*}
    \centering
    \includegraphics[width=1\linewidth]{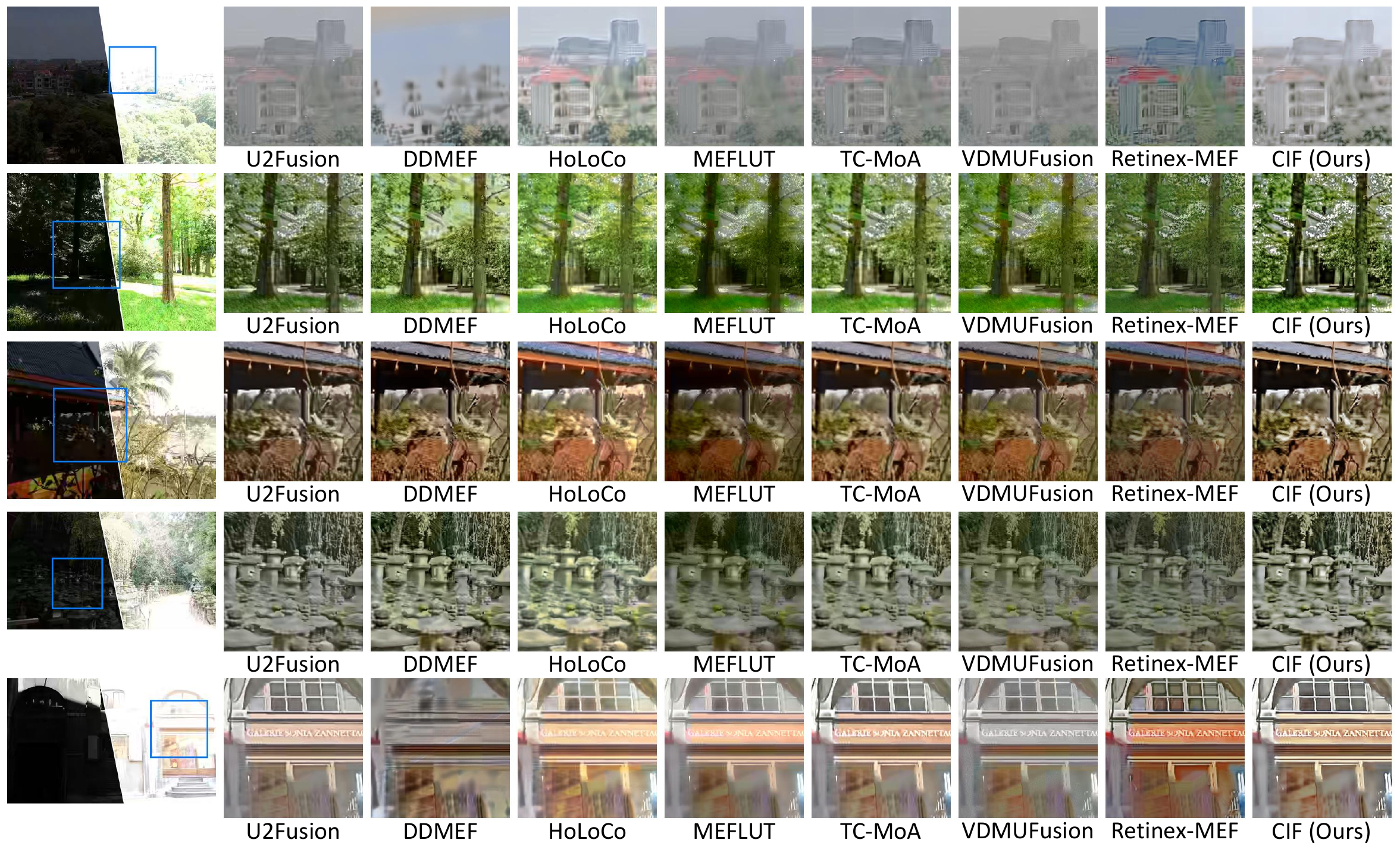}
    \caption{\textbf{Qualitative comparison on MEF at CRF~42.}
        The examples are from MEFB and SICE.
        The leftmost panel in each row shows a split view of the two compressed inputs with different exposures.
        The blue box marks the region enlarged in the fused outputs.}
    \label{fig:supp_figs_mef-C42}
\end{figure*}

\begin{figure*}
    \centering
    \includegraphics[width=1\linewidth]{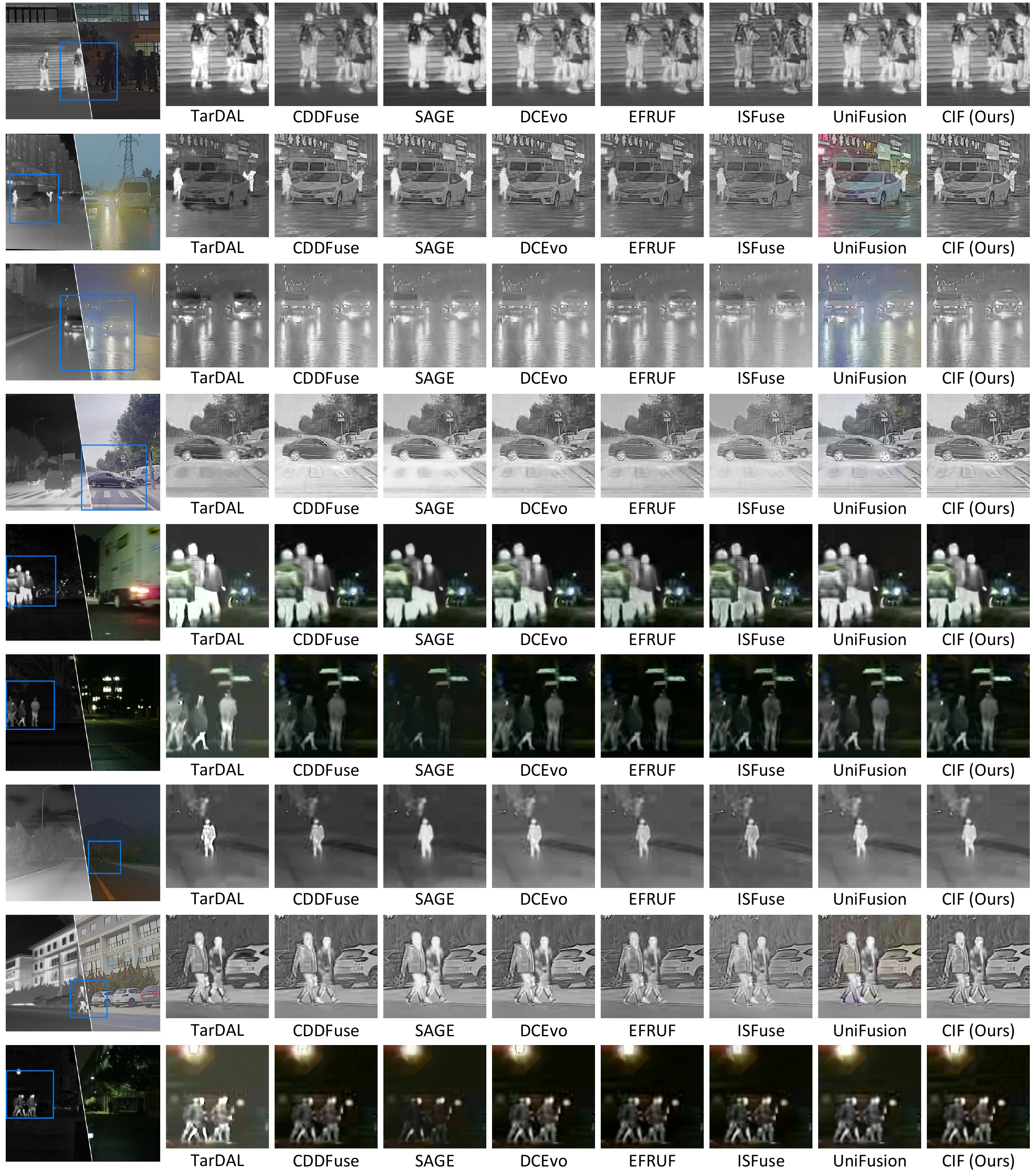}
    \caption{\textbf{Qualitative comparison on IVIF at CRF~47.}
        The examples are from FMB, M3FD, and MSRS.
        The leftmost panel in each row shows a split view of the original infrared and visible sources.
        The blue box marks the region enlarged in the fused outputs.}
    \label{fig:supp_figs_ivif-C47}
\end{figure*}

\begin{figure*}
    \centering
    \includegraphics[width=1\linewidth]{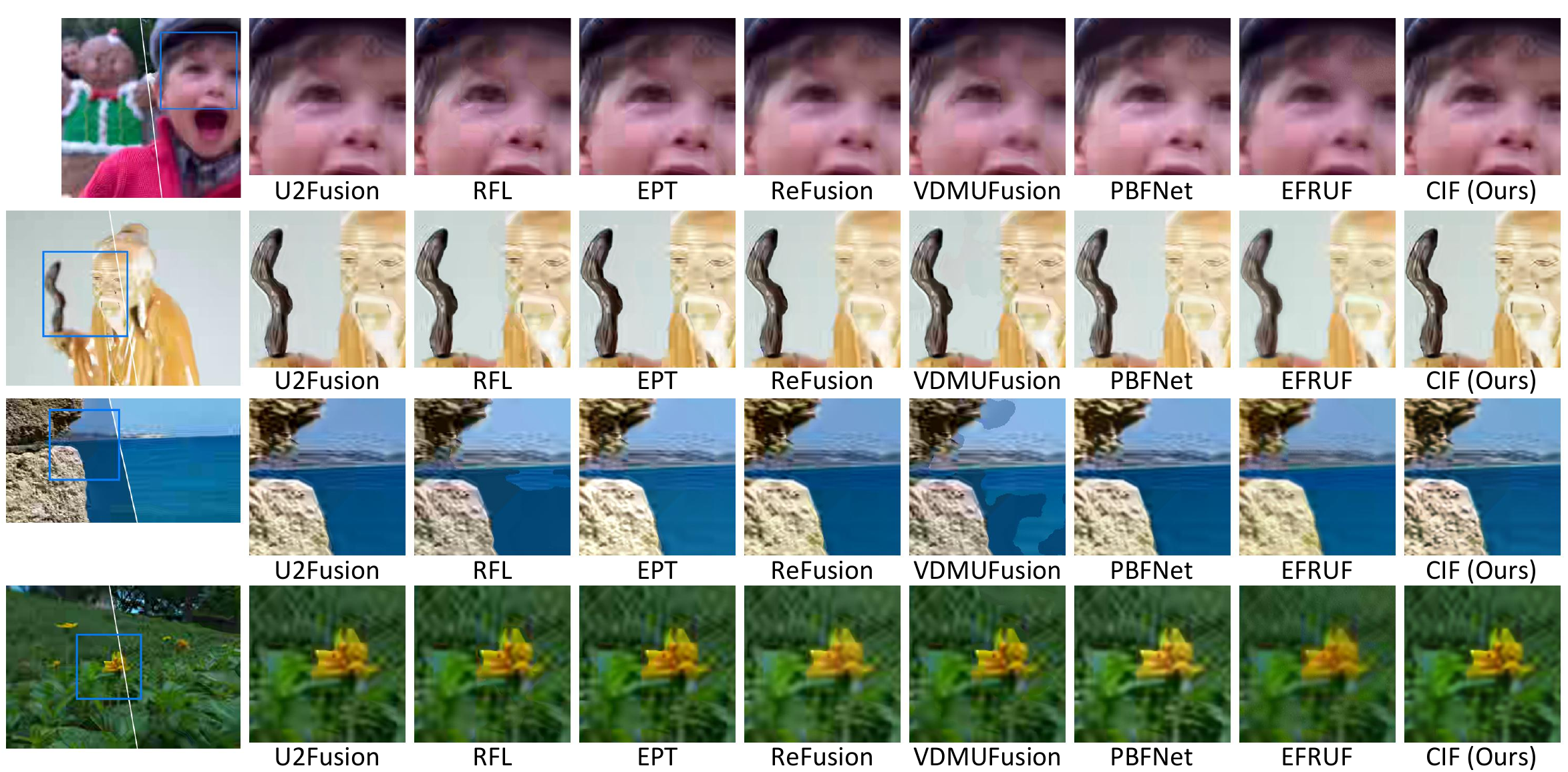}
    \caption{\textbf{Qualitative comparison on MFF at CRF~47.}
        The examples are from Lytro, MFFW$_2$, and RealMFF.
        The leftmost panel in each row shows a split view of the two compressed inputs with different focus settings.
        The blue box marks the region enlarged in the fused outputs.}
    \label{fig:supp_figs_mff-C47}
\end{figure*}

\begin{figure*}
    \centering
    \includegraphics[width=1\linewidth]{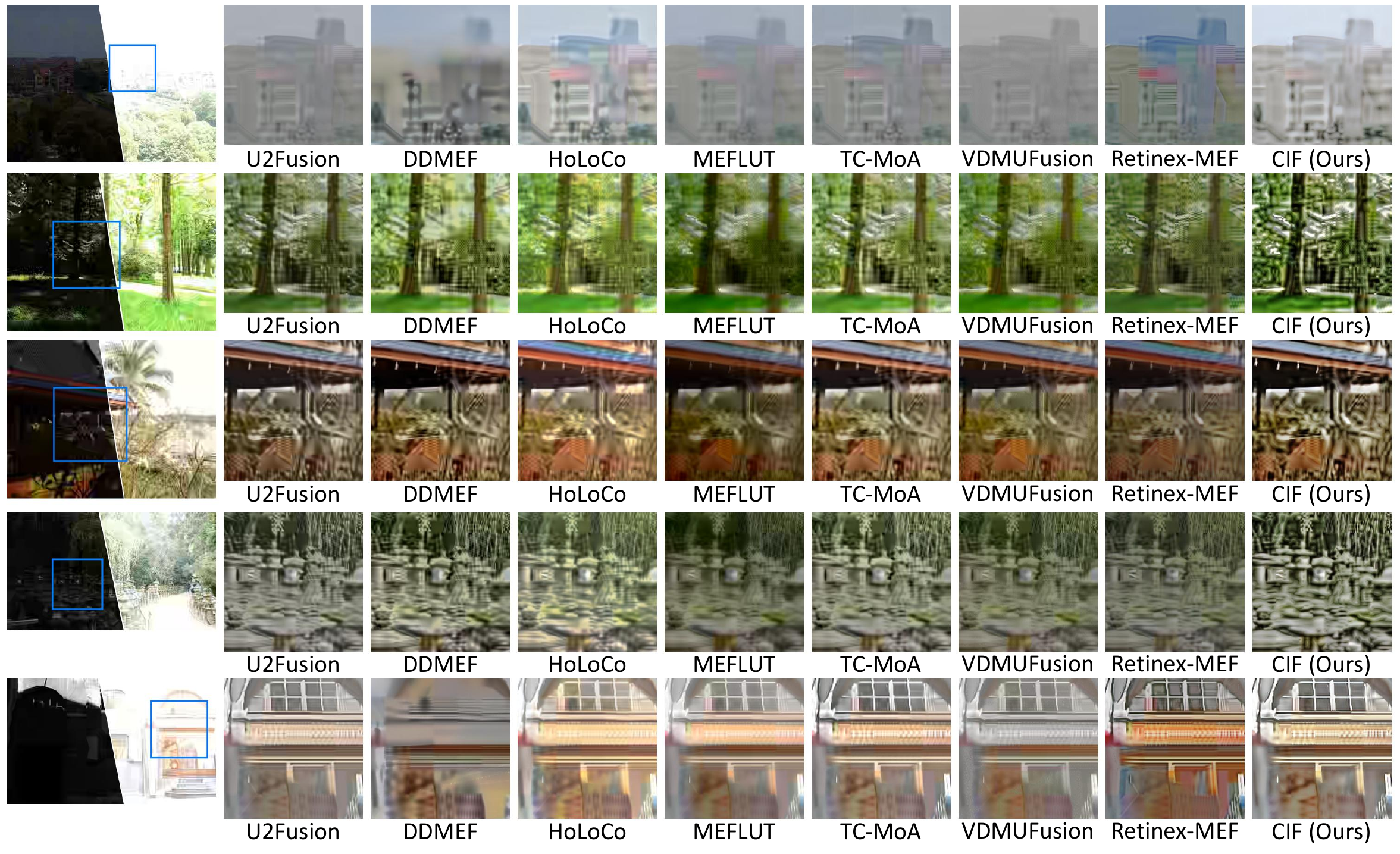}
    \caption{\textbf{Qualitative comparison on MEF at CRF~47.}
        The examples are from MEFB and SICE.
        The leftmost panel in each row shows a split view of the two compressed inputs with different exposures.
        The blue box marks the region enlarged in the fused outputs.}
    \label{fig:supp_figs_mef-C47}
\end{figure*}

Figures~\ref{fig:supp_figs_ivif-C27}--\ref{fig:supp_figs_mef-C47} show IVIF, MFF, and MEF results at CRF~27, 32, 37, 42, and~47, grouped by compression level.
For each task, the same source pairs appear in the same row order at all five settings, and each scene uses the same crop coordinates throughout.
The blue box in the leftmost panel marks the region enlarged in the fusion outputs.

\paragraph{Infrared-visible image fusion.}
The daytime and low-light examples in Figs.~\ref{fig:supp_figs_ivif-C27}, \ref{fig:supp_figs_ivif-C37}, and~\ref{fig:supp_figs_ivif-C47} show pedestrians against different backgrounds.
In the street scene with a parked car, CIF retains the outlines of people and the vehicle at CRF~47, while the sign lettering and road texture are less distinct than at CRF~27.
In the nighttime group scene, the pedestrians remain distinguishable against the dark background at the higher CRF, even as finer contours and background details soften.

\begin{samepage}
\paragraph{Multi-focus image fusion.}
Figures~\ref{fig:supp_figs_mff-C27}, \ref{fig:supp_figs_mff-C37}, and~\ref{fig:supp_figs_mff-C47} show how fusion retains details from different focal planes.
In the coastal scene, CIF preserves the foreground rock boundary and the distant shoreline across the five levels, although the rock texture becomes softer at CRF~47.
At that setting, VDMUFusion exhibits patches of uneven tone in the sky and water in the same crop.
The flower example also loses fine texture at stronger compression, with the main petal contours still visible in the~CIF~output.

\paragraph{Multi-exposure image fusion.}
Figures~\ref{fig:supp_figs_mef-C27}, \ref{fig:supp_figs_mef-C37}, and~\ref{fig:supp_figs_mef-C47} include a townscape, shaded outdoor scenes, and a storefront.
The townscape shows less facade detail at CRF~47 than at CRF~27.
At the strongest compression level, CIF still shows the window divisions in the storefront and the outlines of individual stones in the shaded garden.
In the storefront crop, DDMEF shows horizontal streaks that partly obscure the~window~grid.
\end{samepage}

\clearpage
\clearpage

{
	\small
	\bibliographystyle{ieeenat_fullname}
	\bibliography{main}
}

\end{document}